\pdfoutput=1
\input{glyphtounicode}
\pdfglyphtounicode{parenleftbig}{0028}
\pdfglyphtounicode{parenrightbig}{0029}
\documentclass[10pt,twocolumn,letterpaper]{article}
\usepackage[T1]{fontenc}
\usepackage[utf8]{inputenc}
\usepackage[pagenumbers]{cvpr}

\usepackage{caption}
\usepackage{pgfplots}
\pgfplotsset{compat=1.17}

\usepackage{booktabs}
\usepackage{tabularx}
\usepackage{amsmath,amssymb}
\usepackage{xspace}
\newcommand{\Blind}{\textsc{Blind}\xspace}
\newcommand{\QG}{\textsc{QG}\xspace}
\newcommand{\TopK}{\textsc{TopK}\xspace}
\newcommand{\QLin}{\textsc{QLin}\xspace}
\newcommand{\Head}{\textsc{Head}\xspace}
\newcommand{\ES}{\textsc{ES}\xspace}
\newcommand{\ESQ}{\textsc{ESQ}\xspace}
\newcommand{\QCsix}{\textsc{QC}$_6$\xspace}
\newcommand{\QCtwo}{\textsc{QC}$_2$\xspace}
\newcommand{\FiLMsix}{\textsc{FiLM}$_6$\xspace}
\newcommand{\QLinF}{\textsc{QLinF}\xspace}
\newcommand{\QHead}{\textsc{QHead}\xspace}
\newcommand{\QMLP}{\textsc{QMLP}\xspace}
\newcommand{\Ssix}{\textsc{Static}$_6$\xspace}
\newcommand{\Stwo}{\textsc{Static}$_2$\xspace}

\definecolor{cvprblue}{rgb}{0.21,0.49,0.74}
\usepackage[pagebackref,breaklinks,colorlinks,allcolors=cvprblue]{hyperref}

\AtEndPreamble{
  \crefname{appendix}{Sec.}{Secs.}
  \Crefname{appendix}{Section}{Sections}
  \crefname{subappendix}{Sec.}{Secs.}
  \Crefname{subappendix}{Section}{Sections}
  \crefname{subsubappendix}{Sec.}{Secs.}
  \Crefname{subsubappendix}{Section}{Sections}
}

\title{What Must Cross a Narrow Perception Interface\\ Depends on What the Sender Lacks}
\hypersetup{pdftitle={What Must Cross a Narrow Perception Interface Depends on What the Sender Lacks}}
\author{Xin Xu$^{1*}$\qquad Jason Liu$^{2*}$\qquad Yang Liu$^{2}$\qquad Hyun Ki Cho$^{3}$\\[2pt]
{\normalsize $^{1}$Carnegie Mellon University\qquad $^{2}$San Francisco State University\qquad $^{3}$Eragon Research}\\[1pt]
{\small \textsuperscript{*} Equal contribution.}}
\hypersetup{pdfauthor={Xin Xu, Jason Liu, Yang Liu, Hyun Ki Cho}}

\begin{document}
\raggedbottom
\widowpenalty=10000 \clubpenalty=10000
\twocolumn[{\renewcommand\twocolumn[1][]{#1}\maketitle\begin{center}
\vspace{-4mm}
\begin{minipage}[b]{0.395\textwidth}\centering
\begin{tikzpicture}[x=0.98cm, y=1.18cm, font=\footnotesize, >=stealth,
  box/.style={draw, rounded corners=1.5pt, minimum height=0.54cm, minimum width=1.3cm, align=center, inner sep=2pt},
  lab/.style={font=\scriptsize, align=center, inner sep=1pt},
  qry/.style={cvprblue}, known/.style={box, draw=cvprblue, thick, fill=cvprblue!10},
  remote/.style={box, fill=black!4}]
\fill[black!7, rounded corners=1pt] (2.42,0.28) rectangle (4.9,3.98);
\node[lab, black!65, anchor=south] at (3.66,3.99) {narrow interface};
\node[font=\scriptsize\bfseries, anchor=west, qry] at (-0.12,3.78) {Known query};
\node[known] (local) at (1.39,3.21) {reader};
\node[lab] (x0) at (0.08,3.33) {$x$};
\node[lab,qry] (t0) at (0.08,3.06) {$t$};
\draw[->] (x0) -- (local.west |- x0);
\draw[qry,->] (t0) -- (local.west |- t0);
\node[remote] (rank) at (5.84,3.21) {rank};
\foreach \i in {0,...,7} \fill[cvprblue] (3.11+0.14*\i,3.15) rectangle +(0.115,0.115);
\draw[->] (local) -- (3.04,3.21); \draw[->] (4.28,3.21) -- (rank);
\node[lab,anchor=north] at (3.66,3.08) {8-bit score};
\node[known] (enc) at (1.39,2.29) {encoder};
\node[lab] (x1) at (0.08,2.42) {$x$};
\node[lab,qry] (t1) at (0.08,2.14) {$t$};
\draw[->] (x1) -- (enc.west |- x1);
\draw[qry,->] (t1) -- (enc.west |- t1);
\node[remote] (r1) at (5.84,2.29) {reader};
\foreach \i in {0,...,3} \fill[cvprblue] (3.39+0.14*\i,2.23) rectangle +(0.115,0.115);
\draw[->] (enc) -- (3.32,2.29); \draw[->] (4.0,2.29) -- (r1);
\node[lab,qry] (t1r) at (5.08,2.76) {$t$};
\draw[qry,->] (t1r) -- (r1);
\node[lab,anchor=north] at (3.66,2.16) {4-bit feature};
\node[font=\scriptsize\bfseries,anchor=west] at (-0.12,1.64) {Unknown query};
\node[lab] (x2) at (0.08,1.04) {$x$};
\node[remote] (s2) at (1.39,1.04) {encoder};
\node[remote] (r2) at (5.84,1.04) {reader};
\node[lab,qry] (t2) at (5.84,1.65) {$t$};
\draw[qry,->] (t2) -- (r2);
\draw[->] (x2) -- (s2);
\foreach \i in {0,...,15} \foreach \j in {0,...,3} \fill[black!58] (2.555+0.14*\i,0.78+0.14*\j) rectangle +(0.115,0.115);
\draw[->] (s2) -- (2.5,1.04); \draw[->] (4.82,1.04) -- (r2);
\node[lab,anchor=north] at (3.66,0.72) {64-bit feature};
\end{tikzpicture}\\[2pt]
{\footnotesize (a) What the sender holds and what crosses}
\end{minipage}\hfill
\begin{minipage}[b]{0.59\textwidth}\centering
\begin{tikzpicture}
\begin{axis}[name=w, xmode=log, log basis x=2, xmin=3.2, xmax=80, xtick={4,8,16,32,64}, xticklabels={4,8,16,32,64}, scale only axis, width=3.55cm, height=2.75cm, ymin=8, ymax=37,
  xlabel={bits per image}, ylabel={AP within category}, tick label style={font=\scriptsize}, label style={font=\footnotesize}, xlabel shift=-3pt, ylabel shift=-4pt, grid=major, grid style={black!8}, clip=false, legend columns=5, legend style={at={(1.16,1.04)}, anchor=south, font=\scriptsize, draw=none, fill=none, inner sep=1pt, column sep=1.5pt, /tikz/every even column/.append style={column sep=5pt}}]
\addplot[forget plot, thin, color=black!28] coordinates {(4,17.12) (8,21.36) (16,23.11) (32,24.78) (64,27.32)};
\addplot[forget plot, thin, color=black!28] coordinates {(4,16.77) (8,20.88) (16,22.02) (32,21.83) (64,27.80)};
\addplot[forget plot, thin, color=black!28] coordinates {(4,11.87) (8,17.39) (16,21.83) (32,24.23) (64,26.13)};
\addplot[very thick, mark=*, mark size=1.5pt, color=cvprblue] coordinates {(4,27.83) (8,32.43) (16,32.99) (32,32.97) (64,33.28)};
\addlegendentry{compiled}
\addplot[thick, densely dashed, mark=triangle*, mark size=1.5pt, color=cvprblue!60] coordinates {(4,27.81) (8,31.83) (16,31.10) (32,32.18) (64,30.88)};
\addlegendentry{FiLM}
\addplot[thick, mark=diamond*, mark size=2.1pt, color=orange!85!black] coordinates {(4,26.52) (8,32.34)};
\addlegendentry{score}
\addplot[very thick, mark=square*, mark size=1.3pt, color=black!62] coordinates {(4,17.12) (8,21.36) (16,23.11) (32,24.78) (64,27.80)};
\addlegendentry{best reusable}
\addlegendimage{thin, color=black!28}
\addlegendentry{each reusable model}
\draw[cvprblue, densely dotted, thick, <->, >=stealth] (axis cs:4.35,27.83) -- (axis cs:59.5,27.83);
\node[font=\scriptsize\bfseries, text=cvprblue, anchor=south east, inner sep=1.5pt, fill=white, fill opacity=0.85, text opacity=1] at (rel axis cs:0.97,0.03) {16$\times$ the bits};
\end{axis}
\begin{axis}[at={(w.south east)}, anchor=south west, xshift=1.08cm, xmode=log, log basis x=2, xmin=3.2, xmax=80, xtick={4,8,16,32,64}, xticklabels={4,8,16,32,64}, scale only axis, width=3.55cm, height=2.75cm, ymin=0, ymax=17.5,
  xlabel={bits per image}, ylabel={AP across categories}, tick label style={font=\scriptsize}, label style={font=\footnotesize}, xlabel shift=-3pt, ylabel shift=-4pt, grid=major, grid style={black!8}, clip=false]
\addplot[forget plot, thin, color=black!28] coordinates {(4,1.52) (8,2.34) (16,5.53) (32,8.51) (64,10.46)};
\addplot[forget plot, thin, color=black!28] coordinates {(4,1.45) (8,2.23) (16,5.90) (32,6.10) (64,10.58)};
\addplot[forget plot, thin, color=black!28] coordinates {(4,1.27) (8,3.31) (16,5.77) (32,7.13) (64,8.32)};
\addplot[very thick, mark=*, mark size=1.5pt, color=cvprblue] coordinates {(4,7.42) (8,10.69) (16,11.18) (32,11.21) (64,11.82)};
\addplot[thick, densely dashed, mark=triangle*, mark size=1.5pt, color=cvprblue!60] coordinates {(4,6.23) (8,9.83) (16,9.72) (32,9.92) (64,10.12)};
\addplot[thick, mark=diamond*, mark size=2.1pt, color=orange!85!black] coordinates {(4,10.29) (8,15.45)};
\addplot[very thick, mark=square*, mark size=1.3pt, color=black!62] coordinates {(4,1.52) (8,3.31) (16,5.90) (32,8.51) (64,10.58)};
\draw[cvprblue, densely dotted, thick, <->, >=stealth] (axis cs:4.35,7.42) -- (axis cs:29.8,7.42);
\node[font=\scriptsize\bfseries, text=cvprblue, anchor=south east, inner sep=1.5pt, fill=white, fill opacity=0.85, text opacity=1] at (rel axis cs:0.97,0.03) {8$\times$ the bits};
\end{axis}
\end{tikzpicture}\\[-1pt]
{\footnotesize (b) Equal bits on 184 held-out queries, within and across categories}
\end{minipage}

\vspace{-1mm}
\captionsetup{hypcap=false}

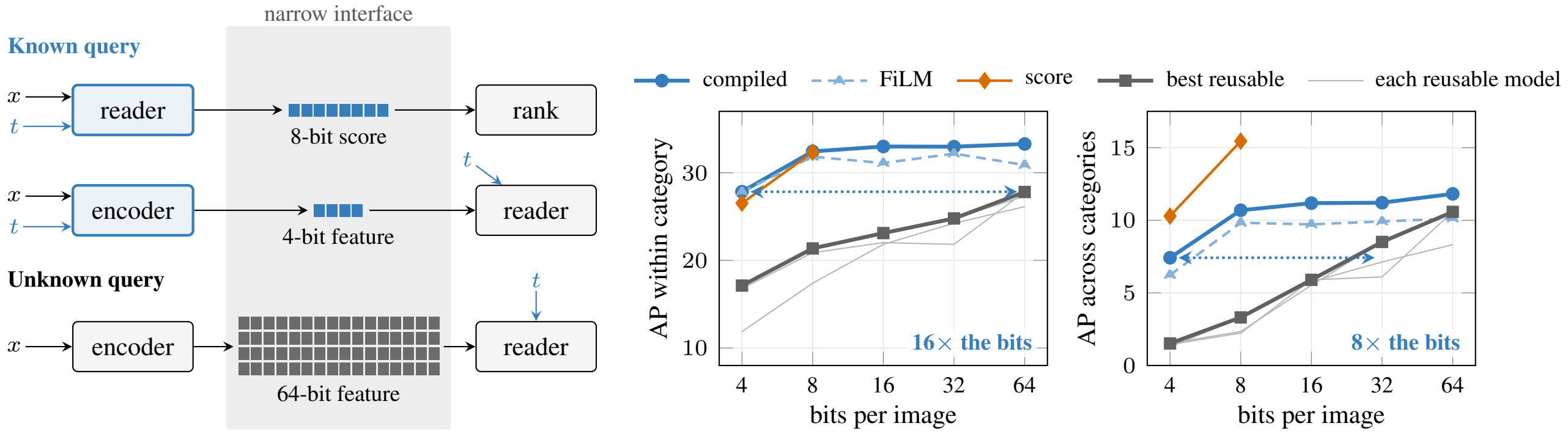
\captionof{figure}{\textbf{The same crop can support different messages.}
(a) With the query $t$, the sender can score crop $x$ locally or send a feature to a
remote reader. The 4-bit reference is a feature scored by the server. The bottom path supports later queries. We count payload alone with
queries pre-shared. (b) Average precision (AP) on 184 held-out PACO queries (DeiT-Tiny, original
sampler, seeds 0--4). The blue curves use query-dependent weights (compiled) or
channel modulation (FiLM). The score is level with the compiled feature at 8 bits within categories
and leads across categories. Thin lines show a reusable projection, a static twin with a learned
constant in place of the query, and an entropy code at its estimated mean rate. Arrows give the first
budget where the best reusable model no longer trails the 4-bit query-specific feature significantly, 64 bits
within categories ($16\times$) and 32 across ($8\times$). The per-model rule stops as soon as any
model no longer trails significantly, giving $8\times$ in both panels. Both rules were preregistered.}
\label{fig:teaser}
\end{center}
}]
\begin{abstract}
A camera looking for a striped mug can send a score or a feature that a server scores. If the
search is chosen later, how much larger must a reusable feature be? On held-out PACO attribute
queries with DeiT-Tiny, we rank crops within the same object category. A 4-bit feature
computed with the query and scored by the server gives 27.83 average precision (AP), against
17.12 for the best reusable feature at 4 bits. With the original training sampler, we compare
the best reusable model at each tested budget with that 4-bit query-specific feature. Under
this preregistered best-model rule, the deficit first loses significance at 64 bits, 16 times
the payload. The preregistered per-model rule stops when any reusable model no longer trails
significantly. It gives a factor of 8, as do both rules across categories. Within categories,
even the best 64-bit reusable feature trails an 8-bit query-specific feature by 4.63 AP. When
the camera knows the query, its 8-bit score does not differ significantly from an 8-bit
query-specific feature within categories and beats a 64-bit one by 3.63 AP across categories.
Assume the camera receives queries in advance. Counting payload only, one 64-bit reusable
feature is cheaper than sending a new 4-bit feature per search once a crop is searched 17
or more times.
\end{abstract}

\section{Introduction}
\label{sec:intro}

A server is looking for a striped mug in a stream of object crops from a camera.
If the camera knows the query, it can send a feature that emphasizes stripes and let the server
score the crop. It can also do the scoring itself and send the score. But suppose the server
chooses the search after the camera has discarded the images. The same feature must now serve
whether the server asks for stripes, a red glaze or a metal handle (\cref{fig:teaser}a).

On held-out PACO attribute queries we first rank crops within categories, so a striped mug
must outrank other mugs. At four bits per crop, a query-specific feature from DeiT-Tiny
scored by the server gives 27.83 %
 average precision (AP) and the best reusable feature scores 17.12%
.
The camera's own four-bit score gives 26.52 AP. To measure the cost of waiting for the query,
we keep the four-bit query-specific feature as the target and increase only the reusable budget.
With the original sampler, 64 bits is the first tested budget at which the best reusable
model no longer trails that four-bit feature significantly. When we rank across categories, adding
distractors such as striped shirts, this happens at 32 bits. An eight-bit query-specific feature, however,
leads the best 64-bit reusable feature within categories by 4.63 %
 AP (\cref{sec:results:bits}).

Feature compression often aims to preserve accuracy on a given task as the available
payload shrinks \cite{matsubara2022supervised,shao2022learning,zhang2026qindep}. LLaVA-Mini passes one
visual token to its language model \cite{zhang2025llavamini}. In collaborative perception and edge
inference, several devices may share a link to a receiver that knows the task
\cite{liu2020when2com,hu2022where2comm,shao2021multidevice}. Coding theory explains why giving
the sender the query can reduce the rate needed to compute an answer
\cite{orlitsky2001coding,wyner1976ratedistortion,gray1973conditional,martinian2008distortion,dubois2021lossy}.
It leaves a practical question open. How many more bits must a learned image description carry to
serve as well as a message tailored to a single query, and how often would we have to reuse it to
recover that cost?

One can train a bottleneck for a fixed task \cite{shao2022learning}, encode an image once for
many queries \cite{zhang2026qindep,matsubara2022supervised,radford2021clip,tschannen2025siglip2},
or let language select or modify visual features
\cite{dai2023instructblip,yang2026last,pang2026task,huang2025uoisc,perez2018film,ganz2024qavit,su2023vglaw}.
Reusable image indices and fixed-task classifiers already operate at tens of bits per image
\cite{kalcher2026vision,zhou2026hardware}. The closest comparisons vary access to the query at matched token coefficient budgets
\cite{zhang2026qindep} or with the codec and number of merged features fixed \cite{pang2026task}.
We fix a query-conditioned target and measure how many bits a reusable description
needs before its deficit on held-out queries loses significance. We also ask whether the camera
could use those bits more effectively by sending its score directly.

We use the same scoring network, or \emph{reader}, on either side of the link. At the camera
it sees the full visual feature. At the server it sees only what crossed the link. To make
the query-specific feature, we let the query determine some of the visual transformer's weights.
We call this operation \emph{query compilation}. A static twin replaces the query with a learned
constant so that we can test how much of the gain comes from the additional parameters.
Other models introduce the query only after image encoding, which lets the camera cache
features for later searches.

\begin{itemize}[leftmargin=*, topsep=2pt, itemsep=2pt, parsep=0pt]
\item Comparing the best reusable model at each budget with the four-bit target gives a
sixteenfold payload ratio within categories (the registered best-model rule). Stopping as soon
as any reusable model no longer trails significantly (the registered per-model rule) gives an
eightfold ratio, as do both rules across categories.
\item With the query at the camera, an eight-bit score and an equally short query-specific
feature show no significant difference within categories. Across categories the score beats
even a 64-bit query-specific feature.
\item At equal width in the registered comparison, a single unquantized coordinate computed
with the query leads the best reusable coordinate by 19.49 %
 AP within categories. The advantage
persists with a wider text input to the reader and in an exploratory test with the sampler fixed.
\item In an exploratory comparison at four coordinates, the compiler's lead over the strongest
of five controls grows from DeiT-Tiny to DeiT-Base.
\item A full-rank projection outside that pool can use cached features. In a separate
exploratory comparison on DeiT-Tiny with the original sampler, it outscores the compiler
within categories (\cref{sec:results:transfer,sec:results:mechanism}).
\end{itemize}

\section{Messages and readers}
\label{sec:method}

A reader searching for a striped mug ranks crops by a score $s(x,q)$ for crop $x$ and query $q$.
The reader always knows $q$. We call a message \emph{query-blind} if changing the query cannot change
what the sender transmits for that crop. This is the reusable feature of the introduction. A sender that
knows the query can instead tailor a feature to it or run the reader locally and send the score
itself. \Cref{tab:arms} gives the abbreviations used in the tables.

\paragraph{The visual message.}
A frozen SigLIP~2 text encoder \cite{tschannen2025siglip2} maps the query to a pooled embedding
$t=\phi(q)\in\mathbb{R}^{768}$. The visual encoder $f_\theta$ is a vision transformer, by default
DeiT-Tiny \cite{touvron2021deit} with 12 blocks of width 192. A map $g$ reduces its output to $d$
numbers. For a feature message $z$ the reader $r$ computes
\begin{equation}
z = g\big(f_{\theta}(x)\big)\in\mathbb{R}^{d}, \qquad s(x,q)=r(z,t).
\label{eq:interface}
\end{equation}
The query can affect the encoder weights $\theta$, the map $g$, or neither. Only $z$ crosses the link.
Its \emph{width} $d$ counts coordinates. Its fixed-rate \emph{payload} is $b=dm$ bits if we quantize
each coordinate to $m$ bits. A single number can therefore carry different payloads.

\paragraph{Scoring at the sender.}
To send a score we apply the reader to a full-width feature of 256 numbers and $t$ at the sender.
The receiver ranks the crops by the quantized score. This comparison asks what the remote reader
could gain from receiving a feature when the sender already has enough information to score the crop.

\paragraph{Query compilation.} To tailor the encoder to the query, a hypernetwork $h$ reads $t$ once and generates, for each of the last $k$ transformer blocks, a low-rank update to each of the four linear maps
and an update to the gain and bias of both LayerNorms.

For a linear map with weight $W\in\mathbb{R}^{p\times n}$ we use
\begin{equation}
W(t) = W + B\,\big(I + M(t)\big)\,A, \quad A\in\mathbb{R}^{8\times n},\ B\in\mathbb{R}^{p\times 8},
\label{eq:lora}
\end{equation}
where $A$ and $B$ are learned and static (rank 8, as in LoRA \cite{hu2022lora}) and $M(t)\in\mathbb{R}^{8\times8}$ is
a core generated from the query. Each LayerNorm becomes $\gamma+\delta\gamma(t)$, $\beta+\delta\beta(t)$. The
output layer of $h$ and the matrices $B$ are zero-initialized, so training starts from the pretrained encoder
(sizes in \cref{sup:protocol}). We compile the last six blocks by default and also test two. For a
fixed query we fold the updates into ordinary weights, $W'=W+B(I+M(t))A$. After one hypernetwork
pass the image computation costs the same as a plain DeiT. Changing the query requires another
pass through the modified blocks (\cref{sup:protocol}).

\begin{table}[t]
\centering\footnotesize
\setlength{\tabcolsep}{3pt}
\begin{tabularx}{\columnwidth}{@{}lX@{}}
\toprule
arm & what the sender computes \\
\midrule
\multicolumn{2}{@{}l}{\textit{holds the query: full computation with $t$}} \\
\QCsix, \QCtwo & compiled weights and norms, last 6 or 2 blocks \\
\FiLMsix & generated gains and biases, last 6 blocks \\
\QLinF & full-rank projection $G(t)$ of a query-blind feature \\
\QHead & nonlinear head on a query-blind feature and $t$ \\
score & the reader's score at full width, 4 or 8 bits \\
\addlinespace[2pt]
\multicolumn{2}{@{}l}{\textit{holds the query: restricted path for $t$}} \\
\QLin & projection modulated along 16 shared directions \\
\QG & query-shifted resampler over the final tokens \\
\ESQ & query-modulated entropy bottleneck \\
\addlinespace[2pt]
\multicolumn{2}{@{}l}{\textit{lacks the query: query-blind codes}} \\
\Blind, \ES & projection; learned entropy bottleneck \\
\Ssix, \Stwo & compiled architecture with a learned constant for $t$ \\
\bottomrule
\end{tabularx}
\caption{\textbf{Key to the sender models.} The subscript counts modified transformer blocks.
The reader always sees $t$. It runs at the sender when the message is a score.}
\label{tab:arms}
\end{table}

\paragraph{Other uses of the query.} FiLM generates per-channel gains and biases for
both LayerNorms and the MLP activation of each of the last six blocks \cite{perez2018film}. Two forms act after a
query-blind encoder, on its feature $e$ (the final CLS and mean patch tokens, $d_e=384$), and before the interface.
The full-rank model computes $z=M_0e+G(t)e/\sqrt{d_e}$, where an MLP
$768\to256\to d\,d_e$ produces $G(t)\in\mathbb{R}^{d\times d_e}$ from the standardized text embedding. The query head computes $z$ with a width-256 MLP of the reader's form (\cref{eq:reader}) on a projection of $e$ and on $t$.
We also test three more restricted uses of $t$. A low-rank projection modulates the feature along 16
shared directions, $z=(M_0+U\,\mathrm{diag}(s(t))V)e+b$. A resampler uses the query to shift attention
over the final tokens. The third conditions an entropy bottleneck on $t$.

\paragraph{Query-blind codes.} The simplest reusable code projects $e$ to $d$ numbers. An alternative replaces that projection with a learned
bottleneck and factorized entropy model \cite{matsubara2022supervised,singh2020end,balle2018variational}, without
Entropic Student's distillation stage. The static twins have the compiled architecture of two or
six blocks with a learned constant in place of the query. The two-block twin adds 1,494,272 parameters and the
two-block compiler 1,493,504, so the twins test capacity without the query.

\paragraph{The shared reader.} The main comparisons use the same nonlinear scoring network
\begin{equation}
r(z,t) = \mathrm{MLP}\big([\,z;\ \mathrm{LN}(z);\ Pt;\ \mathrm{LN}(z)\odot Qt\,]\big),
\label{eq:reader}
\end{equation}
with $P,Q:\mathbb{R}^{768}\to\mathbb{R}^{d}$, two hidden layers of 256 units and GELU, and identical initial weights
across arms (\cref{sup:protocol}). The reader is nonlinear and sees the query: with 256 query-blind numbers it
scores 54.00 %
 AP on the original test queries, where a full-width dot-product readout scores 54.87%
. By default it reads $t$ directly.
Because $P$ and $Q$ map $t$ to width $d$, reducing the visual width also narrows the text path.
We test this coupling with a second reader that keeps the text path at width 64
(\cref{sec:results:width}). The only other readout in these comparisons is the dot product.

\section{Experimental design}
\label{sec:protocol}

\paragraph{Ranking task.}
On PACO (Parts and Attributes of Common Objects) \cite{ramanathan2023paco}, a positive crop contains
the object with the requested attribute. We compute average precision (AP) for each query and report
the mean in percentage points. Four choices determine which results can be compared.

\begin{itemize}[leftmargin=*, topsep=2pt, itemsep=2pt, parsep=0pt]
\item \textbf{Candidate crops.} Within-category AP asks whether a striped mug ranks above other mugs.
This is the primary metric. Cross-category AP adds a fixed random sample of up to 1,000 crops from
the whole split. A striped shirt can then be a false positive.
\item \textbf{Training pairs.} The original sampler draws most pairs from different object categories,
giving the model practice rejecting other objects. The dense sampler pairs a crop with every
annotated seen query of its own category, up to 16. It gives the model more chances to distinguish
attributes of the same object.
\item \textbf{Query history.} Both test sets contain attribute--object pairs unseen in training.
The original test queries ($\dagger$) informed the choice of recipe and width. The held-out queries
test those choices on new pairs. Unless marked $\dagger$ or stated otherwise, PACO results in
the main text use the 184 held-out queries.
\item \textbf{Budget.} Equal bits measure transmission cost. Equal widths compare how much
the models can do with the same number of coordinates, generally without quantization. The
entropy bottlenecks quantize in both studies.
\end{itemize}

\paragraph{Training and selection.}
We train all blocks of an ImageNet-initialized DeiT \cite{touvron2021deit} for three epochs on the
same 50k PACO crops at 224 pixels with frozen text embeddings. For binary cross-entropy we use five queries per crop
with the original sampler and up to 16 with the dense sampler. Data, schedule, reader design and evaluation code are
shared (\cref{sup:protocol}). We select learning rates by seen-query validation AP on selection seeds,
from $\{3\cdot10^{-4},10^{-3},3\cdot10^{-3},10^{-2}\}$ or a subset, extending the grid at an edge
unless specified otherwise.

\smallskip
\noindent\begin{tabularx}{\columnwidth}{@{}lXr@{}}
\toprule
\footnotesize Study & \footnotesize Training sampler and text input & \footnotesize Seeds \\
\midrule
\footnotesize Bits & \footnotesize Original sampler, L2-normalized text throughout (\cref{tab:bitsH}). & \footnotesize 0--4 \\
\footnotesize Width & \footnotesize Best of three samplers per model, width and metric. Four generators standardize text (\cref{tab:widthstudy}). & \footnotesize 5--9 \\
\footnotesize Four numbers & \footnotesize Dense within categories, original across. The full-rank projection standardizes text (\cref{tab:tiers}). & \footnotesize 5--9 \\
\bottomrule
\end{tabularx}
\smallskip

The width study selects the sampler together with the learning rate on validation.
Standardization uses the mean and standard deviation of each embedding coordinate on seen
training queries. The reader still sees the original embedding unless we test its own text
preprocessing (\cref{sup:one}). The fixed-sampler width and encoder scale comparisons use
the original sampler (\cref{tab:width,tab:repl}).

\paragraph{Held-out evaluation.}
We chose the six-block compiler and the four-number default on 173 original within-category test
pairs. Across categories the equal-bit study scores 183 original pairs. A rule written in
advance then identified 184 more
pairs from labels alone. These rarer pairs have a median of four test positives and every model
scores lower on them (\cref{sup:heldout}). We never used them for selection. The equal-bit models
were first scored on them after registration of the matching rule. Some width models had already
been scored on them when we registered the study with three samplers.

\paragraph{Bit budgets.}
We count payload alone and assume queries are pre-shared, so the cost of delivering a query to a
sender that uses it is excluded. The tested budgets are $b\in\{4,8,16,32,64\}$ bits.
Fixed-rate models use uniform quantization with a learned clip and a straight-through gradient.
The entropy bottlenecks qualify at $b$ if their
estimated average rate under the learned entropy model is at most $b$. All other rates are fixed.
Seen-query validation selects the split into width and precision and the learning rate.
We score the same models on both query sets.

\paragraph{Uncertainty and matching.}
We report paired 95\% $t$ intervals over training seeds and 95\% bootstrap intervals over queries
(2,000 resamples of seed-averaged scores). For a maximum over models, we recompute the maximum
in each bootstrap draw. Fixed-pair comparisons keep both models fixed, even when one is
the group winner (\cref{tab:sup:groups}). A significant advantage requires both intervals to
lie above zero. Two codes are \emph{level} if neither has a significant advantage.

For each reference budget $b_0$, we take the query-aware code with the highest validation
AP. We then increase the query-blind budget along the grid. Two preregistered rules specify
when to stop. The \emph{best-model rule} compares the reference with the highest mean
\emph{test} AP among the query-blind models at each budget. The \emph{per-model rule}
compares it with each model separately. The search continues only if the reference leads
significantly in every required comparison. A single uncertain comparison can therefore stop
the per-model search while the best model still trails significantly. We divide the first
stopping budget by $b_0$ to obtain the bit ratio. Neither stopping rule establishes equivalence.

\paragraph{Margins for other comparisons.}
For comparisons of architectures, a lead requires a gap of at least 3 AP and two positive lower
bounds. Equivalence requires both intervals to lie inside $\pm3$ AP. For the original
cross-category rows of \cref{tab:sup:adaptations}, only the seed interval is available and
the classification uses it alone.

\section{Results}
\label{sec:results}

\subsection{Bit cost of an unknown query}
\label{sec:results:bits}

\paragraph{Equal payloads.}
On held-out PACO queries within categories, the four-bit compiled feature scored by the server gives 27.83 %
 AP against 17.12 %
for the best four-bit reusable feature. The compiled feature leads by 10.70 %
 AP at four bits
(\cref{tab:bitsH}). At four and eight bits both senders use a single coordinate, giving the
reader the same room for text. The advantage persists across the grid, with gaps of 11.07 %
 and
9.88 %
 AP at eight and sixteen bits and a lead even at the largest equal payload.

\begin{table}[t]
\centering\footnotesize
\setlength{\tabcolsep}{1pt}
\begin{tabular*}{\columnwidth}{@{\extracolsep{\fill}}rcccccc@{}}
\toprule
bits & \QCsix & score & blind & $\Delta_4$ & seed CI & query CI \\
\midrule
4 & 27.83 %
 & 26.52 %
 & 17.12%
$^{\mathrm{p}}$ & $-$10.70 %
 & [$-$11.45%
, $-$9.95%
] & [$-$12.84%
, $-$8.59%
] \\
8 & 32.43 %
 & 32.34 %
 & 21.36%
$^{\mathrm{p}}$ & $-$6.46 %
 & [$-$7.27%
, $-$5.65%
] & [$-$8.64%
, $-$4.39%
] \\
16 & 32.99 %
 & --
 & 23.11%
$^{\mathrm{p}}$ & $-$4.72 %
 & [$-$5.69%
, $-$3.74%
] & [$-$6.60%
, $-$2.90%
] \\
32 & 32.97 %
 & --
 & 24.78%
$^{\mathrm{p}}$ & $-$3.05 %
 & [$-$4.83%
, $-$1.27%
] & [$-$4.57%
, $-$1.49%
] \\
64 & 33.28 %
 & --
 & 27.80%
$^{\mathrm{s}}$ & $-$0.02 %
 & [$-$1.77%
, 1.73%
] & [$-$1.49%
, 1.44%
] \\
\bottomrule
\end{tabular*}

\caption{\textbf{Equal payloads and a fixed target.} Within-category AP on 184 held-out PACO
queries, DeiT-Tiny, original sampler, seeds 0--4. Read across a row to compare senders at $b$
bits. Read down $\Delta_4$ to compare the best reusable feature at $b$ bits
(p for projection, s for two-block static twin) with the same 4-bit compiled reference.
Negative values favor the reference. Differences use unrounded means. Intervals are 95\%. Dashes mark untested scores.}
\label{tab:bitsH}
\end{table}

\paragraph{A fixed target.}
With the original sampler, the best-model rule gives a sixteenfold ratio for the four-bit
reference within categories. Reading down $\Delta_4$ in \cref{tab:bitsH}, the deficit narrows
to 3.05 %
 AP at 32 bits. Both intervals exclude zero through that budget. At 64 bits the reusable feature from the two-block
static twin scores 27.80 AP against 27.83 for the four-bit feature, and both intervals include zero
(\cref{fig:teaser}b). The twin sends sixteen four-bit numbers. All three reusable models
already sent sixteen numbers at 32 bits, so the reader has the same text width at both budgets.

\paragraph{Why the per-model rule stops earlier.}
At 32 bits the reference still leads the best reusable model, the projection, significantly.
The static twin has a lower mean, but its scores vary much more across seeds. Its estimated
deficit is 6.00 %
 AP. Four runs score about 25 AP and the fifth scores 9.96%
, the same as the mean positive rate on these queries to two decimal places. The seed interval
includes zero even though the query interval excludes it (\cref{sup:heldoutbits,tab:sup:stopping}).
Since the per-model rule requires a significant lead over each model to continue, it stops
here at eight times the reference budget. Across categories both rules stop at 32 bits,
where the projection scores 1.09 AP above the reference (\cref{sup:heldoutbits}).

\paragraph{Higher targets and other queries.}
Within categories the eight-bit compiled feature still leads the best 64-bit reusable feature by 4.63 %
 AP
and beats each reusable model separately. For the eight- and sixteen-bit targets, both rules
run out of tested budgets, giving ratios above eight and four respectively (\cref{tab:sup:ratios}).
Even the four-bit target stays ahead by 1.73 AP at 64 bits on the original test queries$^\dagger$.
There the best-model ratio exceeds sixteen and the per-model ratio is eight (\cref{sup:originalbits}).

Before scoring the held-out queries we agreed to withdraw the equal-bit claim if the largest
within-category ratio over the three targets fell below four. The registered calculation uses
$64/b_0$ as a lower bound when the search runs past 64 bits. Under the best-model rule this
gives a maximum of sixteen (\cref{sup:heldoutbits}).

\subsection{Messages for a known query}
\label{sec:results:decision}

Across categories, sending the score beats sending a much larger feature. The eight-bit
score leads even the 64-bit query-specific feature by 3.63 AP (\cref{tab:sup:dec}).
The sender can apply the reader to the full visual feature before quantizing its answer.
A remote reader has to reject other objects using only what survived feature compression.
At equal budgets the score leads by 2.87 AP at four bits and 4.77 at eight.
It leads in every cross-category comparison.

Within categories on held-out queries, neither message has a significant advantage at equal payloads.
At eight bits the score gives 32.34 AP and the query-specific feature 32.43 (\cref{tab:bitsH}).
Even a 64-bit compiled feature gains little over that score. On the original test
queries$^\dagger$ the compiled feature leads by 1.41 AP at four bits and the two are level
at eight (\cref{tab:sup:dec}).

\paragraph{Reuse across searches.}
For the four-bit target within categories, computing a new feature for each of $n$ searches
costs $4n$ bits per crop. Under the best-model rule a cached reusable feature costs 64 bits once,
so the costs tie at sixteen searches and reuse saves payload from seventeen onward.
The per-model budget of 32 bits gives a tie at eight and a saving from nine, but the
best reusable feature still trails by 3.05 AP at that budget. Both calculations assume
pre-shared queries. The held-out data contain at most seven queries per category, so
the savings at larger workloads are projections of payload alone.
The appendix compares ways of sending one message for a list of queries known in advance
(\cref{sup:sets}).

\subsection{Width of a reusable feature}
\label{sec:results:width}

\begin{figure}[t]
\centering
\begin{tikzpicture}
\begin{axis}[xmode=log, log basis x=2, xmin=0.8, xmax=330, xtick={1,2,4,8,16,32,64,256}, xticklabels={1,2,4,8,16,32,64,256}, scale only axis, width=6.3cm, height=2.9cm, ymin=14, ymax=45,
  xlabel={numbers per image, $d$}, ylabel={AP within category}, tick label style={font=\scriptsize}, label style={font=\footnotesize}, xlabel shift=-3pt, ylabel shift=-4pt, grid=major, grid style={black!8}, clip=false, legend columns=2, legend style={at={(0.5,-0.29)}, anchor=north, font=\scriptsize, draw=none, fill=none, inner sep=1pt, row sep=-1.5pt, /tikz/every even column/.append style={column sep=8pt}}]
\addplot[forget plot, thin, color=black!28] coordinates {(1,22.45) (2,21.75) (4,27.17) (8,31.96) (16,36.15) (32,38.11) (64,39.72) (256,40.74)};
\addplot[forget plot, thin, color=black!28] coordinates {(1,20.23) (2,25.62) (4,29.15) (8,31.93) (16,33.27) (32,32.69) (64,34.37) (256,34.56)};
\addplot[forget plot, thin, color=black!28] coordinates {(1,21.17) (2,21.94) (4,25.99) (8,29.84) (16,31.63) (32,32.71) (64,32.85)};
\addplot[forget plot, thin, color=black!28] coordinates {(1,22.12) (2,16.50) (4,26.74) (8,32.70) (16,35.92) (32,38.48) (64,40.14)};
\addplot[forget plot, thin, color=black!28] coordinates {(1,21.09) (2,21.58) (4,27.13) (8,32.15) (16,36.02) (32,38.08) (64,39.74)};
\addplot[forget plot, thin, color=black!28] coordinates {(1,21.25) (2,21.40) (4,26.26) (8,32.18) (16,36.56) (32,38.24) (64,39.54)};
\addplot[forget plot, thin, color=cvprblue!45] coordinates {(1,41.39) (2,40.62) (4,40.71) (8,41.00) (16,40.01) (32,41.54)};
\addplot[forget plot, thin, color=cvprblue!45] coordinates {(1,42.58) (2,42.50) (4,41.97)};
\addplot[forget plot, thin, color=cvprblue!45] coordinates {(1,40.43) (2,39.56) (4,39.59) (8,40.64) (16,40.99) (32,40.76)};
\addplot[forget plot, thin, color=cvprblue!45] coordinates {(1,41.94) (2,41.95) (4,41.61)};
\addplot[forget plot, thin, color=cvprblue!45] coordinates {(1,41.33) (2,42.11) (4,42.13) (8,41.60) (16,42.43) (32,41.80)};
\addplot[forget plot, thin, color=cvprblue!45] coordinates {(1,40.51) (2,39.15) (4,40.57) (8,40.68) (16,41.03) (32,40.46)};
\addplot[forget plot, thin, color=cvprblue!45] coordinates {(1,41.65) (2,41.49) (4,41.65)};
\draw[cvprblue, densely dotted, thick] (axis cs:1,41.94) -- (axis cs:256,41.94);
\addplot[very thick, mark=*, mark size=1.5pt, color=cvprblue] coordinates {(1,41.94) (2,41.95) (4,41.97) (8,41.60) (16,42.43) (32,41.80)};
\addlegendentry{query, validation pick}
\addlegendimage{thin, color=cvprblue!45}
\addlegendentry{query-aware (7 of 13 shown)}
\addplot[very thick, mark=square*, mark size=1.3pt, color=black!62] coordinates {(1,22.45) (2,25.62) (4,29.15) (8,32.70) (16,36.56) (32,38.48) (64,40.14) (256,40.74)};
\addlegendentry{query-blind, best}
\addlegendimage{thin, color=black!28}
\addlegendentry{all 6 blind models}
\addplot[very thick, densely dashed, mark=triangle*, mark size=1.8pt, color=black!62, mark options={solid}] coordinates {(32,39.89) (64,41.78) (256,41.85)};
\addlegendentry{query-blind, same text}
\addplot[only marks, mark=diamond*, mark size=2.2pt, color=black!62] coordinates {(256,42.04)};
\addlegendentry{query-blind, dot product}
\node[font=\scriptsize\bfseries, text=cvprblue, anchor=north west, inner sep=1.5pt] at (axis cs:1.1,40.34) {one number: 41.94};
\end{axis}
\end{tikzpicture}
\caption{\textbf{Width and within-category AP.} Thick curves show the validation-selected
query-aware model and the best reusable model at each width. For legibility we show seven of the thirteen query-aware variants in light blue
and all six query-blind models in gray where tested. The dip at two numbers is the
two-block static twin. The dotted line marks the one-number reference. The dashed line
uses standardized text at the reader and the diamond a dot product. Unlike \cref{fig:teaser},
these models use individually selected samplers and learning rates, seeds 5--9 and
unquantized coordinates except in entropy bottlenecks (\cref{tab:widthstudy}).}
\label{fig:width}
\end{figure}
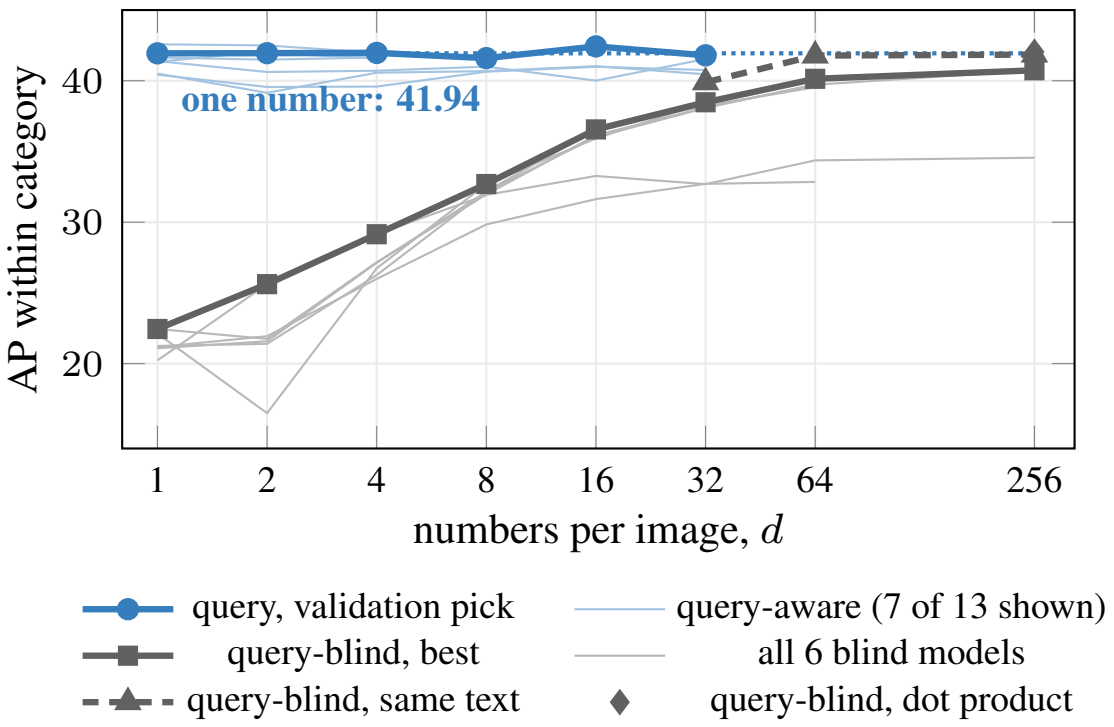

\paragraph{Equal widths.}
We now count coordinates per crop, generally without quantization. We select each model's sampler and learning rate separately. The within-category lead of the query-specific feature over the best reusable feature falls from 19.49 %
 AP at one
number to 3.32 %
 at thirty-two (\cref{tab:widthstudy}). The curves in \cref{fig:width} show why the gap
narrows. The reusable feature improves as it gains coordinates, while the query-specific feature
already scores near its best with one. The pattern also holds across categories and on the
original queries. The registered comparisons cover one, two and four numbers. The wider
equal-width comparisons are exploratory.

\begin{table}[t]
\centering\footnotesize
\setlength{\tabcolsep}{2pt}
\begin{tabular*}{\columnwidth}{@{\extracolsep{\fill}}lcccccc@{}}
\toprule
$d$ & 1 & 2 & 4 & 8 & 16 & 32 \\
\midrule
within & +19.49 %
 & +16.34 %
 & +12.82 %
 & +8.91 %
 & +5.88 %
 & +3.32 %
 \\
across & +15.01 %
 & +13.30 %
 & +11.40 %
 & +8.34 %
 & +6.44 %
 & +4.84 %
 \\
\bottomrule
\end{tabular*}

\caption{\textbf{Advantage of knowing the query at equal width.} The validation-selected
query-aware model minus the best of six query-blind models in AP. Each model uses its own
validated sampler and learning rate. PACO, 184 held-out queries, DeiT-Tiny, seeds 5--9.
Comparisons through four numbers
were registered. Wider ones are exploratory. All seed and query intervals exclude zero (\cref{tab:sup:widthintervals}).}
\label{tab:widthstudy}
\end{table}

\paragraph{Reader and training controls.}
The default reader projects text to the visual width, leaving just one coordinate for
each text projection when the visual code has one number. With the text path held at
width 64, the one-number query-blind projection still trails the one-number reference
by 21.71 %
 AP within categories. This control tests the reader with unquantized features,
so it bears only indirectly on the equal-bit results. In a separate exploratory comparison
with the original sampler fixed, the six-block compiler leads the strongest of five controls
by 11.55 %
 AP at one number and 4.79 %
 at sixteen, with both intervals positive throughout
(\cref{tab:width}).

\paragraph{Text representation at the reader.}
Within categories the one-number FiLM reference uses standardized text and scores 41.94 %
 AP.
The four-bit compiled feature in \cref{tab:bitsH} scores 27.83 %
 AP with the original sampler
and text. The two scores should not be compared directly because the experiments differ
in model, training recipe and precision.

With standardized text at the reader, 64 reusable numbers are no longer significantly below
one query-specific number within categories on held-out queries. This estimate is exploratory
and does not show that the two match. The registered test asks whether a loss of one AP point
can be ruled out. Within categories neither 64 nor 256 numbers pass it. Across categories
256 pass against the one-number query head (\cref{sup:one}).

\paragraph{Capacity without the query.}
In an exploratory comparison at four numbers with dense sampling within categories (\cref{tab:tiers}), the six-block static twin scores 27.15 %
 AP,
close to the projection at 27.20%
, while the compiler scores 39.88%
. Replacing the query
with a learned constant retains the compiler's capacity but removes most of the gain.

\paragraph{Choice of training pairs.}
The preferred training recipe depends on whether other categories enter the ranking. In an exploratory comparison at four numbers, the six-block compiler goes from
32.60 %
 to 39.88 %
 AP within categories under dense sampling, but from 11.10 %
 to 6.05 %
 across categories
(\cref{tab:sup:architectures}). Every model in \cref{tab:tiers} scores higher within categories
under dense sampling. Dense training supplies many contrasts between attributes of the same
object and omits the other-category pairs used by the original sampler. The learning rates also
differ, so these scores compare training recipes. For a gallery containing other categories, the sampler should therefore be chosen using
cross-category validation.

\subsection{Encoders and tasks}
\label{sec:results:transfer}
\label{sec:results:refcoco}

\begin{table}[t]
\centering\footnotesize
\setlength{\tabcolsep}{1.5pt}
\begin{tabular*}{\columnwidth}{@{\extracolsep{\fill}}llccc@{}}
\toprule
 & comparison & gap & seed CI & bootstrap CI \\
\midrule
\multicolumn{5}{@{}l}{\textit{PACO held-out queries, $d=4$, by encoder}} \\
Tiny & \QCsix over $C^*$ (\QLin) & +9.12 %
 & [8.41%
, 9.84%
] & [7.34%
, 11.11%
] \\
Small & \QCsix over $C^*$ (\QLin) & +10.47 %
 & [8.60%
, 12.35%
] & [8.22%
, 12.52%
] \\
Base & \QCsix over $C^*$ (\QG) & +13.71 %
 & [12.48%
, 14.94%
] & [11.26%
, 16.15%
] \\
\addlinespace[2pt]
\multicolumn{5}{@{}l}{\textit{VAW, 1,890 new queries}} \\
$d=2$ & \QCsix over \TopK$^{r}$ & +3.63 %
 & [2.49%
, 4.78%
] & [2.90%
, 4.33%
] \\
$d=2$ & \QCsix over blind & +7.91 %
 & [7.53%
, 8.28%
] & [6.87%
, 8.79%
] \\
$d=4$ & \QCsix over \TopK$^{r}$ & +3.56 %
 & [3.12%
, 3.99%
] & [2.83%
, 4.17%
] \\
$d=4$ & \QCsix over blind & +5.77 %
 & [4.87%
, 6.68%
] & [4.88%
, 6.64%
] \\
\addlinespace[2pt]
\multicolumn{5}{@{}l}{\textit{RefCOCO+ box selection, $d=4$}} \\
 & \QCsix over \QG$^{r}$ & +1.71 %
 & [0.46%
, 2.96%
] & [0.94%
, 2.44%
] \\
 & \QCsix over blind & +12.46 %
 & [11.53%
, 13.39%
] & [11.50%
, 13.34%
] \\
\bottomrule
\end{tabular*}

\caption{\textbf{Equal-width gaps in percentage points.} The exploratory PACO scale study uses the strongest of five
controls ($C^*$, Tiny seeds 5--14). VAW uses seeds 5--9 and \mbox{RefCOCO+} seeds 0--4.
PACO and VAW report AP and \mbox{RefCOCO+} reports accuracy. Superscript $r$ marks
registered controls. Grouping VAW models by query access is exploratory.
Intervals are 95\% over paired seeds and over queries or expressions.}
\label{tab:repl}
\end{table}

\paragraph{Encoder size.}
The six-block recipe transfers to larger encoders without changing where the query enters.
The scale comparisons in \cref{tab:repl} fixed their criterion before training,
a gap of at least 8 AP with both lower bounds positive. We report them as exploratory.
At four numbers with the original sampler, the compiler beats the strongest of five tested controls
on DeiT-Tiny, Small and Base. The gap grows from 9.12 %
 AP on Tiny over ten seeds to 13.71 %
 on
Base (\cref{tab:sup:encoders}). The five controls are the plain projection, both static twins, the low-rank
query projection and the resampler. The low-rank projection wins among controls on Tiny and Small,
the resampler on Base. We reselect learning rates on validation for each backbone and evaluate on held-out PACO queries.
The full-rank generated projection was outside this pool. In the separate exploratory
comparison on Tiny with the original sampler, it outscores the compiler within categories,
35.03 %
 against 32.60 %
 AP (\cref{tab:sup:architectures}).

\paragraph{Attribute search on VAW.}
The advantage over query-guided selection extends to a new collection of images and attributes.
On VAW \cite{pham2021vaw} the compiler leads the strongest tested control, which selects tokens
by similarity to the query, by 3.63 %
 AP at two numbers and 3.56 %
 at four.
The registered VAW and RefCOCO+ pools add this token selector to the five scale
controls. VAW uses 1,890 new pairs from image-disjoint Visual Genome splits.
We keep the PACO reader, recipe and sampler, train on seen pairs only and fix learning rates
and seeds 5--9 in advance. Grouping the finished runs by access to the query gives larger
exploratory gaps (\cref{tab:repl,tab:sup:vaw}).

\paragraph{Box selection on RefCOCO+.}
Early access to the referring expression also helps choose a box among similar objects.
At four numbers per box the compiler leads the strongest tested control, a query-guided
resampler, by 1.71 %
 points in top-1 accuracy. The best query-blind control, the six-block
static twin, trails by 12.46 %
 points (\cref{tab:repl}). The registered comparison ranks all
boxes in a 336-pixel image with the same reader and scores expressions for which at least
two other boxes share the target category \cite{yu2016refcoco}. The exploratory grouping by
query access for FG-OVD detection appears in \cref{sup:transfer}.

\paragraph{Binary questions on GQA.}
On new images with seen question types in the balanced split \cite{hudson2019gqa},
the query-specific feature's lead over the stronger standardized control (reusable feature or question alone) is 3.11 %
 to 3.88 %
 points
in the registered comparison at one to four numbers. All models score near chance on the
originally registered held-out question types (\cref{sup:gqa}).

\subsection{Searching cached features}
\label{sec:results:mechanism}

For systems that cache image features, a full-rank projection generated from the query
after image encoding reaches 40.89 %
 AP within categories, the highest mean among five
architectures in the exploratory four-number comparison. With dense sampling the five
span just 1.62 AP (\cref{tab:tiers}). Two compile transformer weights, one uses FiLM,
and the projection and query head both work from cached features. More restricted uses
of the query give intermediate scores. The groups and comparisons were fixed before
inspecting dense-sampler or cross-category held-out results (\cref{tab:sup:groups}).

Across categories with the original sampler, the generated projection scores 16.58 %
 AP
against 11.10 %
 for compiled weights. With image features cached, a new query needs 589,824 multiply-adds to generate
the matrix once and 1,536 per crop to apply it when the base projection is also cached. This amounts to
about 1.18 MFLOPs for the first crop, counting two operations per multiply-add and excluding the reader and elementwise operations.
The same matrix serves the whole gallery (\cref{sup:compute}).

\begin{table}[t]
\centering\footnotesize
\setlength{\tabcolsep}{3pt}
\begin{tabular*}{\columnwidth}{@{\extracolsep{\fill}}llrr@{}}
\toprule
arm & query use at the sender & within & cross \\
\midrule
\multicolumn{4}{@{}l}{\textit{sender holds the query: full computation with it}} \\
\QCsix & compiled weights, 6 blocks & 39.88 %
 & 11.10 %
 \\
\QCtwo & compiled weights, 2 blocks & 39.27 %
 & 9.81 %
 \\
\FiLMsix & FiLM in 6 blocks & 40.80 %
 & 9.90 %
 \\
\QLinF & generated projection & 40.89 %
 & 16.58 %
 \\
\QHead & query head & 40.63 %
 & 15.38 %
 \\
\addlinespace[2pt]
\multicolumn{4}{@{}l}{\textit{sender holds the query: restricted path}} \\
\ESQ & entropy bottleneck & 34.17 %
 & 6.72 %
 \\
\QG & resampler & 32.37 %
 & 5.54 %
 \\
\QLin & rank-16 projection & 29.40 %
 & 4.17 %
 \\
\addlinespace[2pt]
\multicolumn{4}{@{}l}{\textit{sender lacks the query: query-blind codes}} \\
\Blind & none & 27.20 %
 & 4.76 %
 \\
\Ssix & none & 27.15 %
 & 4.75 %
 \\
\Stwo & none & 26.71 %
 & 4.93 %
 \\
\ES & none & 26.76 %
 & 4.30 %
 \\
\midrule
\multicolumn{2}{@{}l}{best with the query $-$ best query-blind} & \textbf{+13.60%
} & \textbf{+11.66%
} \\
\bottomrule
\end{tabular*}

\caption{\textbf{Query access at four numbers (exploratory).} PACO held-out AP (184 queries),
DeiT-Tiny, seeds 5--9. Validation selects dense sampling within categories for all models.
Across categories all use the original sampler. The last row uses the validation-selected
query-aware model (FiLM within, generated projection across). Differences use unrounded means.}
\label{tab:tiers}
\end{table}

\paragraph{Alternatives to compilation.}
Several ways of using the query meet the same accuracy margin within categories. In the
registered width study, FiLM and compiled weights with standardized text are equivalent under
the 3 AP rule at one to four numbers (\cref{sup:widthstudy}). They also give similar scores in the
separate four-bit experiment without standardization (\cref{tab:sup:heldoutgrid}). In an exploratory
comparison, pooled-text adaptations of TIE \cite{thirukovalluru2025tie} and VG-LAW
\cite{su2023vglaw} are each equivalent to compilation at four numbers with dense sampling
(\cref{tab:sup:adaptations}). These comparisons use the same DeiT-Tiny and reader.

Across categories the choice of architecture matters more. The standardized query head applied to cached features leads
compiled weights by 3.57 %
 to 4.44 %
 AP at one to four numbers. The appendix reports the corresponding
cross-category comparisons with TIE and VG-LAW (\cref{tab:sup:adaptations}).

\section{Related work}
\label{sec:related}

\paragraph{Coding for computing.}
Suppose a receiver wants a function of a source and side information available only at the
receiver. With vanishing error, conditional graph entropy gives the minimum asymptotic one-way
rate \cite{orlitsky2001coding}. Giving the encoder access to the side information can only
reduce the required rate or leave it unchanged. The saving depends on the source, function and
distortion measure \cite{wyner1976ratedistortion,martinian2008distortion}.
Dubois et al.\ characterize the rate of a representation that serves every task invariant to
a set of augmentations \cite{dubois2021lossy}. While these results explain why access to the query can save bits,
the size of the saving for a learned description of a single crop remains an empirical question.

Wang, Lim and Gastpar \cite{wang2015caching} place a cache message before the request
and allow an update once it is known. Their single-user theorem (Theorem~1) characterizes the
optimal region of cache and update rates for computing a function with vanishing error.
Our reusable description corresponds to a cache with no update. Sending a score instead
puts all communication after the request. We measure the cost of a delayed request and compare sending a feature with sending the score (\cref{sec:results:bits,sec:results:decision}).

\paragraph{Very short image codes.}
Kalcher \cite{kalcher2026vision} quantizes frozen image embeddings into reusable codebook
indices. The experiments include a 12-bit index and residual codes up to 128 bits per
image, read out for search and visual question answering. For the fixed task of detecting
a person, the classification path of OASIS \cite{zhou2026hardware} transmits a binary
vector, including 32- and 64-bit settings with a ResNet encoder. To compare reusable and fixed-task messages directly, we vary when the sender learns the
query while keeping the ranking task and reader fixed.

\paragraph{Query access in token compression.}
Two studies compare query-aware and query-blind coding directly. Zhang et al.\ match
coefficient budgets of hundreds of bits per token, with rate indices extra
\cite{zhang2026qindep}. Query-independent allocation matches attention-ranked pruning in
accuracy on the question used to rank tokens. When that ranking is reused for another question,
query-independent allocation gives lower output KL divergence. In Q-TOFC, removing query-aware
scoring while keeping the codec and merged-feature count fixed lowers the average normalized
score, especially at low payloads \cite{pang2026task}. Our comparison searches a grid of 4 to 64 bits per crop for the
first budget where the best reusable model no longer trails a fixed reference significantly.
This lets us calculate how many searches would repay the extra payload.

Reuse also motivates MetaCompress, which learns a prompt-independent reduction for unknown
follow-up questions \cite{wang2026metacompress}. In video, training-free pruning without the query
competes with query-conditioned pruning \cite{kothandaraman2026query}. Fixed width limits
query-blind retrieval embeddings \cite{luan2021sparse,weller2026limit}, while nested embeddings
allow a choice of width \cite{kusupati2022mrl}. Resampling and token merging can shorten a
representation \cite{li2023blip2,bolya2023tome}. Once the instruction is known, it can guide
resampling \cite{dai2023instructblip}, pruning in the language model or vision encoder
\cite{chen2024fastv,gao2026quietprune}, weighting and conditioning \cite{gao2026etc,mao2025dove},
and token selection or prompt filtering for edge inference \cite{yang2026last,azizian2026prompt}.

\paragraph{Task-oriented communication.}
An information bottleneck \cite{alemi2017vib} can learn what to send for a fixed task
\cite{shao2022learning}. Related systems learn joint device-edge inference
\cite{jankowski2020joint}, compress features for multimodal understanding \cite{yuan2025task},
adapt to one of several tasks \cite{park2025transmit} or rank scene content by a query
\cite{liu2024goal}. In visual question answering, separate transmitters for image and question
leave the image sender without the query \cite{xie2022multiuser}. Other designs give the sender
the query to allocate patches, with query-blind attention as a baseline
\cite{mortaheb2025multimodal}, or to modulate CLIP features with FiLM before quantization
\cite{huang2025uoisc}.

\paragraph{Feature bottlenecks.}
Split computing \cite{matsubara2022split}, BottleFit \cite{matsubara2022bottlefit} and
Entropic Student \cite{matsubara2022supervised} learn query-blind bottlenecks benchmarked
by SC2 \cite{matsubara2023sc2}. Our entropy baseline uses the end-to-end formulation
\cite{singh2020end}. Learned codecs can also adapt to fixed tasks through prompts
\cite{chen2023transtic} or task-dependent bit allocation \cite{feng2023prompticm}.

\paragraph{Query-conditioned backbones.}
Language can modulate visual features via conditional normalization
\cite{devries2017modulating}, FiLM \cite{perez2018film} and question-aware or
instruction-conditioned encoders \cite{ganz2024qavit,hsieh2025focallens,liu2026igvlm}.
Grounding models fuse the modalities \cite{ye2022qrnet,li2022glip,liu2024groundingdino}.
TIE conditions image encoding on text, gaining 0.9 points over its query-blind counterpart
with up to eight tiles and 1.8 with up to two. It also tests fewer tokens per image
\cite{thirukovalluru2025tie}.

Hypernetworks \cite{ha2017hypernetworks} can generate weights in a low-rank space
\cite{hu2022lora,charakorn2025t2l}. Inputs include class prompts \cite{akinwande2024hyperclip},
text embeddings \cite{cheng2024yoloworld} and image--text pairs \cite{yao2024mmca}.
VG-LAW uses a referring expression to generate a low-rank core between static factors
for the query, key and value projections of visual attention \cite{su2023vglaw}, as in
\cref{eq:lora}. Our pooled-text adaptations of TIE and VG-LAW let us compare these
ways of using language at the same four-number interface (\cref{tab:sup:adaptations}).

\paragraph{Collaborative perception.}
Agents learn a request-and-response handshake \cite{liu2020who2com} and select
communication partners \cite{liu2020when2com}. A spatial request can steer which features
a partner sends for shared detection \cite{hu2022where2comm}. Task-oriented coding can
also span several devices \cite{shao2021multidevice}. The spatial request plays a role
similar to the known query in our experiments.

\section{Conclusion}
\label{sec:conclusion}
A camera that has to discard a crop before the query arrives must preserve details that a
camera looking for a striped mug could ignore. On held-out PACO queries with the original sampler,
the best reusable feature needs sixteen times the payload of a four-bit query-specific feature
before its within-category deficit loses significance under the registered best-model rule.
The per-model rule gives an eightfold ratio, as do both rules across categories.
For the higher within-category targets, the deficit remains significant even at the largest tested budget.

When the camera knows the query, it can score the full feature before compression. Its
eight-bit score is level with an equally short query-specific feature within categories
and leads even a 64-bit feature across categories. If the camera keeps image features for
later searches, our exploratory comparison suggests generating a projection from each new
query and applying it to the cached features.

\section*{LLM Usage Statement}
Large language model agents assisted with experiment code and testing, experiment execution, literature search,
drafting and editing, and protocol and manuscript critiques. The authors retain responsibility for all research
decisions and final content.\par

{
    \small
    \setlength{\bibsep}{3pt plus 1pt minus 1pt}
    \bibliographystyle{ieeenat_fullname}
    \bibliography{refs}

\begin{thebibliography}{70}
\providecommand{\natexlab}[1]{#1}
\providecommand{\url}[1]{\texttt{#1}}
\expandafter\ifx\csname urlstyle\endcsname\relax
  \providecommand{\doi}[1]{doi: #1}\else
  \providecommand{\doi}{doi: \begingroup \urlstyle{rm}\Url}\fi

\bibitem[Akinwande et~al.(2024)Akinwande, Norouzzadeh, Willmott, Bair, Ganesh, and Kolter]{akinwande2024hyperclip}
Victor Akinwande, Mohammad~Sadegh Norouzzadeh, Devin Willmott, Anna Bair, Madan~Ravi Ganesh, and J.~Zico Kolter.
\newblock {HyperCLIP}: Adapting vision-language models with hypernetworks.
\newblock arXiv preprint arXiv:2412.16777, 2024.

\bibitem[Alemi et~al.(2017)Alemi, Fischer, Dillon, and Murphy]{alemi2017vib}
Alexander~A. Alemi, Ian Fischer, Joshua~V. Dillon, and Kevin Murphy.
\newblock Deep variational information bottleneck.
\newblock In \emph{International Conference on Learning Representations (ICLR)}, 2017.

\bibitem[Azizian and Baji{\'c}(2026)]{azizian2026prompt}
Bardia Azizian and Ivan~V. Baji{\'c}.
\newblock Prompt-guided prefiltering for {VLM} image compression.
\newblock In \emph{IEEE International Conference on Multimedia and Expo (ICME)}, 2026.

\bibitem[Ball{\'e} et~al.(2018)Ball{\'e}, Minnen, Singh, Hwang, and Johnston]{balle2018variational}
Johannes Ball{\'e}, David Minnen, Saurabh Singh, Sung~Jin Hwang, and Nick Johnston.
\newblock Variational image compression with a scale hyperprior.
\newblock In \emph{International Conference on Learning Representations (ICLR)}, 2018.

\bibitem[Bolya et~al.(2023)Bolya, Fu, Dai, Zhang, Feichtenhofer, and Hoffman]{bolya2023tome}
Daniel Bolya, Cheng-Yang Fu, Xiaoliang Dai, Peizhao Zhang, Christoph Feichtenhofer, and Judy Hoffman.
\newblock Token merging: Your {ViT} but faster.
\newblock In \emph{International Conference on Learning Representations (ICLR)}, 2023.

\bibitem[Charakorn et~al.(2025)Charakorn, Cetin, Tang, and Lange]{charakorn2025t2l}
Rujikorn Charakorn, Edoardo Cetin, Yujin Tang, and Robert~Tjarko Lange.
\newblock {Text-to-LoRA}: Instant transformer adaption.
\newblock In \emph{International Conference on Machine Learning (ICML)}, pages 7485--7514, 2025.

\bibitem[Chen et~al.(2024)Chen, Zhao, Liu, Bai, Lin, Zhou, and Chang]{chen2024fastv}
Liang Chen, Haozhe Zhao, Tianyu Liu, Shuai Bai, Junyang Lin, Chang Zhou, and Baobao Chang.
\newblock An image is worth 1/2 tokens after layer 2: Plug-and-play inference acceleration for large vision-language models.
\newblock In \emph{European Conference on Computer Vision (ECCV)}, 2024.

\bibitem[Chen et~al.(2023)Chen, Weng, Kao, Chien, Chiu, and Peng]{chen2023transtic}
Yi-Hsin Chen, Ying-Chieh Weng, Chia-Hao Kao, Cheng Chien, Wei-Chen Chiu, and Wen-Hsiao Peng.
\newblock {TransTIC}: Transferring transformer-based image compression from human perception to machine perception.
\newblock In \emph{IEEE/CVF International Conference on Computer Vision (ICCV)}, 2023.

\bibitem[Cheng et~al.(2024)Cheng, Song, Ge, Liu, Wang, and Shan]{cheng2024yoloworld}
Tianheng Cheng, Lin Song, Yixiao Ge, Wenyu Liu, Xinggang Wang, and Ying Shan.
\newblock {YOLO-World}: Real-time open-vocabulary object detection.
\newblock In \emph{IEEE/CVF Conference on Computer Vision and Pattern Recognition (CVPR)}, 2024.

\bibitem[Dai et~al.(2023)Dai, Li, Li, Tiong, Zhao, Wang, Li, Fung, and Hoi]{dai2023instructblip}
Wenliang Dai, Junnan Li, Dongxu Li, Anthony Meng~Huat Tiong, Junqi Zhao, Weisheng Wang, Boyang Li, Pascale Fung, and Steven Hoi.
\newblock {InstructBLIP}: Towards general-purpose vision-language models with instruction tuning.
\newblock In \emph{Advances in Neural Information Processing Systems (NeurIPS)}, 2023.

\bibitem[de~Vries et~al.(2017)de~Vries, Strub, Mary, Larochelle, Pietquin, and Courville]{devries2017modulating}
Harm de Vries, Florian Strub, J{\'e}r{\'e}mie Mary, Hugo Larochelle, Olivier Pietquin, and Aaron~C. Courville.
\newblock Modulating early visual processing by language.
\newblock In \emph{Advances in Neural Information Processing Systems (NeurIPS)}, 2017.

\bibitem[Dubois et~al.(2021)Dubois, Bloem-Reddy, Ullrich, and Maddison]{dubois2021lossy}
Yann Dubois, Benjamin Bloem-Reddy, Karen Ullrich, and Chris~J. Maddison.
\newblock Lossy compression for lossless prediction.
\newblock In \emph{Advances in Neural Information Processing Systems (NeurIPS)}, 2021.

\bibitem[Feng et~al.(2023)Feng, Liu, Jin, Pan, Sun, and Chen]{feng2023prompticm}
Ruoyu Feng, Jinming Liu, Xin Jin, Xiaohan Pan, Heming Sun, and Zhibo Chen.
\newblock {Prompt-ICM}: A unified framework towards image coding for machines with task-driven prompts.
\newblock arXiv preprint arXiv:2305.02578, 2023.

\bibitem[Ganz et~al.(2024)Ganz, Kittenplon, Aberdam, Avraham, Nuriel, Mazor, and Litman]{ganz2024qavit}
Roy Ganz, Yair Kittenplon, Aviad Aberdam, Elad~Ben Avraham, Oren Nuriel, Shai Mazor, and Ron Litman.
\newblock Question aware vision transformer for multimodal reasoning.
\newblock In \emph{IEEE/CVF Conference on Computer Vision and Pattern Recognition (CVPR)}, 2024.

\bibitem[Gao et~al.(2026{\natexlab{a}})Gao, Zhao, Fang, Zhu, and Ma]{gao2026quietprune}
Tianxiao Gao, Shanwei Zhao, Shuo Fang, Shiai Zhu, and Chenguang Ma.
\newblock {QuietPrune}: Query-guided early token pruning for vision-language models.
\newblock In \emph{IEEE/CVF Conference on Computer Vision and Pattern Recognition (CVPR)}, 2026{\natexlab{a}}.

\bibitem[Gao et~al.(2026{\natexlab{b}})Gao, Wei, and Chen]{gao2026etc}
Yiling Gao, Hongchen Wei, and Zhenzhong Chen.
\newblock {ETC}: Extreme token compression via task-aware visual information distillation in {VLMs}.
\newblock arXiv preprint arXiv:2606.00543, 2026{\natexlab{b}}.

\bibitem[Gray(1973)]{gray1973conditional}
R. Gray.
\newblock A new class of lower bounds to information rates of stationary sources via conditional rate-distortion functions.
\newblock \emph{IEEE Transactions on Information Theory}, 19\penalty0 (4):\penalty0 480--489, 1973.

\bibitem[Ha et~al.(2017)Ha, Dai, and Le]{ha2017hypernetworks}
David Ha, Andrew~M. Dai, and Quoc~V. Le.
\newblock {HyperNetworks}.
\newblock In \emph{International Conference on Learning Representations (ICLR)}, 2017.

\bibitem[Hsieh et~al.(2025)Hsieh, Vasu, Faghri, Vemulapalli, Li, Krishna, Tuzel, and Pouransari]{hsieh2025focallens}
Cheng-Yu Hsieh, Pavan Kumar~Anasosalu Vasu, Fartash Faghri, Raviteja Vemulapalli, Chun-Liang Li, Ranjay Krishna, Oncel Tuzel, and Hadi Pouransari.
\newblock {FocalLens}: Instruction tuning enables zero-shot conditional image representations.
\newblock arXiv preprint arXiv:2504.08368, 2025.

\bibitem[Hu et~al.(2022{\natexlab{a}})Hu, Shen, Wallis, Allen-Zhu, Li, Wang, Wang, and Chen]{hu2022lora}
Edward~J. Hu, Yelong Shen, Phillip Wallis, Zeyuan Allen-Zhu, Yuanzhi Li, Shean Wang, Lu Wang, and Weizhu Chen.
\newblock {LoRA}: Low-rank adaptation of large language models.
\newblock In \emph{International Conference on Learning Representations (ICLR)}, 2022{\natexlab{a}}.

\bibitem[Hu et~al.(2022{\natexlab{b}})Hu, Fang, Lei, Zhong, and Chen]{hu2022where2comm}
Yue Hu, Shaoheng Fang, Zixing Lei, Yiqi Zhong, and Siheng Chen.
\newblock {Where2comm}: Communication-efficient collaborative perception via spatial confidence maps.
\newblock In \emph{Advances in Neural Information Processing Systems (NeurIPS)}, 2022{\natexlab{b}}.

\bibitem[Huang and Wong(2025)]{huang2025uoisc}
Sin-Yu Huang and Vincent W.~S. Wong.
\newblock Generalized user-oriented image semantic coding empowered by large vision-language model.
\newblock In \emph{IEEE Global Communications Conference (GLOBECOM)}, 2025.

\bibitem[Hudson and Manning(2019)]{hudson2019gqa}
Drew~A. Hudson and Christopher~D. Manning.
\newblock {GQA}: A new dataset for real-world visual reasoning and compositional question answering.
\newblock In \emph{IEEE/CVF Conference on Computer Vision and Pattern Recognition (CVPR)}, 2019.

\bibitem[Jankowski et~al.(2020)Jankowski, Gunduz, and Mikolajczyk]{jankowski2020joint}
Mikolaj Jankowski, Deniz Gunduz, and Krystian Mikolajczyk.
\newblock Joint device-edge inference over wireless links with pruning.
\newblock In \emph{IEEE International Workshop on Signal Processing Advances in Wireless Communications (SPAWC)}, 2020.

\bibitem[Kalcher(2026)]{kalcher2026vision}
Maximilian Kalcher.
\newblock Vision at the edge of compression.
\newblock arXiv preprint arXiv:2612.33490, 2026.

\bibitem[Kothandaraman et~al.(2026)Kothandaraman, Kunkel, and Pytlarz]{kothandaraman2026query}
Divya Kothandaraman, Timo Kunkel, and Jaclyn Pytlarz.
\newblock Query-aware vs. query-agnostic training-free video token pruning in multimodal {LLMs}.
\newblock arXiv preprint arXiv:2611.25537, 2026.

\bibitem[Kusupati et~al.(2022)Kusupati, Bhatt, Rege, Wallingford, Sinha, Ramanujan, Howard-Snyder, Chen, Kakade, Jain, and Farhadi]{kusupati2022mrl}
Aditya Kusupati, Gantavya Bhatt, Aniket Rege, Matthew Wallingford, Aditya Sinha, Vivek Ramanujan, William Howard-Snyder, Kaifeng Chen, Sham Kakade, Prateek Jain, and Ali Farhadi.
\newblock Matryoshka representation learning.
\newblock In \emph{Advances in Neural Information Processing Systems (NeurIPS)}, 2022.

\bibitem[Li et~al.(2023)Li, Li, Savarese, and Hoi]{li2023blip2}
Junnan Li, Dongxu Li, Silvio Savarese, and Steven Hoi.
\newblock {BLIP-2}: Bootstrapping language-image pre-training with frozen image encoders and large language models.
\newblock In \emph{International Conference on Machine Learning (ICML)}, pages 19730--19742, 2023.

\bibitem[Li et~al.(2022)Li, Zhang, Zhang, Yang, Li, Zhong, Wang, Yuan, Zhang, Hwang, Chang, and Gao]{li2022glip}
Liunian~Harold Li, Pengchuan Zhang, Haotian Zhang, Jianwei Yang, Chunyuan Li, Yiwu Zhong, Lijuan Wang, Lu Yuan, Lei Zhang, Jenq-Neng Hwang, Kai-Wei Chang, and Jianfeng Gao.
\newblock Grounded language-image pre-training.
\newblock In \emph{IEEE/CVF Conference on Computer Vision and Pattern Recognition (CVPR)}, 2022.

\bibitem[Liu et~al.(2026)Liu, Li, Wang, Zhang, Bo, Takezoe, Long, and He]{liu2026igvlm}
Hanpeng Liu, Yaqian Li, Zidan Wang, Shuoxi Zhang, Zihao Bo, Rinyoichi Takezoe, Kaiwen Long, and Kun He.
\newblock {iGVLM}: Dynamic instruction-guided vision encoding for question-aware multimodal understanding.
\newblock arXiv preprint arXiv:2603.02748, 2026.

\bibitem[Liu et~al.(2024{\natexlab{a}})Liu, Li, Deng, and Quek]{liu2024goal}
Sige Liu, Nan Li, Yansha Deng, and Tony Q.~S. Quek.
\newblock Goal-oriented semantic communication for wireless visual question answering.
\newblock arXiv preprint arXiv:2411.02452, 2024{\natexlab{a}}.

\bibitem[Liu et~al.(2024{\natexlab{b}})Liu, Zeng, Ren, Li, Zhang, Yang, Jiang, Li, Yang, Su, Zhu, and Zhang]{liu2024groundingdino}
Shilong Liu, Zhaoyang Zeng, Tianhe Ren, Feng Li, Hao Zhang, Jie Yang, Qing Jiang, Chunyuan Li, Jianwei Yang, Hang Su, Jun Zhu, and Lei Zhang.
\newblock Grounding {DINO}: Marrying {DINO} with grounded pre-training for open-set object detection.
\newblock In \emph{European Conference on Computer Vision (ECCV)}, 2024{\natexlab{b}}.

\bibitem[Liu et~al.(2020{\natexlab{a}})Liu, Tian, Glaser, and Kira]{liu2020when2com}
Yen-Cheng Liu, Junjiao Tian, Nathaniel Glaser, and Zsolt Kira.
\newblock {When2com}: Multi-agent perception via communication graph grouping.
\newblock In \emph{IEEE/CVF Conference on Computer Vision and Pattern Recognition (CVPR)}, pages 4105--4114, 2020{\natexlab{a}}.

\bibitem[Liu et~al.(2020{\natexlab{b}})Liu, Tian, Ma, Glaser, Kuo, and Kira]{liu2020who2com}
Yen-Cheng Liu, Junjiao Tian, Chih-Yao Ma, Nathan Glaser, Chia-Wen Kuo, and Zsolt Kira.
\newblock {Who2com}: Collaborative perception via learnable handshake communication.
\newblock In \emph{IEEE International Conference on Robotics and Automation (ICRA)}, 2020{\natexlab{b}}.

\bibitem[Luan et~al.(2021)Luan, Eisenstein, Toutanova, and Collins]{luan2021sparse}
Yi Luan, Jacob Eisenstein, Kristina Toutanova, and Michael Collins.
\newblock Sparse, dense, and attentional representations for text retrieval.
\newblock \emph{Transactions of the Association for Computational Linguistics}, 9:\penalty0 329--345, 2021.

\bibitem[Mao et~al.(2025)Mao, Corona, Liang, Yan, and Tang]{mao2025dove}
Lingjun Mao, Rodolfo Corona, Xin Liang, Wenhao Yan, and Zineng Tang.
\newblock Images are worth variable length of representations.
\newblock arXiv preprint arXiv:2506.03643, 2025.

\bibitem[Martinian et~al.(2008)Martinian, Wornell, and Zamir]{martinian2008distortion}
Emin Martinian, Gregory~W. Wornell, and Ram Zamir.
\newblock Source coding with distortion side information.
\newblock \emph{IEEE Transactions on Information Theory}, 54\penalty0 (10):\penalty0 4638--4665, 2008.

\bibitem[Matsubara et~al.(2022{\natexlab{a}})Matsubara, Callegaro, Singh, Levorato, and Restuccia]{matsubara2022bottlefit}
Yoshitomo Matsubara, Davide Callegaro, Sameer Singh, Marco Levorato, and Francesco Restuccia.
\newblock {BottleFit}: Learning compressed representations in deep neural networks for effective and efficient split computing.
\newblock In \emph{IEEE International Symposium on a World of Wireless, Mobile and Multimedia Networks (WoWMoM)}, 2022{\natexlab{a}}.

\bibitem[Matsubara et~al.(2022{\natexlab{b}})Matsubara, Levorato, and Restuccia]{matsubara2022split}
Yoshitomo Matsubara, Marco Levorato, and Francesco Restuccia.
\newblock Split computing and early exiting for deep learning applications: Survey and research challenges.
\newblock \emph{ACM Computing Surveys}, 55\penalty0 (5), 2022{\natexlab{b}}.

\bibitem[Matsubara et~al.(2022{\natexlab{c}})Matsubara, Yang, Levorato, and Mandt]{matsubara2022supervised}
Yoshitomo Matsubara, Ruihan Yang, Marco Levorato, and Stephan Mandt.
\newblock Supervised compression for resource-constrained edge computing systems.
\newblock In \emph{IEEE/CVF Winter Conference on Applications of Computer Vision (WACV)}, 2022{\natexlab{c}}.

\bibitem[Matsubara et~al.(2023)Matsubara, Yang, Levorato, and Mandt]{matsubara2023sc2}
Yoshitomo Matsubara, Ruihan Yang, Marco Levorato, and Stephan Mandt.
\newblock {SC2} benchmark: Supervised compression for split computing.
\newblock \emph{Transactions on Machine Learning Research}, 2023.

\bibitem[Minderer et~al.(2023)Minderer, Gritsenko, and Houlsby]{minderer2023owlv2}
Matthias Minderer, Alexey Gritsenko, and Neil Houlsby.
\newblock Scaling open-vocabulary object detection.
\newblock In \emph{Advances in Neural Information Processing Systems (NeurIPS)}, 2023.

\bibitem[Mortaheb et~al.(2025)Mortaheb, Karakaya, and Ulukus]{mortaheb2025multimodal}
Matin Mortaheb, Erciyes Karakaya, and Sennur Ulukus.
\newblock Multi-modal semantic communication.
\newblock arXiv preprint arXiv:2512.15691, 2025.

\bibitem[Orlitsky and Roche(2001)]{orlitsky2001coding}
Alon Orlitsky and James~R. Roche.
\newblock Coding for computing.
\newblock \emph{IEEE Transactions on Information Theory}, 47\penalty0 (3):\penalty0 903--917, 2001.

\bibitem[Pang et~al.(2026)Pang, Yuan, Shao, Huang, and Shen]{pang2026task}
Luning Pang, Cheng Yuan, Jiawei Shao, Mingtao Huang, and Yuan Shen.
\newblock Task-oriented visual feature compression via residual vector quantization for device-edge multimodal inference.
\newblock arXiv preprint arXiv:2609.37090, 2026.

\bibitem[Park and Yoon(2025)]{park2025transmit}
Jeonghun Park and Sung~Whan Yoon.
\newblock Transmit what you need: Task-adaptive semantic communications for visual information.
\newblock \emph{IEEE Journal on Selected Areas in Communications}, 2025.
\newblock Early access.

\bibitem[Perez et~al.(2018)Perez, Strub, de~Vries, Dumoulin, and Courville]{perez2018film}
Ethan Perez, Florian Strub, Harm de Vries, Vincent Dumoulin, and Aaron Courville.
\newblock {FiLM}: Visual reasoning with a general conditioning layer.
\newblock In \emph{AAAI Conference on Artificial Intelligence}, 2018.

\bibitem[Pham et~al.(2021)Pham, Kafle, Lin, Ding, Cohen, Tran, and Shrivastava]{pham2021vaw}
Khoi Pham, Kushal Kafle, Zhe Lin, Zhihong Ding, Scott Cohen, Quan Tran, and Abhinav Shrivastava.
\newblock Learning to predict visual attributes in the wild.
\newblock In \emph{IEEE/CVF Conference on Computer Vision and Pattern Recognition (CVPR)}, pages 13013--13023, 2021.

\bibitem[Radford et~al.(2021)Radford, Kim, Hallacy, Ramesh, Goh, Agarwal, Sastry, Askell, Mishkin, Clark, Krueger, and Sutskever]{radford2021clip}
Alec Radford, Jong~Wook Kim, Chris Hallacy, Aditya Ramesh, Gabriel Goh, Sandhini Agarwal, Girish Sastry, Amanda Askell, Pamela Mishkin, Jack Clark, Gretchen Krueger, and Ilya Sutskever.
\newblock Learning transferable visual models from natural language supervision.
\newblock In \emph{International Conference on Machine Learning (ICML)}, pages 8748--8763, 2021.

\bibitem[Ramanathan et~al.(2023)Ramanathan, Kalia, Petrovic, Wen, Zheng, Guo, Wang, Marquez, Kovvuri, Kadian, Mousavi, Song, Dubey, and Mahajan]{ramanathan2023paco}
Vignesh Ramanathan, Anmol Kalia, Vladan Petrovic, Yi Wen, Baixue Zheng, Baishan Guo, Rui Wang, Aaron Marquez, Rama Kovvuri, Abhishek Kadian, Amir Mousavi, Yiwen Song, Abhimanyu Dubey, and Dhruv Mahajan.
\newblock {PACO}: Parts and attributes of common objects.
\newblock In \emph{IEEE/CVF Conference on Computer Vision and Pattern Recognition (CVPR)}, 2023.

\bibitem[Shao et~al.(2022)Shao, Mao, and Zhang]{shao2022learning}
Jiawei Shao, Yuyi Mao, and Jun Zhang.
\newblock Learning task-oriented communication for edge inference: An information bottleneck approach.
\newblock \emph{IEEE Journal on Selected Areas in Communications}, 2022.

\bibitem[Shao et~al.(2023)Shao, Mao, and Zhang]{shao2021multidevice}
Jiawei Shao, Yuyi Mao, and Jun Zhang.
\newblock Task-oriented communication for multidevice cooperative edge inference.
\newblock \emph{IEEE Transactions on Wireless Communications}, 22\penalty0 (1):\penalty0 73--87, 2023.

\bibitem[Singh et~al.(2020)Singh, Abu-El-Haija, Johnston, Ball{\'e}, Shrivastava, and Toderici]{singh2020end}
Saurabh Singh, Sami Abu-El-Haija, Nick Johnston, Johannes Ball{\'e}, Abhinav Shrivastava, and George Toderici.
\newblock End-to-end learning of compressible features.
\newblock In \emph{IEEE International Conference on Image Processing (ICIP)}, 2020.

\bibitem[Su et~al.(2023)Su, Miao, Dou, Wang, Qiao, Li, and Li]{su2023vglaw}
Wei Su, Peihan Miao, Huanzhang Dou, Gaoang Wang, Liang Qiao, Zheyang Li, and Xi Li.
\newblock Language adaptive weight generation for multi-task visual grounding.
\newblock In \emph{IEEE/CVF Conference on Computer Vision and Pattern Recognition (CVPR)}, 2023.

\bibitem[Thirukovalluru et~al.(2025)Thirukovalluru, Han, Dhingra, Dinan, and Elbayad]{thirukovalluru2025tie}
Raghuveer Thirukovalluru, Xiaochuang Han, Bhuwan Dhingra, Emily Dinan, and Maha Elbayad.
\newblock Text-guided semantic image encoder.
\newblock arXiv preprint arXiv:2511.20770, 2025.

\bibitem[Touvron et~al.(2021)Touvron, Cord, Douze, Massa, Sablayrolles, and J{\'e}gou]{touvron2021deit}
Hugo Touvron, Matthieu Cord, Matthijs Douze, Francisco Massa, Alexandre Sablayrolles, and Herv{\'e} J{\'e}gou.
\newblock Training data-efficient image transformers \& distillation through attention.
\newblock In \emph{International Conference on Machine Learning (ICML)}, pages 10347--10357, 2021.

\bibitem[Tschannen et~al.(2025)Tschannen, Gritsenko, Wang, Naeem, Alabdulmohsin, Parthasarathy, Evans, Beyer, Xia, Mustafa, H{\'e}naff, Harmsen, Steiner, and Zhai]{tschannen2025siglip2}
Michael Tschannen, Alexey Gritsenko, Xiao Wang, Muhammad~Ferjad Naeem, Ibrahim Alabdulmohsin, Nikhil Parthasarathy, Talfan Evans, Lucas Beyer, Ye Xia, Basil Mustafa, Olivier H{\'e}naff, Jeremiah Harmsen, Andreas Steiner, and Xiaohua Zhai.
\newblock {SigLIP} 2: Multilingual vision-language encoders with improved semantic understanding, localization, and dense features.
\newblock arXiv preprint arXiv:2502.14786, 2025.

\bibitem[Wang et~al.(2015)Wang, Lim, and Gastpar]{wang2015caching}
Chien-Yi Wang, Sung~Hoon Lim, and Michael Gastpar.
\newblock Information-theoretic caching: Sequential coding for computing.
\newblock arXiv preprint arXiv:1504.00553, 2015.

\bibitem[Wang et~al.(2026)Wang, Zhang, Huang, Cao, Fang, Wang, Jin, Song, Song, and Wang]{wang2026metacompress}
Yi Wang, Haofei Zhang, Qihan Huang, Anda Cao, Gongfan Fang, Wei Wang, Xuan Jin, Jie Song, Mingli Song, and Xinchao Wang.
\newblock Rethinking token reduction for large vision-language models.
\newblock In \emph{IEEE/CVF Conference on Computer Vision and Pattern Recognition (CVPR)}, 2026.

\bibitem[Weller et~al.(2026)Weller, Boratko, Naim, and Lee]{weller2026limit}
Orion Weller, Michael Boratko, Iftekhar Naim, and Jinhyuk Lee.
\newblock On the theoretical limitations of embedding-based retrieval.
\newblock In \emph{International Conference on Learning Representations (ICLR)}, 2026.

\bibitem[Wyner and Ziv(1976)]{wyner1976ratedistortion}
A. Wyner and J. Ziv.
\newblock The rate-distortion function for source coding with side information at the decoder.
\newblock \emph{IEEE Transactions on Information Theory}, 22\penalty0 (1):\penalty0 1--10, 1976.

\bibitem[Xie et~al.(2021)Xie, Qin, Tao, and Letaief]{xie2022multiuser}
Huiqiang Xie, Zhijin Qin, Xiaoming Tao, and Khaled~B. Letaief.
\newblock Task-oriented multi-user semantic communications.
\newblock arXiv preprint arXiv:2112.10255, 2021.

\bibitem[Yang et~al.(2026)Yang, Ju, Zhang, Meng, Lin, Leung, Wang, Li, and Tian]{yang2026last}
Feng Yang, Xinrui Ju, Keyang Zhang, Xiandong Meng, Rongqun Lin, Howard Leung, Shiqi Wang, Haoliang Li, and Chris~Xing Tian.
\newblock {LAST}: The last query token guides visual token pruning for edge-cloud collaborative {MLLM} inference.
\newblock arXiv preprint arXiv:2607.27952, 2026.

\bibitem[Yao et~al.(2024)Yao, Xiong, Zhao, and Rong]{yao2024mmca}
Ruilin Yao, Shengwu Xiong, Yichen Zhao, and Yi Rong.
\newblock Visual grounding with multi-modal conditional adaptation.
\newblock In \emph{ACM International Conference on Multimedia (ACM MM)}, 2024.

\bibitem[Ye et~al.(2022)Ye, Tian, Yan, Yang, Wang, Zhang, He, and Lin]{ye2022qrnet}
Jiabo Ye, Junfeng Tian, Ming Yan, Xiaoshan Yang, Xuwu Wang, Ji Zhang, Liang He, and Xin Lin.
\newblock Shifting more attention to visual backbone: Query-modulated refinement networks for end-to-end visual grounding.
\newblock In \emph{IEEE/CVF Conference on Computer Vision and Pattern Recognition (CVPR)}, 2022.

\bibitem[Yu et~al.(2016)Yu, Poirson, Yang, Berg, and Berg]{yu2016refcoco}
Licheng Yu, Patrick Poirson, Shan Yang, Alexander~C. Berg, and Tamara~L. Berg.
\newblock Modeling context in referring expressions.
\newblock In \emph{European Conference on Computer Vision (ECCV)}, 2016.

\bibitem[Yuan et~al.(2025)Yuan, Liu, Lv, Shao, Jiang, Zhang, and Li]{yuan2025task}
Cheng Yuan, Zhening Liu, Jiashu Lv, Jiawei Shao, Yufei Jiang, Jun Zhang, and Xuelong Li.
\newblock Task-oriented feature compression for multimodal understanding via device-edge co-inference.
\newblock \emph{IEEE Transactions on Mobile Computing}, 2025.

\bibitem[Zhang et~al.(2026)Zhang, Yang, Song, Yang, Yao, Wen, and Yao]{zhang2026qindep}
Hongbo Zhang, Zihao Yang, Liuyang Song, Daqian Yang, Haoyang Yao, Yan Wen, and Zhengtao Yao.
\newblock Query independent variable rate visual token coding.
\newblock arXiv preprint arXiv:2610.00204, 2026.

\bibitem[Zhang et~al.(2025)Zhang, Fang, Yang, and Feng]{zhang2025llavamini}
Shaolei Zhang, Qingkai Fang, Zhe Yang, and Yang Feng.
\newblock {LLaVA-Mini}: Efficient image and video large multimodal models with one vision token.
\newblock In \emph{International Conference on Learning Representations (ICLR)}, 2025.

\bibitem[Zhou et~al.(2026)Zhou, Masum, Chen, Moghadam, Sarkar, Sanyal, Kaiser, Najafi, Aygun, and Datta]{zhou2026hardware}
Chengwei Zhou, Abu Masum, Xuming Chen, Mehran Moghadam, Sreetama Sarkar, Arnab Sanyal, Md~Abdullah-Al Kaiser, M.~Hassan Najafi, Sercan Aygun, and Gourav Datta.
\newblock Hardware-aware learned representation compression for distributed in-sensor vision.
\newblock arXiv preprint arXiv:2609.13947, 2026.

\end{thebibliography}
}

\clearpage
\appendix
\setcounter{section}{0}
\setcounter{table}{0}
\setcounter{figure}{0}
\setcounter{footnote}{0}
\renewcommand{\thesection}{S\arabic{section}}
\renewcommand{\thetable}{S\arabic{table}}
\renewcommand{\thefigure}{S\arabic{figure}}
\renewcommand{\theHsection}{S\arabic{section}}
\renewcommand{\theHtable}{S\arabic{table}}
\renewcommand{\theHfigure}{S\arabic{figure}}
\twocolumn[{\begin{center}\Large\bf What Must Cross a Narrow Perception Interface\\ Depends on What the Sender Lacks\\Appendix\end{center}\vspace{1em}}]
\noindent\textbf{Guide to the appendix.}
The payload comparisons start with the held-out queries (\cref{sup:heldoutbits}), the sender-side
score (\cref{sup:dec}) and sets of queries (\cref{sup:sets}). The text controls cover PACO and
GQA (\cref{sup:one,sup:gqa}). For training, query selection and the original experiments see
\cref{sup:protocol,sup:perseed,sup:heldout}. Box selection, full-width models and encoder
scale are in \cref{sup:refcoco,sup:fullwidth,sup:encoders}. The remaining tables cover fixed
sampling, architectures, the original bit comparisons, transfer and query families
(\cref{sup:fixedwidth,sup:architectures,sup:originalbits,sup:transfer,sup:families}).
\Cref{sup:widthstudy} gives the complete width study with three samplers.

\section{Payloads on held-out queries}
\label{sup:heldoutbits}

\paragraph{Runs.} We score the same 245 runs on two query sets. Every
fixed-rate arm (\QCsix, \QCtwo, \FiLMsix, \QLin, \QG, \Blind, \Stwo) sends $b\in\{4,8,16,32,64\}$ bits per image as $d$
numbers of $m$ bits, $b=dm$, through one quantizer: a learned clip per dimension, a uniform $m$-bit grid, a
straight-through gradient from the first step and hard quantization at validation and test. \ES and \ESQ are placed
at $b$ by the rate of their learned entropy model. The split $(d,m)$, the learning rate and the rate weight for each model and budget were chosen on
seen-query validation, with seeds 0--4 and the original sampler. After training, each model scores the original test
queries (173 within categories, 183 across categories) and the 184 held-out queries. We fixed the list of held-out queries before scoring any model on it
(SHA-256 \texttt{fbb95789\ldots8097f}). All validation selections for the bit study
were recorded before its first held-out run. Arms
of the studies by width, with unquantized codes or an entropy bottleneck, had been scored on these queries before
(\cref{sup:heldout,sup:widthstudy}); no model of the equal-bit study had.
All 245 runs reproduce their original test scores.

\paragraph{Registered rule.} We registered a matching rule and withdrawal threshold before scoring these models on the held-out queries. Codes
are sorted into those computed with the query before the interface (\QCsix, \QCtwo, \FiLMsix, \QLin, \QG, \ESQ)
and query-blind codes (\Blind, \Stwo, \ES). The reference at each budget is the code computed with the query that
has the best validation AP, which is \QCsix at every budget. For a reference budget $b_0$, the matching budget is the smallest $b$ at which the best
query-blind code is no longer significantly below the reference at $b_0$: a 95\% paired seed interval (five seeds)
or a 95\% query-bootstrap interval (2,000 draws, the best query-blind arm reselected in every draw) of the
difference (query-blind minus reference) has a nonnegative upper bound. The bit ratio is the matching budget over $b_0$. The equal-bit claim was to be withdrawn at a
within-category bit ratio below 4. We take the maximum over the three reference budgets, using the lower
bound for a ratio that exceeds our grid. Comparing with the best query-blind model gives a ratio of 16 at $b_0=4$. The preregistered per-model rule requires the reference to be significantly ahead of every query-blind model separately. It gives
8 at $b_0=4$ and more than 8 at $b_0=8$ (\cref{tab:sup:ratios,tab:sup:stopping}). At $b_0=4$ the per-model rule stops at 32 bits because the seed interval
against \Stwo, whose seeds vary widely there, includes zero ([$-$1.96, 13.95]) while its query interval does not ([4.30, 7.74]).

\paragraph{Architecture comparison.} A separate registered comparison tests the six-block compiler
against seven alternatives, excluding the two-block reference and the decision. FiLM is the strongest
of the seven within categories at every budget. The two models differ by
0.02 AP at 4 bits and by at most 2.40 at any budget (\cref{tab:sup:heldoutgrid}).

\begin{table}[!htbp]
\centering\footnotesize\setlength{\tabcolsep}{1.5pt}
\begin{tabular*}{\columnwidth}{@{\extracolsep{\fill}}lccccc@{}}
\toprule
arm & 4 & 8 & 16 & 32 & 64 \\
\midrule
\QCsix & 27.83/7.42 & 32.43/10.69 & 32.99/11.18 & 32.97/11.21 & 33.28/11.82 \\
\QCtwo & 23.91/5.95 & 29.10/7.78 & 28.74/9.16 & 29.06/9.42 & 30.47/9.97 \\
\FiLMsix & 27.81/6.23 & 31.83/9.83 & 31.10/9.72 & 32.18/9.92 & 30.88/10.12 \\
\ESQ & 13.78/1.95 & 14.76/1.99 & 22.88/6.71 & 29.36/9.35 & 29.79/10.00 \\
\QG & 17.65/3.17 & 21.19/5.00 & 21.56/3.86 & 23.31/5.95 & 25.14/7.34 \\
\QLin & 16.57/1.57 & 21.65/3.18 & 21.13/3.71 & 24.25/5.32 & 28.06/9.35 \\
\Blind & 17.12/1.52 & 21.36/2.34 & 23.11/5.53 & 24.78/8.51 & 27.32/10.46 \\
\Stwo & 16.77/1.45 & 20.88/2.23 & 22.02/5.90 & 21.83/6.10 & 27.80/10.58 \\
\ES & 11.87/1.27 & 17.39/3.31 & 21.83/5.77 & 24.23/7.13 & 26.13/8.32 \\
\midrule
decision & 26.52/10.29 & 32.34/15.45 & -- & -- & -- \\
\bottomrule
\end{tabular*}
\caption{\textbf{Every arm at every bit budget on the 184 held-out queries.} Within/cross-category AP, five-seed
means (seeds 0--4), DeiT-Tiny, original sampler. Decision: the sender-side reader's score, quantized to $b$ bits
(at most 8).}
\label{tab:sup:heldoutgrid}
\end{table}

\begin{table}[!htbp]
\centering\footnotesize\setlength{\tabcolsep}{3pt}
\begin{tabular*}{\columnwidth}{@{\extracolsep{\fill}}llccc@{}}
\toprule
queries & reference must lead & $b_0=4$ & $b_0=8$ & $b_0=16$ \\
\midrule
held-out, within & best query-blind & 16 & $>$8 & $>$4 \\
 & every query-blind arm & 8 & $>$8 & $>$4 \\
held-out, across & best query-blind & 8 & 8 & 4 \\
 & every query-blind arm & 8 & 4 & 4 \\
original test, within & best query-blind & $>$16 & $>$8 & $>$4 \\
 & every query-blind arm & 8 & $>$8 & $>$4 \\
\bottomrule
\end{tabular*}
\caption{\textbf{Bit ratios.} Matching budget over reference budget $b_0$; $>$ marks a reference that query-blind
codes still trail significantly at the largest budget of 64 bits under the indicated rule. The rows give the best-model and per-model rules.}
\label{tab:sup:ratios}
\end{table}

\begin{table*}[!tp]
\centering\footnotesize\setlength{\tabcolsep}{3pt}
\begin{tabular*}{\textwidth}{@{\extracolsep{\fill}}rrlcccccc@{}}
\toprule
& & \multicolumn{4}{c}{best query-blind code at $b$ minus reference at $b_0$} & \multicolumn{3}{c}{reference at $b_0$ minus each arm at $b$ [seed CI]} \\
\cmidrule(lr){3-6}\cmidrule(lr){7-9}
$b_0$ & $b$ & arm & gap & seed CI & query CI & \Blind & \Stwo & \ES \\
\midrule
4 & 4 & \Blind & $-$10.70 & [$-$11.45, $-$9.95] & [$-$12.84, $-$8.59] & +10.70 [9.95, 11.45] & +11.06 [10.02, 12.11] & +15.96 [14.93, 16.99] \\
 & 8 & \Blind & $-$6.46 & [$-$7.27, $-$5.65] & [$-$8.64, $-$4.39] & +6.46 [5.65, 7.27] & +6.94 [6.26, 7.63] & +10.44 [9.33, 11.54] \\
 & 16 & \Blind & $-$4.72 & [$-$5.69, $-$3.74] & [$-$6.60, $-$2.90] & +4.72 [3.74, 5.69] & +5.80 [3.73, 7.88] & +6.00 [4.82, 7.18] \\
 & 32 & \Blind & $-$3.05 & [$-$4.83, $-$1.27] & [$-$4.57, $-$1.49] & +3.05 [1.27, 4.83] & +6.00 [$-$1.96, 13.95] & +3.60 [2.32, 4.88] \\
 & 64 & \Stwo & $-$0.02 & [$-$1.77, 1.73] & [$-$1.49, 1.44] & +0.51 [$-$1.47, 2.49] & +0.02 [$-$1.73, 1.77] & +1.70 [0.51, 2.88] \\
\addlinespace[2pt]
8 & 8 & \Blind & $-$11.07 & [$-$11.83, $-$10.30] & [$-$13.41, $-$8.81] & +11.07 [10.30, 11.83] & +11.55 [10.50, 12.60] & +15.04 [13.89, 16.19] \\
 & 16 & \Blind & $-$9.32 & [$-$9.65, $-$8.99] & [$-$11.34, $-$7.37] & +9.32 [8.99, 9.65] & +10.41 [9.53, 11.29] & +10.60 [9.37, 11.83] \\
 & 32 & \Blind & $-$7.65 & [$-$8.89, $-$6.41] & [$-$9.32, $-$5.88] & +7.65 [6.41, 8.89] & +10.60 [2.44, 18.76] & +8.20 [7.33, 9.08] \\
 & 64 & \Stwo & $-$4.63 & [$-$5.51, $-$3.75] & [$-$6.17, $-$3.03] & +5.12 [4.05, 6.18] & +4.63 [3.75, 5.51] & +6.30 [5.55, 7.05] \\
\bottomrule
\end{tabular*}
\caption{\textbf{The registered comparisons on the held-out queries, within categories.} Reference: \QCsix at $b_0$
bits. Intervals are 95\%.}
\label{tab:sup:stopping}
\end{table*}

\paragraph{Across categories.} On the cross-category metric of the same runs both rules stop at
32 bits for the 4-bit reference, a ratio of 8. The best query-blind code is 1.09 AP above it there (seed interval
[0.29, 1.89]) and below it at 16 bits.

\section{Sender-side scores}
\label{sup:dec}

The sender runs a query-blind encoder and applies the reader to its full feature (256 numbers) and the
query. It quantizes the resulting score to four or eight bits with the quantizer of \cref{sup:heldoutbits}.
The receiver ranks by the dequantized score. We select the learning rate on validation.
\Cref{tab:sup:dec} compares this decision with the compiled feature at equal payloads and then fixes
the decision at eight bits as the feature budget increases. On held-out queries the two are level
within categories. Across categories the decision leads in every comparison.

\begin{table}[!htbp]
\centering\footnotesize\setlength{\tabcolsep}{1.5pt}
\begin{tabular*}{\columnwidth}{@{\extracolsep{\fill}}rrccccc@{}}
\toprule
$b$ & $b'$ & \QCsix & decision & gap & seed CI & query CI \\
\midrule
\multicolumn{7}{@{}l}{\textit{held-out queries, within categories}} \\
4 & 4 & 27.83 & 26.52 & +1.31 & [$-$0.13, 2.75] & [0.06, 2.56] \\
8 & 8 & 32.43 & 32.34 & +0.09 %
 & [$-$0.84%
, 1.02%
] & [$-$1.27, 1.47] \\
16 & 8 & 32.99 & 32.34 & +0.65 & [$-$0.11, 1.42] & [$-$0.83, 2.07] \\
32 & 8 & 32.97 & 32.34 & +0.63 & [$-$0.20, 1.46] & [$-$0.75, 2.02] \\
64 & 8 & 33.28 & 32.34 & +0.94 & [$-$0.08, 1.96] & [$-$0.44, 2.29] \\
\addlinespace[2pt]
\multicolumn{7}{@{}l}{\textit{held-out queries, across categories}} \\
4 & 4 & 7.42 & 10.29 & $-$2.87 & [$-$4.16, $-$1.59] & [$-$3.99, $-$1.82] \\
8 & 8 & 10.69 & 15.45 & $-$4.77 & [$-$5.83, $-$3.70] & [$-$6.11, $-$3.48] \\
16 & 8 & 11.18 & 15.45 & $-$4.28 & [$-$5.03, $-$3.53] & [$-$5.52, $-$3.04] \\
32 & 8 & 11.21 & 15.45 & $-$4.24 & [$-$4.81, $-$3.67] & [$-$5.41, $-$3.02] \\
64 & 8 & 11.82 & 15.45 & $-$3.63 & [$-$4.53, $-$2.74] & [$-$4.83, $-$2.39] \\
\addlinespace[2pt]
\multicolumn{7}{@{}l}{\textit{original test queries (173), within categories}} \\
4 & 4 & 50.00 & 48.59 & +1.41 & [0.40, 2.41] & [0.59, 2.24] \\
8 & 8 & 53.07 & 53.71 & $-$0.65 & [$-$1.31, 0.02] & [$-$1.66, 0.27] \\
16 & 8 & 53.53 & 53.71 & $-$0.18 & [$-$1.13, 0.76] & [$-$1.32, 0.92] \\
32 & 8 & 53.82 & 53.71 & +0.10 & [$-$0.65, 0.86] & [$-$0.95, 1.12] \\
64 & 8 & 53.36 & 53.71 & $-$0.35 & [$-$1.06, 0.37] & [$-$1.38, 0.59] \\
\addlinespace[2pt]
\multicolumn{7}{@{}l}{\textit{original test queries (183), across categories}} \\
4 & 4 & 28.95 & 32.38 & $-$3.43 & [$-$4.23, $-$2.63] & [$-$4.31, $-$2.62] \\
8 & 8 & 32.61 & 38.02 & $-$5.42 & [$-$6.34, $-$4.49] & [$-$6.58, $-$4.42] \\
16 & 8 & 32.72 & 38.02 & $-$5.31 & [$-$5.77, $-$4.84] & [$-$6.60, $-$4.18] \\
32 & 8 & 33.26 & 38.02 & $-$4.76 & [$-$5.13, $-$4.39] & [$-$5.89, $-$3.72] \\
64 & 8 & 32.81 & 38.02 & $-$5.21 & [$-$5.72, $-$4.70] & [$-$6.46, $-$4.17] \\
\bottomrule
\end{tabular*}
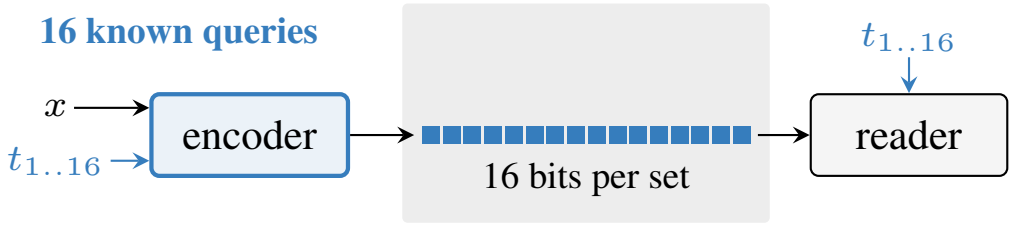
\caption{\textbf{Compiled code minus decision.} \QCsix at $b$ bits and the decision at $b'$ bits: equal bits at 4 and
8; the 16-, 32- and 64-bit compiled rows use the 8-bit decision as reference; AP, seeds 0--4; 95\% paired seed and query-bootstrap intervals, all from the equal-bit study, which keeps
per-query scores for both metrics.}
\label{tab:sup:dec}
\end{table}

\section{Sets of queries}
\label{sup:sets}

\paragraph{Design.} A unit is a test crop of category $c$ and a set of $K$ test queries of $c$. All 866
test-evaluable queries, seen and unseen, are shuffled once per category with a fixed seed and cut into consecutive
sets of $K$; a last partial set is dropped, and every arm uses the same partition. With $K=16$ the partition keeps
368 queries in 23 sets, and with $K=4$ 772 queries in 193 sets. AP is the
within-category AP on the retained unseen queries only, 63 in
22 categories for $K=16$ and 152 in 60 categories for $K=4$ (original test
 queries, seeds 0--4). Every arm sends $B\in\{16,32,64\}$ bits per image for the whole
set. \emph{Packed decisions} (learned linear packing): the sender runs the full-width query-blind encoder and the reader for all $K$
queries, a learned linear map compresses the $K$ scores to $d$ numbers, the quantizer of \cref{sup:heldoutbits} sends them
with $B$ bits, and a learned linear map on the receiver returns $K$ scores; trained end to end. \emph{Compiled set
description}: the hypernetwork of \QCsix reads an attention-pooled embedding of the $K$ queries (one learned
pooling query, one attention head), and the encoder sends one code of $B$ bits, which the reader reads once per
query. \emph{Entropy-coded set description}: \ESQ conditioned on the same set embedding, placed at $B$ by the
rate of its entropy model. \emph{Query-blind}: the best of \Blind, \Stwo and \ES at $B$ bits, one code for all queries. The
split $(d,m)$ and learning rates are chosen on validation.

\begin{table}[!htbp]
\centering\scriptsize
\setlength{\tabcolsep}{0.75pt}
\begin{tikzpicture}[x=0.98cm, y=1cm, font=\footnotesize, >=stealth,
  box/.style={draw, rounded corners=1.5pt, minimum height=0.54cm, minimum width=1.3cm, align=center, inner sep=2pt},
  lab/.style={font=\scriptsize, align=center, inner sep=1pt},
  qry/.style={cvprblue}, known/.style={box, draw=cvprblue, thick, fill=cvprblue!10},
  remote/.style={box, fill=black!4}]
\fill[black!7, rounded corners=1pt] (2.42,-0.87) rectangle (4.9,0.58);
\node[font=\scriptsize\bfseries,anchor=west,qry] at (-0.12,0.38) {16 known queries};
\node[lab] (x3) at (0.08,-0.11) {$x$};
\node[lab,qry] (t3) at (0.08,-0.46) {$t_{1..16}$};
\node[known] (s3) at (1.39,-0.29) {encoder};
\node[remote] (r3) at (5.84,-0.29) {reader};
\draw[->] (x3) -- (s3.west |- x3); \draw[qry,->] (t3) -- (s3.west |- t3);
\node[lab,qry] (t3r) at (5.84,0.36) {$t_{1..16}$};
\draw[qry,->] (t3r) -- (r3);
\foreach \i in {0,...,15} \fill[cvprblue] (2.555+0.14*\i,-0.35) rectangle +(0.115,0.115);
\draw[->] (s3) -- (2.5,-0.29); \draw[->] (4.82,-0.29) -- (r3);
\node[lab,anchor=north] at (3.66,-0.43) {16 bits per set};
\end{tikzpicture}\par\smallskip
\begin{tabular*}{\columnwidth}{@{\extracolsep{\fill}}cccccccc@{}}
\toprule
 & \multicolumn{2}{c}{set description} & & & \multicolumn{3}{c}{compiled set $-$ packed} \\
\cmidrule(lr){2-3}\cmidrule(l){6-8}
bits & comp. & entr. & packed & blind & gap & seed CI & query CI \\
\midrule
1 & 42.31 %
 & 43.46 %
 & 37.74 %
 & 35.54 %
 & +4.57 %
 & [2.48%
, 6.67%
] & [2.66%
, 6.50%
] \\
2 & 46.11 %
 & 46.25 %
 & 44.05 %
 & 38.26 %
 & +2.06 %
 & [1.45%
, 2.67%
] & [0.69%
, 3.56%
] \\
4 & 48.47 %
 & 46.70 %
 & 47.75 %
 & 40.76 %
 & +0.71 %
 & [$-$0.28%
, 1.70%
] & [$-$0.37%
, 1.78%
] \\
\bottomrule
\end{tabular*}

\caption{\textbf{Sixteen known queries.} The diagram shows the compiled set description at 16 bits. Bits per query and within-category AP on the
same 63 retained unseen PACO queries, seeds 0--4. The gap compares the compiled
description with learned linear packing of scores (95\% intervals). The entropy model
uses estimated rate. The exploratory study missed its registered overall criterion comparing the
best compiled method with the strongest alternative across both set sizes. Packing leads
for sets of four (\cref{tab:sup:sets}).}
\label{tab:sets}
\end{table}

\paragraph{Overall test and planned comparison.}
The exploratory set study did not meet its registered overall criterion. It compared the best
compiled method available at each budget (including separate codes per query when feasible) with
the strongest alternative across the two set sizes. Packed scores lead for four queries.
For sixteen queries an entropy-coded description has the highest mean at the two lower budgets.

We also specified a narrower comparison before training. At $K=16$ the compiled set
description had to beat packed decisions by at least 2 AP with both lower bounds above zero.
It did so by 4.57 %
 AP at one bit per query and by 2.06 %
 at two (\cref{tab:sets}).
At 32 bits both methods send sixteen two-bit numbers. The reusable feature trails both
methods at all three budgets (\cref{tab:sup:sets}). With $K=4$, four to sixteen bits per query, the packed decisions lead the compiled set
description at every budget, by 6.56, 4.61 and 2.05 AP with both
intervals below zero for compiled minus packed. For sixteen queries at four bits per query, the
estimated gap is +0.71 AP and both intervals include zero.
Because the query mix and the bits per answer both change with set size, the two sweeps
cannot identify a switching point. A fixed list calls for comparing the alternatives on
that list at the intended payload per answer.

\begin{table*}[!tp]
\centering\footnotesize\setlength{\tabcolsep}{3pt}
\begin{tabular*}{\textwidth}{@{\extracolsep{\fill}}rrrccccccc@{}}
\toprule
& & & \multicolumn{2}{c}{set description} & & & \multicolumn{2}{c}{compiled set $-$ packed decisions} & entropy-coded set $-$ packed \\
\cmidrule(lr){4-5}\cmidrule(lr){8-9}
$K$ & $B$ & bits/query & compiled & entropy-coded & packed decisions & query-blind & gap [seed CI] & query CI & gap [seed CI] \\
\midrule
16 & 16 & 1 & 42.31 & 43.46 & 37.74 & 35.54 & +4.57 [2.48, 6.67] & [2.66, 6.50] & +5.71 [3.67, 7.76] \\
 & 32 & 2 & 46.11 & 46.25 & 44.05 & 38.26 & +2.06 [1.45, 2.67] & [0.69, 3.56] & +2.20 [1.50, 2.89] \\
 & 64 & 4 & 48.47 & 46.70 & 47.75 & 40.76 & +0.71 [$-$0.28, 1.70] & [$-$0.37, 1.78] & $-$1.05 [$-$1.93, $-$0.18] \\
\midrule
4 & 16 & 4 & 45.67 & 43.63 & 52.23 & 42.70 & $-$6.56 [$-$8.41, $-$4.72] & [$-$8.44, $-$4.70] & $-$8.60 [$-$12.75, $-$4.44] \\
 & 32 & 8 & 49.24 & 48.35 & 53.85 & 45.07 & $-$4.61 [$-$5.97, $-$3.26] & [$-$6.30, $-$3.04] & $-$5.49 [$-$8.21, $-$2.77] \\
 & 64 & 16 & 51.78 & 48.35 & 53.83 & 47.42 & $-$2.05 [$-$3.80, $-$0.30] & [$-$3.75, $-$0.63] & $-$5.47 [$-$7.15, $-$3.79] \\
\bottomrule
\end{tabular*}
\caption{\textbf{Sets of $K=16$ and $K=4$ queries at $B$ bits per image.} Within-category AP on the retained unseen
queries (original test queries$^\dagger$; 63 for $K=16$, 152 for $K=4$), DeiT-Tiny, seeds 0--4. Packed decisions:
learned linear packing. The entropy-coded set description is placed by the rate estimated by its entropy model, at
or below $B$; every other arm has a fixed rate. Intervals are 95\%.}
\label{tab:sup:sets}
\end{table*}

\section{Width controls with standardized text}
\label{sup:one}

In the three-sampler study (\cref{sup:widthstudy}), the validation-selected one-number feature
within categories uses FiLM with standardized text. The query-blind models give their reader
the original text embedding (\cref{tab:sup:one}). The estimated deficit of the
256-number projection is 1.20 AP (seed interval [0.43, 1.97], query interval [$-$0.19, 2.52]).

\begin{table}[!htbp]
\centering\footnotesize
\begin{tabular*}{\columnwidth}{@{\extracolsep{\fill}}lc@{}}
\toprule
code & within-category AP \\
\midrule
compiled weights, one number & 41.39 \\
compiled weights, standardized text, one number & 42.58 \\
FiLM, standardized text, one number & 41.94 \\
query-blind projection, 32 numbers & 38.11 \\
query-blind static twin, 32 numbers & 38.48 \\
query-blind projection, 64 numbers & 39.72 \\
query-blind static twin, 64 numbers & 40.14 \\
query-blind projection, 256 numbers & 40.74 \\
query-blind dot-product readout, 256 numbers & 42.04 \\
query-blind, standardized text, 32 numbers & 39.89 \\
query-blind, standardized text, 64 numbers & 41.78 \\
query-blind, standardized text, 256 numbers & 41.85 \\
\bottomrule
\end{tabular*}
\caption{\textbf{One number computed with the query against wide query-blind codes.} PACO, 184 held-out queries,
DeiT-Tiny, seeds 5--9, each arm at its validated sampler and learning rate; the last three rows are the
validation-picked codes of the text-matched control (the wider reader at 32 numbers).}
\label{tab:sup:one}
\end{table}

With the original embedding at the reader, all reusable models through 64 numbers
trail the one-number FiLM reference significantly. The deficit exceeds one point through
32 numbers. At 64 the one-point test is unresolved (\cref{sup:widthstudy}).

\paragraph{Text preprocessing.}\label{sup:standardization}
We registered the control and its amendment before training. We give the query-blind projection's
reader the same text representation as the query-aware generators. Each dimension is standardized
using the mean and standard deviation over seen queries. We test the shared and wider readers at
32, 64 and 256 numbers. Validation on seed 0 selects sampler, learning rate and reader. Seeds 5--9
compare the selected models with the validation-selected references at one, two and four numbers
(\cref{tab:sup:standardization}).

\paragraph{Non-inferiority.}
The registered test pairs four scores by seed. To the original query-blind score minus the
reference we add the gain from standardization measured on the same hardware.
Non-inferiority requires both the seed and query lower bounds of this adjusted difference to
exceed $-1$ AP. The family-level bounds in \cref{tab:sup:standardization} use level $1-0.05/12$ for
twelve comparisons (two metrics, three reference widths and query-blind widths of 64 and 256).

The direct differences and ordinary 95\% intervals are exploratory, as are the 32-number comparisons.

In exploratory estimates within categories, standardization raises the projection by 1.11 %
 to 2.44 %
 AP at widths of 32, 64 and 256 on held-out queries. Within categories the standardized code is then not
significantly below the one-number code at 64 and 256 numbers ($-$0.16 and $-$0.09 AP) and
stays 2.05 AP below it at 32 numbers. Across categories, where the one-number reference is the
query head, it stays 2.05 AP below at 64 numbers and passes at 256 numbers under the registered
rule (+0.47 AP, seed interval
[$-$0.56, 1.50]). Within categories no standardized code up to 256 numbers meets
that rule (at 256 numbers the family-level seed interval reaches $-$2.00). Across categories at 256
numbers the standardized code is also above the four-number query head (+0.70 AP, seed interval [0.37, 1.02], query interval [0.08, 1.28]).

\paragraph{Original test queries.}
On the same 173 original queries for both metrics, the standardized projection differs by $-$1.29 AP from the one-number code at 64 numbers within categories ([$-$1.91, $-$0.66], [$-$2.28, $-$0.27])
and $-$0.91 at 256 ([$-$1.59, $-$0.23], [$-$2.04, 0.16]), and +0.50 AP from the one-number query head at 256 across categories ([0.01, 0.98], [0.05, 1.00]).

\paragraph{Joint rule for PACO and GQA.}
The registered test asked whether standardizing text would close the gap in any of the twelve
PACO comparisons or eliminate the advantage on GQA. Either outcome sufficed. The criterion was
met on PACO across categories at 256 numbers. It was not met on GQA (\cref{sup:gqa}).

\begin{table*}[!tp]
\centering\footnotesize
\begin{tabular*}{\textwidth}{@{\extracolsep{\fill}}lcccccccc@{}}
\toprule
& & & \multicolumn{3}{c}{$D$ = standardized query-blind minus reference (95\%)} & \multicolumn{2}{c}{registered quantity, family level} & \\
\cmidrule(lr){4-6}\cmidrule(lr){7-8}
categories & $d_0$ & $d$ & $D$ & seed CI & query CI & seed CI & query CI & passes \\
\midrule
within & 1 & 32 & $-$2.05 & [$-$3.57, $-$0.53] & [$-$3.27, $-$0.82] & \multicolumn{2}{c}{descriptive} & -- \\
 & 1 & 64 & $-$0.16 %
 & [$-$1.18, 0.87] & [$-$1.38, 1.14] & [$-$2.32%
, 2.01] & [$-$2.12%
, 1.74] & no \\
 & 1 & 256 & $-$0.09 & [$-$0.99, 0.81] & [$-$1.47, 1.25] & [$-$2.00, 1.82] & [$-$2.21, 1.97] & no \\
 & 2 & 32 & $-$2.06 & [$-$2.99, $-$1.13] & [$-$3.22, $-$0.90] & \multicolumn{2}{c}{descriptive} & -- \\
 & 2 & 64 & $-$0.17 & [$-$1.58, 1.24] & [$-$1.40, 1.10] & [$-$3.15, 2.81] & [$-$2.19, 1.58] & no \\
 & 2 & 256 & $-$0.11 & [$-$0.59, 0.38] & [$-$1.52, 1.30] & [$-$1.13, 0.92] & [$-$2.22, 1.94] & no \\
 & 4 & 32 & $-$2.07 & [$-$3.35, $-$0.80] & [$-$3.30, $-$0.91] & \multicolumn{2}{c}{descriptive} & -- \\
 & 4 & 64 & $-$0.18 & [$-$0.85, 0.48] & [$-$1.31, 1.02] & [$-$1.59, 1.22] & [$-$2.18, 1.64] & no \\
 & 4 & 256 & $-$0.12 & [$-$1.24, 1.00] & [$-$1.34, 1.23] & [$-$2.49, 2.25] & [$-$2.12, 1.64] & no \\
\midrule
across & 1 & 32 & $-$3.56 & [$-$5.27, $-$1.85] & [$-$4.49, $-$2.68] & \multicolumn{2}{c}{descriptive} & -- \\
 & 1 & 64 & $-$2.05 & [$-$3.16, $-$0.94] & [$-$2.80, $-$1.33] & [$-$4.41, 0.31] & [$-$3.11, $-$1.02] & no \\
 & 1 & 256 & +0.47 & [$-$0.01, 0.96] & [$-$0.12, 1.06] & [$-$0.56, 1.50] & [$-$0.32, 1.30] & yes \\
 & 2 & 32 & $-$3.25 & [$-$5.40, $-$1.10] & [$-$4.18, $-$2.33] & \multicolumn{2}{c}{descriptive} & -- \\
 & 2 & 64 & $-$1.74 & [$-$3.01, $-$0.46] & [$-$2.69, $-$0.87] & [$-$4.44, 0.97] & [$-$3.10, $-$0.51] & no \\
 & 2 & 256 & +0.79 & [$-$0.18, 1.75] & [0.07, 1.46] & [$-$1.26, 2.83] & [$-$0.26, 1.78] & no \\
 & 4 & 32 & $-$3.34 & [$-$5.05, $-$1.62] & [$-$4.30, $-$2.42] & \multicolumn{2}{c}{descriptive} & -- \\
 & 4 & 64 & $-$1.83 & [$-$2.75, $-$0.90] & [$-$2.61, $-$1.10] & [$-$3.79, 0.14] & [$-$2.99, $-$0.75] & no \\
 & 4 & 256 & +0.70 & [0.37, 1.02] & [0.08, 1.28] & [0.01, 1.38] & [$-$0.14, 1.52] & yes \\
\bottomrule
\end{tabular*}
\caption{\textbf{Text-matched control.} PACO, 184 held-out queries, DeiT-Tiny, seeds 5--9. The reference is
the validation-picked code computed with the query at $d_0$ numbers (FiLM at one and two, compiled weights at four
within categories; the query head across categories); the query-blind code is the validation-picked standardized
projection at $d$ numbers (the wider reader at 32 within categories). The registered quantity adjusts the original gap by the effect of standardization measured on the same hardware. Passing requires both family-level lower bounds
above $-$1 AP. Rows at $d=32$ are descriptive.}
\label{tab:sup:standardization}
\end{table*}

\section{GQA questions}
\label{sup:gqa}

On GQA \cite{hudson2019gqa} the interface carries one to four numbers from DeiT-Tiny (224 pixels, the whole image
padded) to a reader that answers balanced binary questions; the question is a pooled text embedding as on PACO. The
test questions are 34,534 binary questions of the seen detailed types on 9,321 test images, disjoint from the
training images; accuracy is pooled over questions, intervals are a paired 95\% $t$ interval over seeds 5--9 and a
bootstrap over images. The validation-picked code computed with the query leads the query-blind projection, a reader
of the question alone, and the two standardized controls at every width (\cref{tab:sup:gqa}; every interval of
both kinds above zero). The query-blind projection scores 55.31 to 56.60 and the reader of the
question alone 57.13; with standardized text they score 56.65 to 60.54 and 60.50.

\begin{table}[!htbp]
\centering\footnotesize
\setlength{\tabcolsep}{2pt}\begin{tabular*}{\columnwidth}{@{\extracolsep{\fill}}llccc@{}}
\toprule
 & comparison & gap & seed CI & bootstrap CI \\
\midrule
\multicolumn{5}{@{}l}{\textit{GQA, seen types on unseen images}} \\
$d=1$ & \FiLMsix over \Blind & +8.12 %
 & [6.59%
, 9.65%
] & [7.66%
, 8.62%
] \\
$d=1$ & \FiLMsix over text only$^{\mathrm{S}}$ & +3.46 %
 & [1.96%
, 4.97%
] & [3.08%
, 3.86%
] \\
$d=2$ & \QLinF over \Blind & +8.30 %
 & [7.46%
, 9.14%
] & [7.76%
, 8.82%
] \\
$d=2$ & \QLinF over text only$^{\mathrm{S}}$ & +3.11 %
 & [2.90%
, 3.31%
] & [2.63%
, 3.60%
] \\
$d=4$ & \QHead over \Blind & +7.82 %
 & [7.53%
, 8.12%
] & [7.31%
, 8.34%
] \\
$d=4$ & \QHead over \Blind$^{\mathrm{S}}$ & +3.88 %
 & [3.33%
, 4.43%
] & [3.49%
, 4.25%
] \\
\bottomrule
\end{tabular*}

\caption{Accuracy gains on seen GQA types on new images, seeds 5--9, with 95\% seed and
image intervals. The original projection comparison is exploratory. Of the two registered standardized
controls ($S$), we show the stronger at each width. On the originally registered
held-out types all models score near chance.}
\label{tab:gqaouter}
\end{table}

On seen types the exploratory lead over the original projection ranges from 7.82 %
 to 8.30 %
 accuracy points.
Standardizing the text improves both controls. The question alone is the stronger of
the two at the two narrowest widths (\cref{tab:gqaouter}).

\paragraph{Question types and the registered test.}
The original GQA test designated ten held-out question types. All models scored near chance
(50 to 54\%) and the lower bound of the text-only model's 95\% image bootstrap
interval exceeded 50\%, meeting the registered diagnostic. We therefore cannot use those types to distinguish the models.
The standardized-text study specified seen types on new images for its test. For either
standardized control to explain away the advantage, both 95\% upper bounds on the lead over
that control had to fall below two points for all 13 query-aware models at each of the three
widths. Neither control met this requirement. Comparisons with the original, unstandardized
controls are exploratory.

\begin{table*}[!tp]
\centering\footnotesize
\begin{tabular*}{\textwidth}{@{\extracolsep{\fill}}rlccccc@{}}
\toprule
$d$ & code computed with the query & accuracy & over \Blind & over text only & over \Blind$^S$ & over text only$^S$ \\
\midrule
1 & FiLM & 63.97 & +8.12 [6.59, 9.65] & +6.84 [5.49, 8.20] & +7.32 [5.71, 8.93] & +3.46 [1.96, 4.97] \\
2 & generated projection & 63.61 & +8.30 [7.46, 9.14] & +6.48 [6.13, 6.84] & +4.82 [4.27, 5.36] & +3.11 [2.90, 3.31] \\
4 & query head & 64.42 & +7.82 [7.53, 8.12] & +7.30 [6.87, 7.73] & +3.88 [3.33, 4.43] & +3.92 [3.53, 4.31] \\
\bottomrule
\end{tabular*}
\caption{\textbf{GQA binary questions.} Accuracy (\%) on 34,534 questions of seen types on unseen images
and the lead over each named control, with 95\% seed intervals. Models stay near chance on the
originally registered held-out types. $S$: standardized text. Runs: the GQA study (codes computed with the query,
\Blind, text only) and the text-matched study (standardized controls), DeiT-Tiny, seeds 5--9.}
\label{tab:sup:gqa}
\end{table*}

\section{Full experimental protocol}
\label{sup:protocol}

\paragraph{Data and optimization.}
The PACO task scores attribute-object pairs unseen during training, using a fixed 50k-crop training subset and the
same cached crops, labels and pooled text features for all arms. Queries for training are drawn from seen pairs.
The seen-query validation split selects learning rates. The original sampler uses five queries per crop.
The dense sampler instead takes all annotated seen queries in the crop's category, up to 16.
The third sampler in \cref{sup:widthstudy} retains five queries but changes which negatives are drawn. Training uses 224-pixel crops for three epochs. AdamW has weight decay 0.01, global gradient-norm clipping at 1, linear warm-up and cosine decay.
Pretrained backbone parameters use 0.1 times the learning rate of new parameters. Every backbone block is trainable.
The reader is initialized first from each seed so that its initial weights agree across arms. Its sole text input is
the pooled embedding of the scored query. For $k=2$ the compiler's hypernetwork is an MLP $768\to512\to2048$ whose
outputs are the eight $8\times8$ cores and eight 192-dimensional LayerNorm deltas, with 1,444,352 parameters. Both entropy models, \ES and \ESQ, use a rate weight of $10^{-4}$ per bit.

\paragraph{Initial width sweep.}
The initial sweep uses $d\in\{4,16,64,256\}$ and seeds 0--2. Learning rate is selected on validation seed 0 from
$\{3\cdot10^{-4},10^{-3},3\cdot10^{-3}\}$, with edge picks flagged and not extended. A full-width validity reference
uses a dot-product readout on the same host and data. The blind nonlinear reader at $d=256$ scores 54.00 AP,
within 1 AP of this reference's 54.87 AP. A gap compares the compiler to the best control
by its mean across seeds. The strongest control is fixed for the paired seed interval and reselected within each
query bootstrap.

\paragraph{Robustness checks and reuse of training runs.}
The robustness rule was recorded before additional runs, after the initial width sweep had been inspected. It
uses $d\in\{4,16\}$, selection by mean validation AP over seeds 0--2 and final evaluation on seeds 0--4. The initial
grid is $\{3\cdot10^{-4},10^{-3},3\cdot10^{-3},10^{-2}\}$, extended to $10^{-4}$ below or to $3\cdot10^{-2}$ and
$10^{-1}$ above until the optimum is interior. All picks were interior to the initial grid. It reused 50 trainings
from the width sweep and added 90, admitting reused runs only when their identities, recorded values and cache
checks matched. The measured gaps are +6.95 at $d=4$ and +2.04 at $d=16$ (\cref{tab:perseed}); test-best learning
rates for the controls are in \cref{sup:testbest}.

\paragraph{Exploratory recipe selection.}
Four changes (\cref{tab:screen}) were screened at $d=4$ on seeds 0--2: six compiled blocks, twelve compiled blocks, a rank-16 core,
and six epochs for every arm. The depth and rank changes each have a static twin of matching architecture; the
longer schedule applies to all arms. Gaps from the strongest corresponding controls were 11.30, 11.00, 9.09 and
7.31 AP, against 7.24 for the original recipe. The largest screen gap selects the six-block compiler. All its
controls and a report-only two-block compiler are then retrained on seeds 5--9 at fixed rates, without reusing
screen trainings. The six-block compiler met the prespecified target of a gap of at least 8 AP with both lower bounds positive. \Cref{tab:sup:recipe} reports every arm. The static-twin interval is computed from the full-precision
per-seed values; \cref{tab:sup:recipe} rounds them, and the rounded values give a lower bound of 13.63.

\begin{table}[!htbp]
\centering\small
\setlength{\tabcolsep}{4pt}
\begin{tabular}{@{}lccc@{}}
\toprule
change to \QCtwo & AP & gap & query CI \\
\midrule
compile six blocks & 53.96 %
 & +11.30 %
 & [9.53%
, 13.25%
] \\
compile twelve blocks & 53.67 %
 & +11.00 %
 & [9.27%
, 12.86%
] \\
rank-16 core & 51.76 %
 & +9.09 %
 & [7.69%
, 10.53%
] \\
six epochs, every arm & 53.75 %
 & +7.31 %
 & [5.64%
, 9.00%
] \\
\midrule
none (two blocks) & 49.90 & +7.24 %
 & \\
\bottomrule
\end{tabular}

\caption{Compiling six or twelve blocks raises the gap most, while six epochs for every arm leave it almost
unchanged. Recipe screen at $d=4$ (DeiT-Tiny, seeds 0--2, exploratory). Gap and query interval against the strongest
control of each variant, which is \QLin in every row (trained for six epochs in the row ``six epochs, every arm'').}
\label{tab:screen}
\end{table}

\begin{figure}[t]
\centering
\begin{tikzpicture}
\begin{axis}[width=\columnwidth, height=4.6cm, xmode=log, log basis x=2,
  xtick={1,2,4,8,16}, xticklabels={1,2,4,8,16}, xlabel={interface width $d$}, ylabel={unseen AP},
  ymin=36, ymax=53, legend columns=5, legend style={at={(0.5,1.02)}, anchor=south, font=\scriptsize, draw=none},
  tick label style={font=\scriptsize}, label style={font=\small}, grid=major, grid style={black!10}]
\addplot[thick, mark=*, color=cvprblue] coordinates {(1,50.78) (2,49.28) (4,50.18) (8,50.62) (16,51.55)};
\addlegendentry{\QCtwo}
\addplot[mark=square*, color=black!70] coordinates {(1,39.71) (2,38.92) (4,43.23) (8,45.87) (16,49.51)};
\addlegendentry{\QLin}
\addplot[mark=triangle*, color=black!50] coordinates {(1,40.68) (2,38.88) (4,41.01) (8,44.64) (16,46.58)};
\addlegendentry{\QG}
\addplot[mark=diamond*, color=orange!80!black] coordinates {(1,43.52) (2,38.75) (4,42.57) (8,49.73) (16,50.57)};
\addlegendentry{\ESQ}
\addplot[mark=o, dashed, mark options={solid,fill=white}, color=black!60] coordinates {(1,38.15) (2,38.05) (4,39.14) (8,44.84) (16,49.36)};
\addlegendentry{\Blind}
\end{axis}
\end{tikzpicture}
\caption{The compiled encoder stays near 50 AP while every control falls from $d=16$ to $d=2$. Accuracy against
interface width for the two-block compiler and four controls (DeiT-Tiny, PACO unseen AP,
seeds 0--4; $d=1$, 2 and 8 from the exploratory study that selected $d=2$, $d=4$ and 16 from the
robustness study). Codes are unquantized except \ESQ's, so the curve is not rate-matched. The held-out width
curve in \cref{tab:width} is a separate evaluation with six compiled blocks (\cref{sup:fixedwidth}).}
\label{fig:sup:dose}
\end{figure}
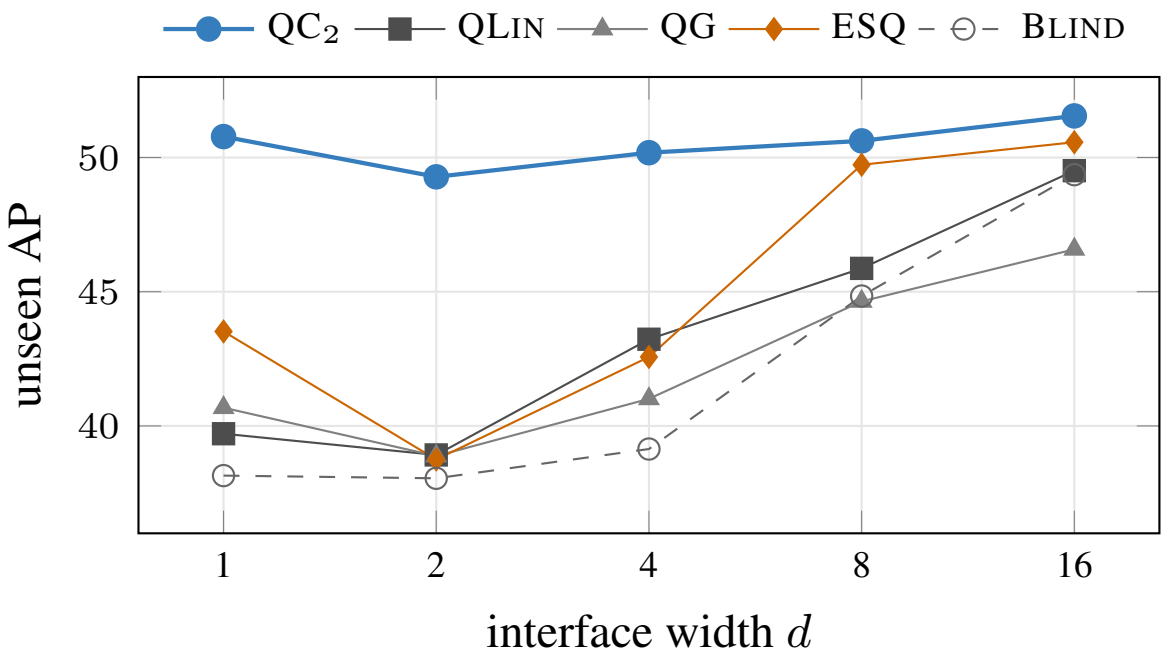

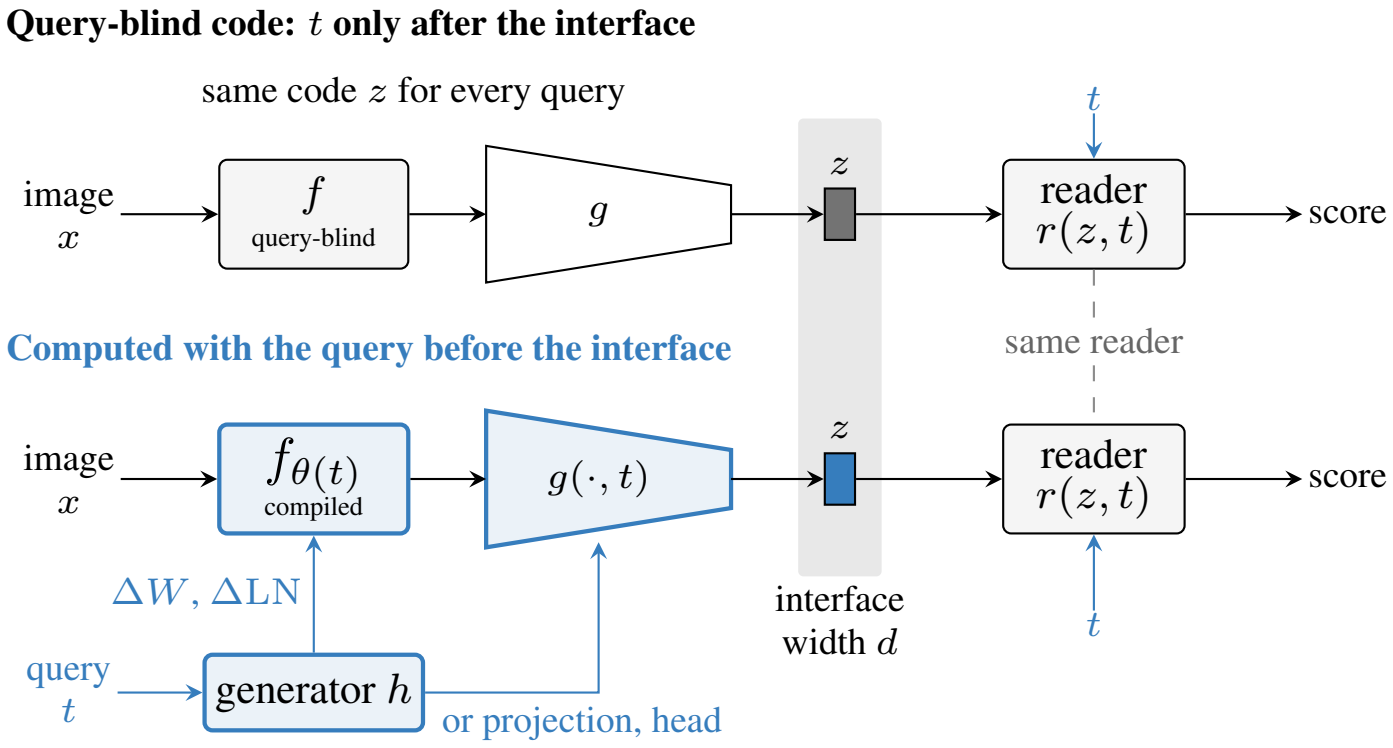
\begin{figure*}[!tp]
\centering
\begin{tikzpicture}[x=1.2cm, y=1.13cm, font=\footnotesize, >=stealth,
  box/.style={draw, rounded corners=1.5pt, minimum height=0.72cm, align=center, inner sep=2pt},
  lab/.style={font=\scriptsize, align=center, inner sep=1pt},
  qry/.style={cvprblue}]
\fill[black!9, rounded corners=1pt] (4.32,0.18) rectangle (4.78,2.86);
\node[lab, anchor=north] at (4.55,0.16) {interface\\width $d$};
\node[font=\scriptsize\bfseries, anchor=west] at (-0.15,3.40) {Query-blind code: $t$ only after the interface};
\node[lab] (x1) at (0.3,2.30) {image\\$x$};
\node[box, minimum width=1.25cm, fill=black!4] (f1) at (1.65,2.30) {$f$\\[-2pt]{\tiny query-blind}};
\draw[fill=white] (2.6,2.70) -- (3.95,2.47) -- (3.95,2.13) -- (2.6,1.90) -- cycle;
\node[lab] at (3.22,2.30) {$g$};
\node[draw, fill=black!55, minimum width=0.2cm, minimum height=0.34cm, inner sep=0pt] (z1) at (4.55,2.30) {};
\node[lab, anchor=south] at (4.55,2.50) {$z$};
\node[box, minimum width=1.2cm, fill=black!4] (r1) at (5.95,2.30) {reader\\[-2pt]$r(z,t)$};
\node[lab] (s1) at (7.35,2.30) {score};
\draw[->] (x1) -- (f1); \draw[->] (f1) -- (2.6,2.30); \draw[->] (3.95,2.30) -- (z1); \draw[->] (z1) -- (r1); \draw[->] (r1) -- (s1);
\node[lab, anchor=south] at (2.2,2.87) {same code $z$ for every query};
\node[lab, qry, anchor=south] at (5.95,2.87) {$t$};
\draw[qry, ->] (5.95,2.89) -- (r1.north);
\draw[black!45, dashed] (r1.south) -- node[lab, black!60, fill=white, inner sep=1pt] {same reader} (5.95,1.14);
\node[font=\scriptsize\bfseries, anchor=west, cvprblue] at (-0.15,1.5) {Computed with the query before the interface};
\node[lab] (x2) at (0.3,0.75) {image\\$x$};
\node[box, minimum width=1.25cm, draw=cvprblue, thick, fill=cvprblue!10] (f2) at (1.65,0.75) {{\normalsize $f_{\theta(t)}$}\\[-2pt]{\tiny compiled}};
\draw[fill=cvprblue!10, draw=cvprblue, thick] (2.6,1.15) -- (3.95,0.92) -- (3.95,0.58) -- (2.6,0.35) -- cycle;
\node[lab] at (3.22,0.75) {$g(\cdot,t)$};
\node[draw, fill=cvprblue, minimum width=0.2cm, minimum height=0.34cm, inner sep=0pt] (z2) at (4.55,0.75) {};
\node[lab, anchor=south] at (4.55,0.95) {$z$};
\node[box, minimum width=1.2cm, fill=black!4] (r2) at (5.95,0.75) {reader\\[-2pt]$r(z,t)$};
\node[lab] (s2) at (7.35,0.75) {score};
\draw[->] (x2) -- (f2); \draw[->] (f2) -- (2.6,0.75); \draw[->] (3.95,0.75) -- (z2); \draw[->] (z2) -- (r2); \draw[->] (r2) -- (s2);
\node[box, minimum width=1.25cm, minimum height=0.5cm, draw=cvprblue, thick, fill=cvprblue!10] (h) at (1.65,-0.5) {generator $h$};
\node[lab, qry] (t2) at (0.3,-0.5) {query\\$t$};
\draw[qry, ->] (t2) -- (h);
\draw[qry, ->] (h) -- node[lab, qry, anchor=east, xshift=-1pt] {$\Delta W$, $\Delta\mathrm{LN}$} (f2.south);
\draw[qry, ->] (h.east) -| (3.22,0.38);
\node[lab, qry, anchor=north west] at ([xshift=2pt, yshift=-1.5pt]h.east) {or projection, head};
\node[lab, qry, anchor=north] at (5.95,0.0) {$t$};
\draw[qry, ->] (5.95,-0.02) -- (r2.south);
\end{tikzpicture}
\caption{\textbf{A query-blind code and a code computed with the query, read by the same reader.} Top: the sender
lacks the query; one code $z$ serves every query, and the query embedding $t$ enters only the reader. Bottom: the
sender holds the query; a generator $h$ reads $t$ and emits weight and LayerNorm updates for the compiled blocks
(query compilation), or a projection or head computed with $t$ acts on a query-blind feature.}
\label{fig:sup:compiler}
\end{figure*}

\paragraph{Exploratory selection of a narrower width.}
The narrower-width extension evaluates $d\in\{1,2,8\}$ with five seeds and selects $d=2$ for fresh-seed evaluation.
The added widths and recipe variants are exploratory. For $d=2$, \Blind, \QG, \QLin and \ESQ retain their earlier
learning rates; the static twin's rate is selected on validation seeds 0--2 and then fixed. On seeds 5--9 the two-block compiler met the target of a gap of at least 8 AP
with a positive seed lower bound.
\Cref{tab:sup:dose} gives all evaluated arms. \Cref{fig:sup:dose} plots the combined width sweep,
and \cref{fig:sup:compiler} shows where each model uses the query.

\paragraph{Backbone scale.}
DeiT-Small and DeiT-Base use the two-block construction, with output dimensions adjusted to backbone width.
The controls are \Blind, \QG and \QLin. Learning rates are selected by mean validation AP over seeds 0--2 from
$\{3\cdot10^{-4},10^{-3},3\cdot10^{-3}\}$ and extended until interior. Evaluation uses five seeds at $d=4$ and three
at $d=16,256$. On both backbones the seed lower bound at $d=4$ is positive, meeting the scale criterion.
\Cref{tab:sup:small,tab:sup:base,tab:sup:scaleintervals} give the scores and intervals.

\paragraph{Comparable runs.}
A comparison requires every scheduled run to finish. We check each run against the specified model,
width, rate, seed, training rules, cache and pretrained weights. For reused runs we also check the digest and reported values.
All narrow models share a rebuilt cache. The older full-width studies used earlier text features,
so their absolute AP values are not directly comparable.

\paragraph{Computation.}\label{sup:compute}
Folding moves weight generation outside the image forward pass. Each new query still requires
a hypernetwork pass and another evaluation of the compiled blocks. In the two-block
Tiny setting, the blind image pass costs 2.149 GFLOPs. Scoring another query on the
same encoded image costs 0.16--1.6 MFLOPs for \Blind, 0.27--1.8 for the low-rank
projection \QLin, 44--46 for \QG and 371--373 for \QCtwo across widths 4 to 256.
Relative to \Blind, the low-rank projection adds 0.11--0.12 MFLOPs per crop--query pair
and the resampler adds 44.0.

For the full-rank projection \QLinF at four numbers we can count matrix operations
directly from \cref{sec:method}. Generating $G(t)$ takes
$768\cdot256+256\cdot(4\cdot384)=\text{589,824}$ multiply-adds per new query.
Given cached $e$ and $M_0e$, the product $G(t)e$ takes another $4\cdot384=\text{1,536}$
per crop. For one crop this is about 1.18 MFLOPs per new query counting two operations
per multiply-add, excluding elementwise operations and the reader.

Training used 4.76 GPU-hours for the initial sweep, 4.13 for robustness, 2.34 for fresh-seed recipe evaluation,
10.13 for Small and 11.52 for Base.

\subsection{Estimated rates of the entropy bottlenecks}
\label{sup:entropy}
The entropy-bottleneck codes \ES and \ESQ report the ideal code length of their entropy model (bits per image-query),
not a measured bitstream. In the final-layer interface \ES uses 13.8 and 48.4 bits and \ESQ 11.4 and 41.0 bits at
$d=4$ and 16 in the two-block robustness study. In the equal-bit study an entropy-coded run enters a budget $b$ only if
its average test rate under that model is at most $b$ (\cref{sup:originalbits}); every other code in the study has a
fixed rate.

\subsection{Control learning rates selected on test data}
\label{sup:testbest}
Choosing each control's learning rate by its \emph{test}
score, which favours the controls, gives compilation at $d=4$ an estimated gap of +7.24 %
 ([$-$1.22%
, 15.70%
]) on DeiT-Tiny, where with three seeds the interval includes zero, and leads of +6.44 %
 ([3.43%
, 9.44%
]) on DeiT-Small and
+9.54 %
 ([6.73%
, 12.35%
]) on DeiT-Base (seeds 0--2).

\setlength{\floatsep}{6pt plus 1pt minus 1pt}
\setlength{\textfloatsep}{12pt plus 1pt minus 1pt}
\section{Original PACO comparisons by seed}
\label{sup:perseed}
\label{sup:width}
\label{sup:strong}

The initial sweep asked how the gap changes as the interface widens.
\Cref{tab:sup:sweep,tab:sup:widthgaps} give the three-seed results with the initial
validation rule. The robustness check expands selection to three validation seeds and
evaluation to five. \Cref{tab:perseed} includes the later entropy baselines.
Scores are test AP with 95\% intervals unless indicated otherwise. Learning rates (lr)
come from validation. Subscripts on the compiler (\QCtwo) and its static twin (\Stwo)
give the number of modified blocks.

Two settings selected in exploratory comparisons were evaluated on fresh seeds 5--9 with
rates fixed in advance. \Cref{tab:sup:recipe} tests the six-block recipe and includes the
two-block compiler for reference only. \Cref{tab:sup:dose} tests the narrower interface.
For larger backbones, \cref{tab:sup:small,tab:sup:base,tab:sup:scaleintervals} report
five seeds at $d=4$ and three at wider interfaces. Dashes mark seeds outside the design.

\begin{table}[!htbp]
\centering\footnotesize
\setlength{\tabcolsep}{1.35pt}
\begin{tabular}{@{}lllllllll@{}}
\toprule
arm & $d$ & lr & mean & seed 0 & seed 1 & seed 2 & seed 3 & seed 4 \\
\midrule
\Blind & 4 & $10^{-3}$ & 39.14 & 38.72 & 39.20 & 39.16 & 40.16 & 38.46 \\
\Stwo & 4 & $10^{-3}$ & 39.29 & 39.55 & 39.12 & 39.09 & 39.19 & 39.48 \\
\QCtwo & 4 & $10^{-3}$ & 50.18 & 49.70 & 50.05 & 49.97 & 50.66 & 50.52 \\
\QG & 4 & $10^{-3}$ & 41.01 & 40.25 & 42.40 & 39.71 & 41.08 & 41.61 \\
\QLin & 4 & $3\cdot10^{-3}$ & 43.23 & 42.80 & 46.03 & 39.17 & 43.11 & 45.04 \\
\ES & 4 & $10^{-3}$ & 38.57 %
 & 38.03 & 39.14 & 39.44 & 38.03 & 38.20 \\
\ESQ & 4 & $10^{-3}$ & 42.57 %
 & 40.75 & 43.57 & 43.36 & 43.97 & 41.22 \\
\Blind & 16 & $3\cdot10^{-3}$ & 49.36 & 49.31 & 49.70 & 49.70 & 48.83 & 49.26 \\
\Stwo & 16 & $10^{-3}$ & 48.98 & 50.34 & 49.61 & 48.66 & 47.93 & 48.36 \\
\QCtwo & 16 & $10^{-3}$ & 51.55 & 51.21 & 51.71 & 50.69 & 51.58 & 52.55 \\
\QG & 16 & $10^{-3}$ & 46.58 & 45.93 & 47.17 & 45.99 & 46.82 & 46.98 \\
\QLin & 16 & $3\cdot10^{-3}$ & 49.51 & 50.42 & 50.35 & 49.26 & 48.67 & 48.83 \\
\ES & 16 & $3\cdot10^{-3}$ & 47.29 %
 & 47.76 & 47.04 & 47.70 & 47.25 & 46.72 \\
\ESQ & 16 & $3\cdot10^{-3}$ & 50.57 %
 & 50.56 & 51.53 & 49.82 & 50.89 & 50.03 \\
\bottomrule
\end{tabular}
\caption{Robustness and entropy-baseline extension, seeds 0--4. No test score selects a learning rate.}
\label{tab:perseed}
\end{table}

\begin{table}[!htbp]
\centering\footnotesize
\setlength{\tabcolsep}{1.35pt}
\begin{tabular}{@{}llllll@{}}
\toprule
arm & $d$ & lr & mean & seed CI & query CI \\
\midrule
\Blind & 4 & $3\cdot10^{-3}$ & 39.88 & [37.73, 42.04] & [35.61, 44.46] \\
\Stwo & 4 & $10^{-3}$ & 39.25 & [38.62, 39.89] & [34.92, 43.96] \\
\QCtwo & 4 & $10^{-3}$ & 49.90 & [49.45, 50.36] & [45.55, 54.46] \\
\QG & 4 & $10^{-3}$ & 40.79 & [37.25, 44.32] & [36.43, 45.45] \\
\QLin & 4 & $3\cdot10^{-3}$ & 42.67 & [34.13, 51.20] & [38.31, 47.35] \\
\Blind & 16 & $10^{-3}$ & 49.14 & [47.71, 50.57] & [44.81, 53.79] \\
\Stwo & 16 & $10^{-3}$ & 49.54 & [47.44, 51.63] & [45.15, 54.28] \\
\QCtwo & 16 & $10^{-3}$ & 51.21 & [49.94, 52.47] & [46.90, 55.74] \\
\QG & 16 & $10^{-3}$ & 46.36 & [44.63, 48.10] & [42.05, 50.98] \\
\QLin & 16 & $3\cdot10^{-3}$ & 50.01 & [48.40, 51.63] & [45.70, 54.66] \\
\Blind & 64 & $10^{-3}$ & 52.66 & [51.50, 53.83] & [48.41, 57.16] \\
\Stwo & 64 & $10^{-3}$ & 52.41 & [51.84, 52.97] & [48.08, 56.95] \\
\QCtwo & 64 & $10^{-3}$ & 53.38 & [51.45, 55.30] & [49.00, 58.02] \\
\QG & 64 & $10^{-3}$ & 48.20 & [47.18, 49.23] & [43.77, 52.89] \\
\QLin & 64 & $10^{-3}$ & 52.62 & [52.15, 53.08] & [48.24, 57.20] \\
\Blind & 256 & $10^{-3}$ & 54.00 & [52.50, 55.51] & [49.77, 58.48] \\
\Stwo & 256 & $10^{-3}$ & 54.19 & [53.12, 55.26] & [49.97, 58.58] \\
\QCtwo & 256 & $10^{-3}$ & 54.34 & [54.08, 54.59] & [50.04, 58.72] \\
\QG & 256 & $10^{-3}$ & 49.70 & [47.66, 51.73] & [45.33, 54.34] \\
\QLin & 256 & $10^{-3}$ & 53.91 & [52.83, 54.98] & [49.62, 58.29] \\
\Head & 256 & $10^{-3}$ & 54.87 & [53.92, 55.82] & [50.70, 59.19] \\
\bottomrule
\end{tabular}
\caption{All arms of the initial width sweep, including the full-width dot-product reference (Head).}
\label{tab:sup:sweep}
\end{table}

\begin{table}[!htbp]
\centering\footnotesize
\setlength{\tabcolsep}{1.35pt}
\begin{tabular}{@{}lllll@{}}
\toprule
$d$ & control & gap & seed CI & query CI \\
\midrule
4 & \QLin & 7.24 %
 & [$-$1.22%
, 15.70%
] & [5.96%
, 8.58%
] \\
16 & \QLin & 1.19 %
 & [0.32%
, 2.06%
] & [0.22%
, 2.21%
] \\
64 & \Blind & 0.71 %
 & [$-$1.37%
, 2.80%
] & [$-$0.14%
, 1.71%
] \\
256 & \Stwo & 0.14 %
 & [$-$0.99%
, 1.27%
] & [$-$0.48%
, 0.72%
] \\
\bottomrule
\end{tabular}
\caption{Compiler minus strongest control in the initial sweep.}
\label{tab:sup:widthgaps}
\end{table}

\begin{table}[!htbp]
\centering\footnotesize
\setlength{\tabcolsep}{1.35pt}
\begin{tabular}{@{}llllllll@{}}
\toprule
arm & lr & mean & seed 5 & seed 6 & seed 7 & seed 8 & seed 9 \\
\midrule
\QCsix & $10^{-3}$ & 53.61 & 53.02 & 53.70 & 53.67 & 53.59 & 54.08 \\
\Ssix & $10^{-3}$ & 39.41 & 38.66 & 39.39 & 39.43 & 40.16 & 39.41 \\
\Blind & $10^{-3}$ & 39.64 & 39.14 & 39.94 & 39.47 & 39.53 & 40.10 \\
\Stwo & $10^{-3}$ & 39.21 & 38.67 & 38.62 & 39.70 & 40.35 & 38.72 \\
\QG & $10^{-3}$ & 41.42 & 39.23 & 41.29 & 43.36 & 42.39 & 40.82 \\
\QLin & $3\cdot10^{-3}$ & 42.54 & 44.01 & 40.95 & 43.71 & 44.31 & 39.71 \\
\QCtwo & $10^{-3}$ & 50.80 & 50.62 & 50.84 & 50.52 & 51.46 & 50.54 \\
\bottomrule
\end{tabular}
\caption{Six-block recipe evaluation. Static twins of both depths join the late-conditioning controls.}
\label{tab:sup:recipe}
\end{table}

\begin{table}[!htbp]
\centering\footnotesize
\setlength{\tabcolsep}{1.35pt}
\begin{tabular}{@{}llllllll@{}}
\toprule
arm & lr & mean & seed 5 & seed 6 & seed 7 & seed 8 & seed 9 \\
\midrule
\QCtwo & $10^{-3}$ & 49.90 %
 & 48.73 & 50.44 & 49.83 & 49.48 & 51.03 \\
\Blind & $10^{-3}$ & 37.68 %
 & 38.06 & 38.24 & 37.02 & 37.13 & 37.96 \\
\QLin & $3\cdot10^{-4}$ & 38.83 %
 & 39.63 & 38.27 & 38.80 & 38.65 & 38.81 \\
\QG & $3\cdot10^{-4}$ & 38.69 %
 & 38.04 & 37.93 & 38.81 & 38.24 & 40.43 \\
\ESQ & $10^{-3}$ & 37.56 %
 & 39.10 & 35.97 & 39.90 & 32.62 & 40.22 \\
\Stwo & $3\cdot10^{-4}$ & 37.78 %
 & 38.01 & 37.47 & 38.06 & 37.60 & 37.74 \\
\bottomrule
\end{tabular}
\caption{Two-number fresh-seed evaluation. The static twin was tuned on separate validation seeds before evaluation.}
\label{tab:sup:dose}
\end{table}

\begin{table}[!htbp]
\centering\footnotesize
\setlength{\tabcolsep}{1.35pt}
\begin{tabular}{@{}lllllllll@{}}
\toprule
arm & $d$ & lr & mean & seed 0 & seed 1 & seed 2 & seed 3 & seed 4 \\
\midrule
\Blind & 4 & $10^{-3}$ & 39.33 %
 & 40.03 & 39.49 & 38.01 & 39.52 & 39.61 \\
\QCtwo & 4 & $10^{-3}$ & 50.66 %
 & 51.40 & 50.25 & 50.71 & 49.68 & 51.28 \\
\QG & 4 & $10^{-3}$ & 41.76 %
 & 40.81 & 40.20 & 41.01 & 42.54 & 44.23 \\
\QLin & 4 & $3\cdot10^{-3}$ & 44.33 %
 & 45.72 & 44.45 & 42.88 & 42.51 & 46.10 \\
\Blind & 16 & $3\cdot10^{-3}$ & 50.10 %
 & 48.89 & 51.07 & 50.34 & \multicolumn{1}{c}{\textendash} & \multicolumn{1}{c}{\textendash} \\
\QCtwo & 16 & $10^{-3}$ & 52.65 %
 & 52.93 & 52.58 & 52.43 & \multicolumn{1}{c}{\textendash} & \multicolumn{1}{c}{\textendash} \\
\QG & 16 & $10^{-3}$ & 46.41 %
 & 47.36 & 45.62 & 46.24 & \multicolumn{1}{c}{\textendash} & \multicolumn{1}{c}{\textendash} \\
\QLin & 16 & $3\cdot10^{-3}$ & 50.05 %
 & 50.80 & 51.05 & 48.30 & \multicolumn{1}{c}{\textendash} & \multicolumn{1}{c}{\textendash} \\
\Blind & 256 & $10^{-3}$ & 54.73 %
 & 54.53 & 54.56 & 55.09 & \multicolumn{1}{c}{\textendash} & \multicolumn{1}{c}{\textendash} \\
\QCtwo & 256 & $10^{-3}$ & 55.18 %
 & 55.04 & 54.37 & 56.14 & \multicolumn{1}{c}{\textendash} & \multicolumn{1}{c}{\textendash} \\
\QG & 256 & $10^{-3}$ & 51.05 %
 & 51.36 & 51.35 & 50.43 & \multicolumn{1}{c}{\textendash} & \multicolumn{1}{c}{\textendash} \\
\QLin & 256 & $10^{-3}$ & 54.85 %
 & 54.89 & 54.13 & 55.53 & \multicolumn{1}{c}{\textendash} & \multicolumn{1}{c}{\textendash} \\
\bottomrule
\end{tabular}
\caption{DeiT-Small scores and validation-selected learning rates.}
\label{tab:sup:small}
\end{table}

\begin{table}[!htbp]
\centering\footnotesize
\setlength{\tabcolsep}{1.35pt}
\begin{tabular}{@{}lllllllll@{}}
\toprule
arm & $d$ & lr & mean & seed 0 & seed 1 & seed 2 & seed 3 & seed 4 \\
\midrule
\Blind & 4 & $10^{-3}$ & 39.97 %
 & 40.01 & 39.91 & 40.43 & 39.36 & 40.11 \\
\QCtwo & 4 & $10^{-3}$ & 51.73 %
 & 52.25 & 51.51 & 51.30 & 51.34 & 52.23 \\
\QG & 4 & $3\cdot10^{-4}$ & 40.06 %
 & 38.91 & 39.44 & 39.36 & 40.72 & 41.87 \\
\QLin & 4 & $3\cdot10^{-3}$ & 41.91 %
 & 42.61 & 43.16 & 40.68 & 40.00 & 43.09 \\
\Blind & 16 & $10^{-3}$ & 49.86 %
 & 50.49 & 49.90 & 49.21 & \multicolumn{1}{c}{\textendash} & \multicolumn{1}{c}{\textendash} \\
\QCtwo & 16 & $10^{-3}$ & 52.56 %
 & 52.85 & 52.56 & 52.28 & \multicolumn{1}{c}{\textendash} & \multicolumn{1}{c}{\textendash} \\
\QG & 16 & $10^{-3}$ & 44.56 %
 & 45.10 & 44.05 & 44.54 & \multicolumn{1}{c}{\textendash} & \multicolumn{1}{c}{\textendash} \\
\QLin & 16 & $10^{-3}$ & 49.19 %
 & 50.48 & 48.79 & 48.30 & \multicolumn{1}{c}{\textendash} & \multicolumn{1}{c}{\textendash} \\
\Blind & 256 & $10^{-3}$ & 55.44 %
 & 55.39 & 55.28 & 55.65 & \multicolumn{1}{c}{\textendash} & \multicolumn{1}{c}{\textendash} \\
\QCtwo & 256 & $10^{-3}$ & 56.65 %
 & 56.45 & 56.64 & 56.88 & \multicolumn{1}{c}{\textendash} & \multicolumn{1}{c}{\textendash} \\
\QG & 256 & $10^{-3}$ & 49.25 %
 & 49.73 & 48.50 & 49.52 & \multicolumn{1}{c}{\textendash} & \multicolumn{1}{c}{\textendash} \\
\QLin & 256 & $10^{-3}$ & 55.47 %
 & 55.64 & 55.26 & 55.52 & \multicolumn{1}{c}{\textendash} & \multicolumn{1}{c}{\textendash} \\
\bottomrule
\end{tabular}
\caption{DeiT-Base scores and validation-selected learning rates.}
\label{tab:sup:base}
\end{table}

\begin{table}[!htbp]
\centering\footnotesize
\setlength{\tabcolsep}{1.35pt}
\begin{tabular}{@{}llllll@{}}
\toprule
backbone & $d$ & control & gap & seed CI & query CI \\
\midrule
Small & 4 & \QLin & 6.33 %
 & [4.95%
, 7.72%
] & [5.12%
, 7.61%
] \\
Small & 16 & \Blind & 2.55 %
 & [$-$0.74%
, 5.84%
] & [1.46%
, 3.49%
] \\
Small & 256 & \QLin & 0.33 %
 & [$-$0.27%
, 0.93%
] & [$-$0.56%
, 1.13%
] \\
Base & 4 & \QLin & 9.82 %
 & [8.36%
, 11.28%
] & [8.20%
, 11.50%
] \\
Base & 16 & \Blind & 2.70 %
 & [1.82%
, 3.58%
] & [1.32%
, 4.20%
] \\
Base & 256 & \QLin & 1.18 %
 & [0.38%
, 1.99%
] & [0.21%
, 2.01%
] \\
\bottomrule
\end{tabular}
\caption{Scale-check compiler minus strongest control, with paired seed and query-bootstrap intervals.}
\label{tab:sup:scaleintervals}
\end{table}

\section{RefCOCO+}

\label{sup:refcoco}

The whole image is resized to 336 pixels and represented by its final CLS token and the mean of patch tokens inside
each candidate box. The same narrow projection and reader score each box, followed by a softmax over the image's
boxes. The metric is top-1 expression accuracy when at least two other candidate boxes share the target's category.
Training runs for 8 epochs. Controls include text-guided token selection (TopK) and a resampler restricted to the
box's own tokens. Learning rates use the robustness grid and extension rule, with validation seeds 0--2 and five
evaluation seeds. All picks are interior and no selected run diverged. The prespecified positive-gap rule requires
both seed and expression-bootstrap lower bounds above zero. The six-block compiler and its static twin are compared at
$d=4$ with five controls trained under the same protocol (\cref{tab:sup:refcoco}).

\begin{table}[!htbp]
\centering\footnotesize
\setlength{\tabcolsep}{1.35pt}
\begin{tabular}{@{}lllllllll@{}}
\toprule
arm & $d$ & lr & mean & seed 0 & seed 1 & seed 2 & seed 3 & seed 4 \\
\midrule
\Blind & 4 & $3\cdot10^{-3}$ & 47.62 & 46.50 & 47.59 & 48.95 & 47.63 & 47.40 \\
\Stwo & 4 & $3\cdot10^{-3}$ & 46.88 & 46.33 & 47.66 & 46.40 & 46.74 & 47.26 \\
\QG & 4 & $10^{-3}$ & 58.40 & 57.91 & 57.80 & 59.20 & 58.64 & 58.48 \\
\TopK & 4 & $10^{-3}$ & 49.59 & 49.25 & 50.22 & 50.12 & 48.68 & 49.67 \\
\QLin & 4 & $3\cdot10^{-3}$ & 53.24 & 51.93 & 53.93 & 53.05 & 53.38 & 53.89 \\
\bottomrule
\end{tabular}
\caption{RefCOCO+ top-1 accuracy (percent) of the controls at $d=4$; the six-block arms are given in the text.}
\label{tab:sup:refcoco}
\end{table}

\paragraph{Six compiled blocks.} Per-seed test top-1 accuracy (seeds 0--4): six-block compiler at learning rate $10^{-3}$, 60.69, 60.32,
59.55, 60.43, 59.56 (mean 60.11); six-block static twin at $3\cdot10^{-3}$, 47.29, 47.97, 48.21, 47.73, 47.05 (mean
47.65). Both picks are interior. A prespecified secondary analysis split the test expressions into 1,474 spatial and
5,433 appearance expressions; the six-block compiler's advantage over \QG does not differ between them (difference $-$0.10,
seed interval [$-$1.61, 1.41]).

\setlength{\floatsep}{12pt plus 2pt minus 2pt}
\setlength{\textfloatsep}{17pt plus 2pt minus 4pt}
\setlength{\intextsep}{7pt plus 1pt minus 1pt}
\section{Held-out queries and the six-block two-number run}
\label{sup:heldout}

\paragraph{Held-out pairs.} The held-out set contains every PACO attribute-object pair that satisfies three
conditions. It is not among the 921 pairs that earlier studies trained on, scored or text-encoded. Its attribute and its
category each occur in at least one training pair. Among the test crops it has at least three positives and at least
three reliable negatives of the same category. The earlier query set also required at least 20 training positives per
pair, and every pair meeting that floor was already in use, so the held-out pairs are rarer: they have at most
19 training positives (median 11) and between 3 and 18 test positives (median 4).
The rule reads labels only. It gives 184 pairs, 78 of them with at least five test positives. The rule, the
criterion and, for the two compiled arms and five controls, the arms, learning rates and seeds were written down before
the list was generated, and the list was fixed before any model was scored on it; no learning rate, recipe or width was
chosen on these pairs. The two entropy controls were added afterwards, as described below. The runs use the arms,
learning rates and seeds 5--9 of the six-block evaluation, and each run's score on the original test queries equals
that of the earlier run with the same arm and seed.

\begin{table}[!htbp]
\centering\footnotesize
\setlength{\tabcolsep}{1.35pt}
\begin{tabular}{@{}llccccccc@{}}
\toprule
 & & \multicolumn{6}{c}{184 held-out pairs} & original test \\
\cmidrule(lr){3-8}\cmidrule(l){9-9}
arm & lr & mean & seed 5 & seed 6 & seed 7 & seed 8 & seed 9 & mean \\
\midrule
\QCsix & $10^{-3}$ & \textbf{32.60} & 32.21 & 31.94 & 32.16 & 33.97 & 32.70 & 53.61 \\
\QCtwo & $10^{-3}$ & 29.12 & 30.25 & 28.66 & 29.18 & 28.79 & 28.75 & 50.80 \\
\QLin & $3\cdot10^{-3}$ & 23.12 & 23.50 & 23.31 & 23.01 & 23.73 & 22.07 & 42.54 \\
\ESQ & $10^{-3}$ & 22.90 & 23.56 & 22.84 & 22.61 & 22.49 & 22.98 & 42.97 \\
\QG & $10^{-3}$ & 22.72 & 21.24 & 23.91 & 23.56 & 22.11 & 22.75 & 41.42 \\
\Ssix & $10^{-3}$ & 21.66 & 21.62 & 20.58 & 21.49 & 21.97 & 22.66 & 39.41 \\
\Blind & $10^{-3}$ & 21.55 & 20.78 & 21.34 & 22.29 & 22.07 & 21.27 & 39.64 \\
\Stwo & $10^{-3}$ & 21.32 & 23.00 & 20.26 & 20.77 & 21.29 & 21.27 & 39.21 \\
\ES & $10^{-3}$ & 19.51 & 20.29 & 19.27 & 18.71 & 19.46 & 19.79 & 38.49 \\
\bottomrule
\end{tabular}
\caption{On the held-out pairs the six-block compiled encoder scores highest on every seed. PACO AP at $d=4$ on
DeiT-Tiny, seeds 5--9, with the learning rates of the six-block evaluation. The last column gives the same runs on the
173 original test queries.}
\label{tab:sup:heldout}
\end{table}

\paragraph{Gaps on the held-out pairs.} The strongest of the seven controls on the held-out pairs is \QLin
(23.12 AP); \ESQ follows at 22.90 AP, and \ES scores 19.51 AP. The six-block compiler leads the strongest
control by 9.47 AP (seed interval [8.34, 10.60], query interval [7.45, 11.05]), which meets the prespecified criterion of a gap of at least 8 AP with both lower bounds positive;
each bootstrap draw reselects the strongest of the seven controls. \ES and \ESQ were scored on the held-out pairs
after the other five controls. Their arms, learning rates and seeds are those of the original evaluation, the
criterion is the one above with seven controls, and they had not been scored on these pairs before. With the five
controls scored first the query interval is [7.49, 11.27]. On the 78 pairs with at least five test positives the gap is
11.00 AP (seed interval [9.01, 12.99], query interval [7.34, 14.11]). The prespecified comparison for the two-block compiler, read against the five controls scored first, gives
6.00 AP (seed interval [5.05, 6.95], query interval [4.30, 7.64]), with both lower bounds positive. Six compiled blocks are 3.47 AP (seed interval [1.99, 4.95], query interval [2.22, 4.67])
above two. Every arm scores 18 to 22 AP lower than on the original test queries
(\cref{tab:sup:heldout}); each gap is a paired difference on the same pairs and crops.

\paragraph{Six compiled blocks at two numbers.} This run combines the six-block recipe with $d=2$. It was chosen
after the six-block $d=4$ and the two-block $d=2$ results on the same test queries, so it is exploratory.
It uses the original test queries, marked $\dagger$ in the main text. On seeds 5--9 the six-block compiler reaches 53.03 AP, 14.20 AP above the strongest control, \QLin (seed interval [12.57, 15.83], query interval [11.88, 16.45]), and it is 3.13 AP above the two-block compiler ([1.91, 4.35], [2.21, 4.14])
(\cref{tab:sup:d2six}). Its learning rate, $10^{-3}$, is interior to its grid. The six-block static twin first
picked the lowest rate of its grid, $10^{-4}$; extending the grid to $3\cdot10^{-5}$ and $10^{-5}$ left the pick
at $10^{-4}$ (validation AP 38.85 against 34.36 and 34.24). The other arms keep the learning rates of the
two-block $d=2$ evaluation.

\begin{table}[!htbp]
\centering\footnotesize
\setlength{\tabcolsep}{1.35pt}
\begin{tabular}{@{}llcccccc@{}}
\toprule
arm & lr & seed 5 & seed 6 & seed 7 & seed 8 & seed 9 & mean \\
\midrule
\QCsix & $10^{-3}$ & 52.63 & 52.95 & 54.00 & 51.27 & 54.32 & \textbf{53.03} \\
\QCtwo & $10^{-3}$ & 48.73 & 50.44 & 49.83 & 49.48 & 51.03 & 49.90 \\
\QLin & $3\cdot10^{-4}$ & 39.63 & 38.27 & 38.80 & 38.65 & 38.81 & 38.83 \\
\QG & $3\cdot10^{-4}$ & 38.04 & 37.93 & 38.81 & 38.24 & 40.43 & 38.69 \\
\Ssix & $10^{-4}$ & 37.63 & 38.12 & 38.09 & 37.86 & 37.77 & 37.89 \\
\Stwo & $3\cdot10^{-4}$ & 38.01 & 37.47 & 38.06 & 37.60 & 37.74 & 37.78 \\
\Blind & $10^{-3}$ & 38.06 & 38.24 & 37.02 & 37.13 & 37.96 & 37.68 \\
\bottomrule
\end{tabular}
\caption{With six compiled blocks at $d=2$ the compiled encoder scores highest on every seed. PACO AP on the
original test queries, DeiT-Tiny, seeds 5--9; an exploratory run ($\dagger$).}
\label{tab:sup:d2six}
\end{table}

\setlength{\intextsep}{12pt plus 2pt minus 2pt}
\section{Full-width readouts}

\label{sup:fullwidth}

These studies read the encoder at full width, where the interface does not constrain the code. Pooled late fusion
(H0) scores global features against the text. The dense late head (H0d) adds a nonlinear query-conditioned
classifier. Static@k and QC@k adapt the last $k$ blocks with a constant or query input. Ez@k is a non-foldable early
cross-attention reference. Scores are means with standard deviations over three seeds. The studies use their own
caches and readers, so absolute scores are not comparable with the narrow-interface tables. On PACO and
RefCOCO+ the models score within a few points of each other at full width
(\cref{tab:sup:fullwidth,tab:sup:refwide,tab:sup:refwidedino}). The two RefCOCO+ tables use
DeiT-Tiny and DINOv2-S, respectively. On CLEVR-CoGenT test B the two-block compiler scores
79.68 against 65.59 for its static twin in two-alternative accuracy (\cref{tab:sup:binding}).

\begin{table}[!htbp]
\centering\footnotesize
\setlength{\tabcolsep}{4pt}
\begin{tabular}{@{}lll@{}}
\toprule
arm & lr & primary score \\
\midrule
H0 & $10^{-3}$ & 54.94 $\pm$ 0.31 \\
H0d & $10^{-3}$ & 54.34 $\pm$ 0.39 \\
Static-rank@2 (rank 235) & $10^{-3}$ & 54.74 $\pm$ 0.62 \\
Static@2 & $10^{-3}$ & 54.77 $\pm$ 0.30 \\
Static@6 & $10^{-3}$ & 55.14 $\pm$ 0.31 \\
Static@12 & $10^{-3}$ & 55.06 $\pm$ 0.26 \\
QC@2 & $3\cdot10^{-3}$ & 54.71 $\pm$ 0.23 \\
QC@6 & $10^{-3}$ & 56.85 $\pm$ 0.19 \\
QC@12 & $10^{-3}$ & 57.32 $\pm$ 0.24 \\
Ez@2 & $10^{-3}$ & 54.94 $\pm$ 0.24 \\
Ez@6 & $10^{-3}$ & 55.32 $\pm$ 0.21 \\
Ez@12 & $10^{-3}$ & 55.01 $\pm$ 0.78 \\
\bottomrule
\end{tabular}
\caption{PACO full-width AP across injection depths and reference architectures.}
\label{tab:sup:fullwidth}
\end{table}

\begin{table}[!htbp]
\centering\footnotesize
\setlength{\tabcolsep}{4pt}
\begin{tabular}{@{}llll@{}}
\toprule
arm & lr & primary score & novel combos \\
\midrule
H0 & $3\cdot10^{-3}$ & 65.70 $\pm$ 0.69 & 62.04 \\
H0d & $10^{-3}$ & 74.49 $\pm$ 6.06 & 67.01 \\
Static@2 & $3\cdot10^{-3}$ & 65.59 $\pm$ 0.77 & 61.97 \\
Static@12 & $3\cdot10^{-4}$ & 68.15 $\pm$ 0.30 & 64.98 \\
QC@2 & $3\cdot10^{-4}$ & 79.68 $\pm$ 0.41 & 70.47 \\
QC@6 & $10^{-3}$ & 80.75 $\pm$ 0.35 & 72.16 \\
QC@12 & $10^{-4}$ & 79.78 $\pm$ 0.27 & 70.78 \\
Ez@2 & $10^{-3}$ & 81.58 $\pm$ 0.91 & 74.52 \\
Ez@12 & $10^{-3}$ & 84.03 $\pm$ 0.49 & 77.82 \\
\bottomrule
\end{tabular}
\caption{CLEVR-CoGenT test-B two-alternative accuracy and novel-combination accuracy.}
\label{tab:sup:binding}
\end{table}

\begin{table}[!htbp]
\centering\footnotesize
\setlength{\tabcolsep}{4pt}
\begin{tabular}{@{}lll@{}}
\toprule
arm & test $\ge3$ & test all \\
\midrule
H0 & 61.33 $\pm$ 0.27 & 64.30 $\pm$ 0.38 \\
H0d & 62.09 $\pm$ 0.28 & 64.93 $\pm$ 0.14 \\
Static@2 & 61.82 $\pm$ 0.29 & 64.68 $\pm$ 0.21 \\
Static@12 & 61.81 $\pm$ 0.45 & 64.72 $\pm$ 0.18 \\
QC@2 & 62.16 $\pm$ 0.61 & 65.10 $\pm$ 0.41 \\
QC@12 & 63.47 $\pm$ 0.30 & 66.24 $\pm$ 0.19 \\
Ez@2 & 61.63 $\pm$ 0.28 & 64.71 $\pm$ 0.29 \\
Ez@12 & 62.01 $\pm$ 0.13 & 64.81 $\pm$ 0.18 \\
\bottomrule
\end{tabular}
\caption{Full-width RefCOCO+ accuracy, DeiT-Tiny. The primary slice has at least three boxes of the target category.}
\label{tab:sup:refwide}
\end{table}

\begin{table}[!htbp]
\centering\footnotesize
\setlength{\tabcolsep}{4pt}
\begin{tabular}{@{}lll@{}}
\toprule
arm & test $\ge3$ & test all \\
\midrule
H0 & 70.29 $\pm$ 0.38 & 72.87 $\pm$ 0.24 \\
H0d & 70.73 $\pm$ 0.19 & 73.20 $\pm$ 0.20 \\
Static@2 & 70.18 $\pm$ 0.26 & 72.68 $\pm$ 0.36 \\
Static@4 & 70.01 $\pm$ 0.19 & 72.62 $\pm$ 0.27 \\
QC@2 & 71.37 $\pm$ 0.16 & 73.82 $\pm$ 0.07 \\
QC@4 & 71.43 $\pm$ 0.22 & 74.00 $\pm$ 0.07 \\
Ez@2 & 70.56 $\pm$ 0.21 & 73.15 $\pm$ 0.15 \\
Ez@4 & 70.90 $\pm$ 0.18 & 73.31 $\pm$ 0.05 \\
\bottomrule
\end{tabular}
\caption{Full-width RefCOCO+ accuracy, DINOv2-S, with the same primary slice.}
\label{tab:sup:refwidedino}
\end{table}

\section{Larger backbones and new seeds}
\label{sup:encoders}

The six-block recipe at $d=4$ was rerun on DeiT-Tiny with five new seeds, 10--14, and trained on DeiT-Small
and DeiT-Base with seeds 5--9. All runs are scored on the 184 held-out PACO pairs using the
criterion in \cref{sup:heldout} (a gap of at least 8 AP with both lower bounds positive).
The scale comparisons fixed their criterion before training and are exploratory. The recipe and width were
chosen on DeiT-Tiny and transferred unchanged to the larger backbones; learning rates were selected on seen-query validation for each backbone.
The strongest control is taken over five controls, \Blind, \QG, \QLin and the static twins of both depths; the entropy
bottlenecks \ES and \ESQ use a separate training loop and were not run here. The new DeiT-Tiny seeds and both larger
backbones meet the criterion, and pooling the new seeds with seeds 5--9 from \cref{sup:heldout} gives a gap of 9.12 %
over ten seeds (\cref{tab:sup:encoders}). An independent recomputation from the raw runs with separate code gives the same values for every row.

\begin{table}[!htb]
\centering\footnotesize\setlength{\tabcolsep}{2.5pt}
\begin{tabular*}{\columnwidth}{@{\extracolsep{\fill}}lcccccc@{}}
\toprule
DeiT & seeds & \QCsix & $C^*$ & gap & seed CI & query CI \\
\midrule
Tiny & 10--14 & 32.94 %
 & 24.17 %
 & \textbf{+8.77%
} & [7.46%
,10.09%
] & [6.80%
,10.90%
] \\
Tiny & 5--14 & 32.77 %
 & 23.65 %
 & \textbf{+9.12%
} & [8.41%
,9.84%
] & [7.34%
,11.11%
] \\
Small & 5--9 & 34.47 %
 & 24.00 %
 & \textbf{+10.47%
} & [8.60%
,12.35%
] & [8.22%
,12.52%
] \\
Base & 5--9 & 36.02 %
 & 22.30 %
 & \textbf{+13.71%
} & [12.48%
,14.94%
] & [11.26%
,16.15%
] \\
\bottomrule
\end{tabular*}
\caption{\textbf{Six compiled blocks meet the held-out criterion on new DeiT-Tiny seeds, DeiT-Small and DeiT-Base.} PACO AP
on the 184 held-out pairs at $d=4$; $C^*$ is the strongest of five controls, \QLin except on DeiT-Base (\QG). The 5--14 row pools the
new seeds with seeds 5--9. Intervals are 95\%.}
\label{tab:sup:encoders}
\end{table}

\section{Widths with the original sampler}
\label{sup:fixedwidth}

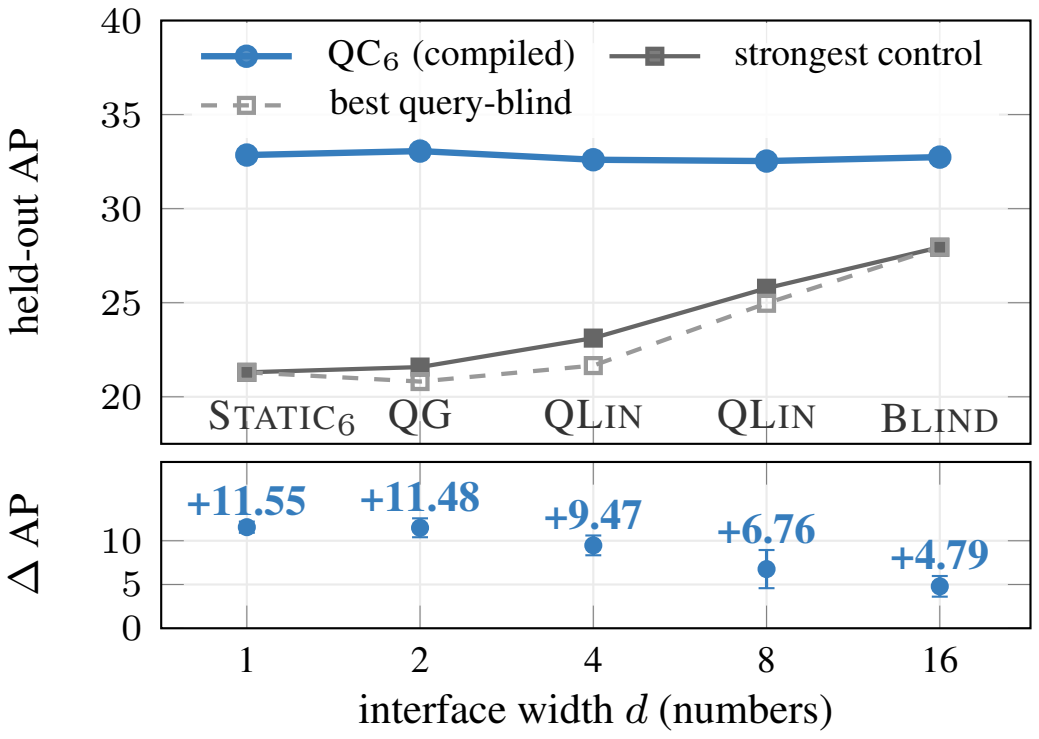
\begin{figure}[!htbp]
\centering
\begin{tikzpicture}
\begin{axis}[name=ap, xmode=log, log basis x=2, xmin=0.71, xmax=23, xtick={1,2,4,8,16}, scale only axis, width=5.75cm, height=2.8cm, xticklabels={},
  ymin=17.5, ymax=40, ytick={20,25,30,35,40}, ylabel={held-out AP}, tick label style={font=\scriptsize},
  label style={font=\footnotesize}, ylabel style={at={(axis description cs:-0.12,0.5)}, anchor=south},
  grid=major, grid style={black!8}, clip=false,
  legend columns=2, legend style={at={(0.5,0.995)}, anchor=north, font=\scriptsize, draw=none, fill=white, fill opacity=0.85, text opacity=1, inner sep=1pt, row sep=-1pt, column sep=4pt}]
\addplot[very thick, mark=*, mark size=1.6pt, color=cvprblue] coordinates {(1,32.85) (2,33.06) (4,32.60) (8,32.53) (16,32.74)};
\addlegendentry{\QCsix (compiled)}
\addplot[thick, mark=square*, mark size=1.4pt, color=black!60] coordinates {(1,21.30) (2,21.58) (4,23.12) (8,25.77) (16,27.95)};
\addlegendentry{strongest control}
\addplot[thick, dashed, mark=square, mark size=1.4pt, mark options={solid, fill=white}, color=black!40] coordinates {(1,21.30) (2,20.81) (4,21.66) (8,24.97) (16,27.95)};
\addlegendentry{best query-blind}
\node[font=\footnotesize, black!80, anchor=west, inner sep=0pt] at (axis cs:0.85,18.9) {\Ssix};
\node[font=\footnotesize, black!80, anchor=center, inner sep=0pt] at (axis cs:2,18.9) {\QG};
\node[font=\footnotesize, black!80, anchor=center, inner sep=0pt] at (axis cs:4,18.9) {\QLin};
\node[font=\footnotesize, black!80, anchor=center, inner sep=0pt] at (axis cs:8,18.9) {\QLin};
\node[font=\footnotesize, black!80, anchor=center, inner sep=0pt] at (axis cs:16,18.9) {\Blind};
\end{axis}
\begin{axis}[at={(ap.south west)}, anchor=north west, yshift=-0.12cm, xmode=log, log basis x=2, xmin=0.71, xmax=23, xtick={1,2,4,8,16}, scale only axis, width=5.75cm, height=1.1cm,
  xticklabels={1,2,4,8,16}, xlabel={interface width $d$ (numbers)}, ylabel={$\Delta$ AP},
  ymin=0, ymax=19, ytick={0,5,10}, tick label style={font=\scriptsize}, label style={font=\footnotesize},
  ylabel style={at={(axis description cs:-0.12,0.5)}, anchor=south}, xlabel shift=-3pt, grid=major, grid style={black!8}, clip=false]
\addplot[only marks, mark=*, mark size=1.5pt, color=cvprblue, error bars/.cd, y dir=both, y explicit, error bar style={line width=0.6pt}, error mark options={rotate=90, mark size=1.5pt}] coordinates {(1,11.55) +- (0,0) -= (0,0.64) += (0,0.64) (2,11.48) +- (0,0) -= (0,1.08) += (0,1.08) (4,9.47) +- (0,0) -= (0,1.13) += (0,1.13) (8,6.76) +- (0,0) -= (0,2.18) += (0,2.18) (16,4.79) +- (0,0) -= (0,1.18) += (0,1.18)};
\node[font=\footnotesize\bfseries, cvprblue, anchor=south, inner sep=1pt] at (axis cs:1,12.19) {+11.55};
\node[font=\footnotesize\bfseries, cvprblue, anchor=south, inner sep=1pt] at (axis cs:2,12.57) {+11.48};
\node[font=\footnotesize\bfseries, cvprblue, anchor=south, inner sep=1pt] at (axis cs:4,10.60) {+9.47};
\node[font=\footnotesize\bfseries, cvprblue, anchor=south, inner sep=1pt] at (axis cs:8,8.94) {+6.76};
\node[font=\footnotesize\bfseries, cvprblue, anchor=south, inner sep=1pt] at (axis cs:16,5.97) {+4.79};
\end{axis}
\end{tikzpicture}
\caption{\textbf{Fixed sampler: held-out AP and gap by interface width.} The six-block compiled encoder and the
strongest of five controls at each width, and their gap with its 95\% seed interval; the numbers are those of
\cref{tab:width} (184 held-out pairs, DeiT-Tiny, seeds 5--9, original sampler).}
\label{fig:sup:fixedwidth}
\end{figure}

\Cref{fig:sup:fixedwidth} plots the gap at each width. \Cref{tab:sup:fixedwidth} gives all models in the fixed-sampler width comparison (184 pairs, seeds
5--9, original sampler). Widths 2 and 4 reuse the held-out runs of \cref{sup:heldout}; widths 1, 8 and 16 are new
runs with learning rates selected on seen-query validation (seeds 0--2) or reused from earlier stages. An independent calculation from the raw runs gives the same means, gaps and intervals at every width.

\begin{table}[!htbp]
\centering\scriptsize\setlength{\tabcolsep}{1.25pt}
\begin{tabular*}{\columnwidth}{@{\extracolsep{\fill}}rcccccccc@{}}
\toprule
$d$ & \QCsix & \QCtwo & \Blind & \Stwo & \Ssix & \QG & \QLin & \QCtwo$-C^*$ \\
\midrule
1 & 32.85 & 29.63 & 20.70 & 21.29 & 21.30 & 21.11 & 20.62 & +8.33 [6.84, 9.82] \\
2 & 33.06 & 29.26 & 19.23 & 20.81 & 20.11 & 21.58 & 20.89 & +7.68 [7.19, 8.18] \\
4 & 32.60 & 29.12 & 21.55 & 21.32 & 21.66 & 22.72 & 23.12 & +6.00 [5.05, 6.95] \\
8 & 32.53 & 30.63 & 24.42 & 24.02 & 24.97 & 24.17 & 25.77 & +4.86 [3.44, 6.27] \\
16 & 32.74 & 29.49 & 27.95 & 27.68 & 27.38 & 25.92 & 27.87 & +1.54 [0.77, 2.31] \\
\bottomrule
\end{tabular*}
\caption{\textbf{Held-out AP of every arm at every width.} DeiT-Tiny, PACO, 184 held-out pairs, seeds 5--9; the last
column is the two-block compiler minus the strongest of the five controls, with its 95\% seed interval.}
\label{tab:sup:fixedwidth}
\end{table}

\begin{table}[!htbp]
\centering\footnotesize
\setlength{\tabcolsep}{2pt}
\begin{tabular*}{\columnwidth}{@{\extracolsep{\fill}}rcccccc@{}}
\toprule
$d$ & \QCsix & best blind & $C^*$ & gap & seed CI & query CI \\
\midrule
1 & 32.85 %
 & 21.30%
$^{\mathrm{s6}}$ & 21.30%
$^{\mathrm{s6}}$ & \textbf{+11.55%
} & [10.90%
, 12.19%
] & [8.88%
, 13.71%
] \\
2 & 33.06 %
 & 20.81%
$^{\mathrm{s2}}$ & 21.58%
$^{\mathrm{g}}$ & \textbf{+11.48%
} & [10.40%
, 12.57%
] & [9.22%
, 13.90%
] \\
4 & 32.60 %
 & 21.66%
$^{\mathrm{s6}}$ & 23.12%
$^{\mathrm{l}}$ & \textbf{+9.47%
} & [8.34%
, 10.60%
] & [7.49%
, 11.27%
] \\
8 & 32.53 %
 & 24.97%
$^{\mathrm{s6}}$ & 25.77%
$^{\mathrm{l}}$ & \textbf{+6.76%
} & [4.59%
, 8.94%
] & [4.80%
, 8.59%
] \\
16 & 32.74 %
 & 27.95%
$^{\mathrm{b}}$ & 27.95%
$^{\mathrm{b}}$ & \textbf{+4.79%
} & [3.61%
, 5.97%
] & [3.12%
, 6.10%
] \\
\bottomrule
\end{tabular*}

\caption{\textbf{Fixed sampler: the compiled encoder against the strongest control at each width.} PACO held-out AP
(184 queries), DeiT-Tiny, seeds 5--9, original sampler. Best blind: the best of \Blind and both static twins. $C^*$:
the strongest of five controls, these three, \QG and \QLin. Superscripts name the arm: b \Blind, s2 \Stwo, s6
\Ssix, g \QG, l \QLin. Intervals are 95\%.}
\label{tab:width}
\end{table}

\section{Architecture and training pairs at four numbers}
\label{sup:architectures}

This exploratory comparison trains each model at $d=4$ with two samplers. The original sampler (orig.) draws most training pairs from other
object categories; the dense sampler pairs every crop with all annotated seen queries of its category, up to 16.
Learning rates for the dense column were selected on seed 0 over $\{3\cdot10^{-4},10^{-3},3\cdot10^{-3}\}$ by
seen-query validation AP and extended once at an edge; the original sampler uses the earlier validation choices.
For within-category ranking we use the sampler with higher mean validation AP over the five
final runs ($\ast$ in \cref{tab:sup:architectures}). Dense sampling wins for every model. For
cross-category ranking we use the original sampler throughout because it supplies negatives
from other categories. In \cref{tab:sup:groups}, \emph{best before} denotes the query-aware
model selected on validation. Recomputing means, gaps and seed intervals from individual
runs reproduces the original table to two decimals. Query-bootstrap intervals come from
that table.

\begin{table}[!htbp]
\centering\footnotesize\setlength{\tabcolsep}{2pt}
\begin{tabular*}{\columnwidth}{@{\extracolsep{\fill}}llcccccc@{}}
\toprule
arm & sampler & lr & val & T-W & T-X & H-W & H-X \\
\midrule
\QCsix & orig. & $10^{-3}$ & 56.66 & 53.61 & 33.09 & 32.60 & 11.10 \\
 & dense$^\ast$ & $3\cdot10^{-3}$ & 61.68 & 58.56 & 12.61 & 39.88 & 6.05 \\
\QCtwo & orig. & $10^{-3}$ & 53.13 & 50.80 & 30.89 & 29.12 & 9.81 \\
 & dense$^\ast$ & $10^{-3}$ & 60.53 & 58.67 & 12.19 & 39.27 & 5.56 \\
\FiLMsix & orig. & $10^{-3}$ & 54.94 & 52.00 & 30.07 & 32.06 & 9.90 \\
 & dense$^\ast$ & $10^{-3}$ & 62.20 & 59.07 & 12.24 & 40.80 & 5.90 \\
\QLinF & orig. & $10^{-3}$ & 58.19 & 54.63 & 38.56 & 35.03 & 16.58 \\
 & dense$^\ast$ & $3\cdot10^{-3}$ & 62.10 & 58.42 & 12.70 & 40.89 & 5.89 \\
\QHead & orig. & $10^{-3}$ & 55.85 & 53.80 & 38.08 & 32.51 & 15.38 \\
 & dense$^\ast$ & $10^{-3}$ & 62.03 & 58.03 & 12.47 & 40.63 & 5.78 \\
\ESQ & orig. & $10^{-3}$ & 45.10 & 42.97 & 25.04 & 22.90 & 6.72 \\
 & dense$^\ast$ & $3\cdot10^{-3}$ & 56.99 & 54.97 & 10.73 & 34.17 & 4.02 \\
\QG & orig. & $10^{-3}$ & 43.23 & 41.42 & 21.52 & 22.72 & 5.54 \\
 & dense$^\ast$ & $10^{-3}$ & 56.27 & 53.78 & 10.13 & 32.37 & 3.36 \\
\QLin & orig. & $3\cdot10^{-3}$ & 43.54 & 42.54 & 17.34 & 23.12 & 4.17 \\
 & dense$^\ast$ & $3\cdot10^{-3}$ & 53.43 & 51.42 & 9.80 & 29.40 & 3.21 \\
\Blind & orig. & $10^{-3}$ & 40.17 & 39.64 & 16.67 & 21.55 & 4.76 \\
 & dense$^\ast$ & $3\cdot10^{-3}$ & 50.35 & 48.57 & 8.76 & 27.20 & 2.41 \\
\Ssix & orig. & $10^{-3}$ & 39.99 & 39.41 & 16.76 & 21.66 & 4.75 \\
 & dense$^\ast$ & $3\cdot10^{-3}$ & 50.32 & 48.27 & 8.77 & 27.15 & 2.41 \\
\Stwo & orig. & $10^{-3}$ & 40.17 & 39.21 & 16.72 & 21.32 & 4.93 \\
 & dense$^\ast$ & $3\cdot10^{-3}$ & 50.23 & 48.15 & 8.65 & 26.71 & 2.28 \\
\ES & orig. & $10^{-3}$ & 40.22 & 38.49 & 16.83 & 19.51 & 4.30 \\
 & dense$^\ast$ & $3\cdot10^{-3}$ & 50.63 & 48.26 & 8.95 & 26.76 & 2.55 \\
\bottomrule
\end{tabular*}
\caption{\textbf{Every arm under both samplers at $d=4$.} Five-seed means (seeds 5--9). val: seen-query validation AP;
T: the original test queries, 173 for W and 183 for X; H: the 184 held-out queries; W: within-category; X:
cross-category.}
\label{tab:sup:architectures}
\end{table}

\begin{table*}[!tp]
\centering\footnotesize\setlength{\tabcolsep}{4pt}
\begin{tabular*}{\textwidth}{@{\extracolsep{\fill}}lllccc@{}}
\toprule
reading & comparison & arms & gap & seed CI & query CI \\
\midrule
held-out, within & best before $-$ best query-blind & \FiLMsix $-$ \Blind & +13.60 & [11.43, 15.78] & [10.96, 16.25] \\
 & \QCsix $-$ best query-blind & \QCsix $-$ \Blind & +12.68 & [10.57, 14.79] & [10.31, 15.13] \\
 & \QCsix $-$ best restricted or blind & \QCsix $-$ \ESQ & +5.72 & [4.34, 7.09] & [4.22, 7.31] \\
held-out, cross & best before $-$ best query-blind & \QLinF $-$ \Stwo & +11.66 & [10.30, 13.01] & [9.55, 13.85] \\
 & \QCsix $-$ best query-blind & \QCsix $-$ \Stwo & +6.17 & [5.42, 6.92] & [4.60, 7.87] \\
 & \QCsix $-$ best restricted or blind & \QCsix $-$ \ESQ & +4.38 & [3.44, 5.33] & [3.11, 5.79] \\
test, within & best before $-$ best query-blind & \FiLMsix $-$ \Blind & +10.51 & [9.06, 11.96] & [8.56, 12.63] \\
 & \QCsix $-$ best query-blind & \QCsix $-$ \Blind & +9.99 & [9.10, 10.88] & [8.02, 12.00] \\
 & \QCsix $-$ best restricted or blind & \QCsix $-$ \ESQ & +3.59 & [2.64, 4.53] & [2.70, 4.54] \\
test, cross & best before $-$ best query-blind & \QLinF $-$ \ES & +21.74 & [20.54, 22.94] & -- \\
 & \QCsix $-$ best query-blind & \QCsix $-$ \ES & +16.27 & [14.89, 17.64] & -- \\
 & \QCsix $-$ best restricted or blind & \QCsix $-$ \ESQ & +8.05 & [5.13, 10.96] & -- \\
\bottomrule
\end{tabular*}
\caption{\textbf{Comparisons at four numbers.} Paired 95\% seed intervals (df 4) and query-bootstrap intervals
for fixed pairs. The two named models stay fixed in each draw, even for comparisons with
the best model in a group. Original cross-category scores have no per-query values. Test: the original test queries,
173 within and 183 across categories.}
\label{tab:sup:groups}
\end{table*}

\paragraph{TIE and VG-LAW at the same interface.} We reconstructed TIE \cite{thirukovalluru2025tie}, which runs the
attention of every encoder block over image and text keys, and VG-LAW \cite{su2023vglaw}, which generates the
attention projections of every block from the text, in DeiT-Tiny. Both receive the same pooled text vector and send four numbers to the same reader.
We use the same training recipe, final seeds and sampler selection as in \cref{tab:sup:architectures}.
We select learning rates on seed 0 with the same grid for both samplers. The earlier models
retain their original validation choices for the original sampler. Aggregating all models
together reproduced the earlier scores to two decimals. An independent recomputation also
reproduced every score and comparison. \Cref{tab:sup:adaptations} applies the 3 AP rule.
Across categories with the original sampler, compiled weights lead TIE. Against VG-LAW the gap
falls short of 3 AP and the query interval extends beyond the equivalence margin, so the rule
establishes neither a lead nor equivalence.
For cross-category results on the original queries only seed intervals are available.

\begin{table}[!htbp]
\centering\footnotesize\setlength{\tabcolsep}{2pt}
\begin{tabular*}{\columnwidth}{@{\extracolsep{\fill}}llcccccc@{}}
\toprule
arm & sampler & lr & val & T-W & T-X & H-W & H-X \\
\midrule
TIE & orig. & $10^{-3}$ & 50.37 & 47.53 & 27.45 & 26.46 & 7.34 \\
 & dense$^\ast$ & $10^{-3}$ & 61.13 & 58.53 & 12.31 & 39.80 & 5.31 \\
VG-LAW & orig. & $10^{-3}$ & 53.20 & 51.54 & 28.63 & 30.71 & 8.97 \\
 & dense$^\ast$ & $10^{-3}$ & 60.58 & 58.02 & 12.18 & 39.51 & 5.44 \\
\bottomrule
\end{tabular*}

\medskip\scriptsize
\begin{tabular*}{\columnwidth}{@{\extracolsep{\fill}}llcccl@{}}
\toprule
reading & \QCsix $-$ & gap & seed CI & query CI & rule \\
\midrule
H-W & TIE & +0.08 & [$-$1.43, +1.58] & [$-$1.08, +1.12] & equivalent \\
 & VG-LAW & +0.37 & [$-$0.39, +1.13] & [$-$0.51, +1.34] & equivalent \\
T-W & TIE & +0.03 & [$-$0.34, +0.39] & [$-$1.06, +0.91] & equivalent \\
 & VG-LAW & +0.54 & [$-$0.10, +1.17] & [$-$0.40, +1.27] & equivalent \\
H-X & TIE & +3.75 & [+2.45, +5.05] & [+2.61, +5.06] & \QCsix ahead \\
 & VG-LAW & +2.13 & [+1.59, +2.67] & [+1.26, +3.08] & not distinguished \\
T-X & TIE & +5.64 & [+3.33, +7.94] & -- & \QCsix ahead \\
 & VG-LAW & +4.46 & [+3.42, +5.51] & -- & \QCsix ahead \\
\bottomrule
\end{tabular*}
\caption{\textbf{Pooled-text TIE and VG-LAW at four numbers.} Means over seeds 5--9 and compiler
advantages (dense within, original across). The 3 AP rule uses paired 95\% seed and
query intervals. Original cross-category rows (T-X) use the seed interval alone.}
\label{tab:sup:adaptations}
\end{table}

\section{Payloads on the original queries}
\label{sup:originalbits}

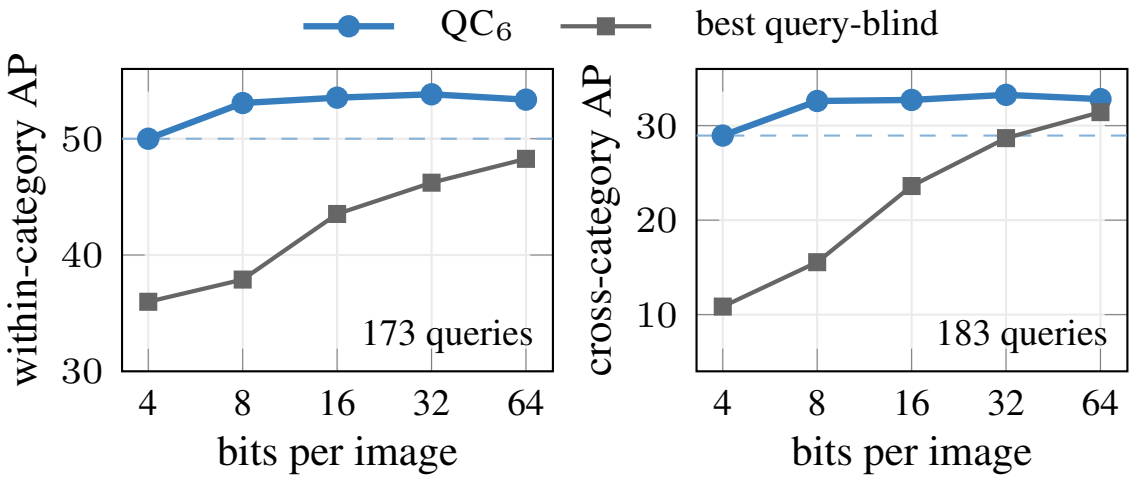
\begin{figure}[!htbp]
\centering
\begin{tikzpicture}
\begin{axis}[name=w, xmode=log, log basis x=2, xmin=3.3, xmax=78, xtick={4,8,16,32,64}, xticklabels={4,8,16,32,64}, scale only axis, width=2.85cm, height=2.0cm, ymin=30, ymax=56,
  xlabel={bits per image}, ylabel={within-category AP}, tick label style={font=\scriptsize}, label style={font=\footnotesize}, xlabel shift=-3pt, ylabel shift=-4pt,
  grid=major, grid style={black!8}, clip=false, legend columns=2, legend style={at={(1.1667,1.03)}, anchor=south, font=\scriptsize, draw=none, fill=none, inner sep=1pt, column sep=6pt}]
\draw[cvprblue!60, dashed] (axis cs:3.3,50.00) -- (axis cs:78,50.00);
\addplot[very thick, mark=*, mark size=1.5pt, color=cvprblue] coordinates {(4,50.00) (8,53.07) (16,53.53) (32,53.82) (64,53.36)};
\addlegendentry{\QCsix}
\addplot[thick, mark=square*, mark size=1.3pt, color=black!60] coordinates {(4,35.98) (8,37.89) (16,43.53) (32,46.22) (64,48.27)};
\addlegendentry{best query-blind}
\node[anchor=south east, font=\scriptsize, inner sep=1pt] at (rel axis cs:0.97,0.04) {173 queries};
\end{axis}
\begin{axis}[at={(w.south east)}, anchor=south west, xshift=0.95cm, xmode=log, log basis x=2, xmin=3.3, xmax=78, xtick={4,8,16,32,64}, xticklabels={4,8,16,32,64}, scale only axis, width=2.85cm, height=2.0cm, ymin=4, ymax=36,
  xlabel={bits per image}, ylabel={cross-category AP}, tick label style={font=\scriptsize}, label style={font=\footnotesize}, xlabel shift=-3pt, ylabel shift=-4pt,
  grid=major, grid style={black!8}, clip=false]
\draw[cvprblue!60, dashed] (axis cs:3.3,28.95) -- (axis cs:78,28.95);
\addplot[very thick, mark=*, mark size=1.5pt, color=cvprblue] coordinates {(4,28.95) (8,32.61) (16,32.72) (32,33.26) (64,32.81)};
\addplot[thick, mark=square*, mark size=1.3pt, color=black!60] coordinates {(4,10.85) (8,15.55) (16,23.61) (32,28.68) (64,31.43)};
\node[anchor=south east, font=\scriptsize, inner sep=1pt] at (rel axis cs:0.97,0.04) {183 queries};
\end{axis}
\end{tikzpicture}
\caption{\textbf{Equal bits on the original test queries.} Test AP$^\dagger$ of \QCsix and the best query-blind
code (\Blind, \Stwo or \ES) at each budget, within categories (left, 173 queries) and across categories (right, 183
queries); DeiT-Tiny, seeds 0--4,
original sampler. The dashed line marks \QCsix at 4 bits. See \cref{fig:teaser} for the same models on 184 held-out queries.}
\label{fig:sup:originalbits}
\end{figure}

\Cref{fig:sup:originalbits} shows the payload curves on the original test queries.

Every arm sends $b\in\{4,8,16,32,64\}$ bits per image: $d$ numbers at $m$ bits each with $b=dm$, uniformly quantized
with a learned clip and a straight-through gradient, or, for \ES and \ESQ, the entropy-coded run whose average test
rate, estimated by its entropy model, is at most $b$. The $(d,m)$ split and learning rate of every arm are chosen on seen-query validation; seeds 0--4,
original sampler, the original test queries ($\dagger$; 173 within categories, 183 across categories). \Cref{tab:sup:originalbits} gives the compiled encoder and
the best query-blind code (\Blind, \Stwo, \ES), \cref{tab:sup:originalgrid} every arm. With the reference at 4
bits, the best query-blind code is still below it at every budget within categories, by 3.78 %
AP at 32 bits (seed interval [2.46%
, 5.10%
]) and by 1.73 %
AP at 64 bits, sixteen times the budget (seed interval [0.40%
, 3.06%
], query interval [0.57, 2.90], the best query-blind code reselected in every bootstrap draw); \Blind is the best query-blind code at both budgets, and every query-blind arm has a lower mean than the reference.
Tested against each query-blind arm separately, the 4-bit reference is significantly ahead of every arm at 4, 8 and
16 bits, up to four times its budget; from 32 bits on the seed interval against \Stwo includes zero, so this
per-model rule gives a ratio of 8. The same runs are read on the 184
held-out queries, under a rule registered before those readings, in \cref{sup:heldoutbits}. Across categories the deficit of a query-blind
code is no longer significant at 32 bits, eight times the budget, both for the best model and for individual models: \Blind minus the
reference is $-$0.27 %
AP at 32 bits (seed interval [$-$1.56%
, 1.02%
]) and 2.48 %
AP at 64 bits ([2.07%
, 2.89%
]); cross-category scores have no per-query values, so these readings have seed intervals only.

\begin{table*}[!tp]
\centering\renewcommand{\arraystretch}{1.6}\footnotesize\setlength{\tabcolsep}{4pt}
\begin{tabular*}{\textwidth}{@{\extracolsep{\fill}}rcccccc@{}}
\toprule
& \multicolumn{3}{c}{within-category} & \multicolumn{3}{c}{cross-category} \\
\cmidrule(lr){2-4}\cmidrule(lr){5-7}
$b$ & \QCsix & best blind & gap & \QCsix & best blind & gap \\
\midrule
4 & 50.00 & 35.98 (\Blind) & +14.02 [13.25, 14.80] & 28.95 & 10.85 (\ES) & +18.10 [17.51, 18.68] \\
8 & 53.07 & 37.89 (\Stwo) & +15.18 [14.35, 16.00] & 32.61 & 15.55 (\ES) & +17.06 [15.55, 18.56] \\
16 & 53.53 & 43.53 (\Blind) & +10.00 [9.40, 10.60] & 32.72 & 23.61 (\Stwo) & +9.10 [8.38, 9.83] \\
32 & 53.82 & 46.22 (\Blind) & +7.59 [6.76, 8.43] & 33.26 & 28.68 (\Blind) & +4.59 [3.41, 5.76] \\
64 & 53.36 & 48.27 (\Blind) & +5.09 [3.50, 6.68] & 32.81 & 31.43 (\Blind) & +1.38 [0.72, 2.04] \\
\bottomrule
\end{tabular*}
\caption{\textbf{Equal bits: compiled encoder against the best query-blind code.} PACO test AP$^\dagger$ on the original test
queries, 173 within and 183 across categories; five seeds; gaps with 95\% seed intervals.}
\label{tab:sup:originalbits}
\end{table*}

\begin{table}[!htbp]
\centering\renewcommand{\arraystretch}{1.45}\scriptsize\setlength{\tabcolsep}{2pt}
\begin{tabular*}{\columnwidth}{@{\extracolsep{\fill}}lccccc@{}}
\toprule
arm & 4 & 8 & 16 & 32 & 64 \\
\midrule
\QCsix & 50.00/28.95 & 53.07/32.61 & 53.53/32.72 & 53.82/33.26 & 53.36/32.81 \\
\QCtwo & 46.46/26.23 & 50.13/26.55 & 49.41/29.62 & 50.31/29.78 & 51.04/29.83 \\
\FiLMsix & 48.63/24.33 & 51.75/30.15 & 50.92/29.35 & 51.65/30.17 & 51.14/30.23 \\
\ESQ & 34.75/12.47 & 35.98/12.74 & 42.57/24.30 & 49.65/29.26 & 50.57/30.32 \\
\QG & 37.35/16.70 & 40.48/19.57 & 40.29/17.65 & 43.17/23.71 & 45.70/26.56 \\
\QLin & 35.74/7.60 & 38.81/12.09 & 40.71/14.65 & 44.80/22.35 & 49.07/29.87 \\
\Blind & 35.98/6.46 & 37.86/6.90 & 43.53/21.84 & 46.22/28.68 & 48.27/31.43 \\
\Stwo & 35.93/6.44 & 37.89/6.84 & 41.59/23.61 & 42.91/21.42 & 48.22/31.17 \\
\ES & 33.01/10.85 & 36.72/15.55 & 42.03/23.00 & 44.98/26.26 & 47.34/28.87 \\
\bottomrule
\end{tabular*}
\caption{\textbf{Every arm at every bit budget.} Within/cross-category test AP$^\dagger$ on the 173/183 original test
queries, five-seed means.}
\label{tab:sup:originalgrid}
\end{table}

\section{Transfer to VAW and FG-OVD}
\label{sup:transfer}

\paragraph{VAW.} The 1,890 held-out VAW pairs have 10--19 training positives, are never a training or earlier test
query, and were fixed, with seeds 5--9 and learning rates set in advance, before any run. The registered
comparison takes \QCsix against the strongest of the six controls in \cref{sec:results:transfer}, \TopK at both widths (\TopK selects the
image tokens most similar to the text before the interface): the lead is 3.63 AP at $d=2$ (seed interval
[2.49, 4.78], query interval [2.90, 4.33]) and 3.56 AP at $d=4$
([3.12, 3.99], [2.83, 4.17]). For the exploratory grouping in the main paper the pool
computed with the query is \QCsix, \QCtwo, \TopK, \QLin and \QG, and the query-blind pool is \Blind and both
static twins; this grouping was applied after the runs and changes no run or selection.

\begin{table}[!htb]
\centering\renewcommand{\arraystretch}{1.68}\footnotesize
\begin{tabular*}{\columnwidth}{@{\extracolsep{\fill}}lcc@{}}
\toprule
arm & $d=2$ & $d=4$ \\
\midrule
\QCsix & 65.29 & 65.65 \\
\QCtwo & 63.10 & 65.26 \\
\TopK & 61.66 & 62.10 \\
\QLin & 60.12 & 61.73 \\
\QG & 59.01 & 60.23 \\
\Blind & 57.38 & 59.88 \\
\Stwo & 56.99 & 59.28 \\
\Ssix & 57.15 & 58.23 \\
\bottomrule
\end{tabular*}
\caption{\textbf{VAW, 1,890 held-out pairs.} Same-object AP, DeiT-Tiny, seeds 5--9.}
\label{tab:sup:vaw}
\end{table}

\paragraph{FG-OVD.} OWLv2-B/16 \cite{minderer2023owlv2} provides fixed pretrained boxes and objectness for every arm;
each box embedding passes through $d$ numbers to a reader that sees the query, and the last $k$ ViT blocks are trained
in every arm. Training negatives are captions of other objects in the same category
that are false for the target object. At test time the reader ranks the described instance among 5--20 same-category instances for which the caption is
false (1,704 test queries, AP). The query-aware pool holds compiled tails, \QMLP (two query-modulated 1024-wide
layers on the box embedding), \QLin, \QG and \ESQ, with wide-reader variants; the query-blind pool holds \Blind and
the static twin with both readers, and at full width the static tail and the fine-tuned native head. The best arm of
each pool is chosen on validation; seeds 0--2. These exploratory pools group the finished runs by what the sender holds; the
grouping was applied after the runs and changes no run or selection. \Cref{tab:sup:detection} gives the results for each depth and width.

\begin{table}[!htb]
\centering\renewcommand{\arraystretch}{1.68}\footnotesize\setlength{\tabcolsep}{2pt}
\begin{tabular*}{\columnwidth}{@{\extracolsep{\fill}}cclllcc@{}}
\toprule
$k$ & $d$ & best before & best blind & gap & seed CI & image CI \\
\midrule
2 & 2 & \QMLP & \textsc{Blind}\unskip$^{W}$ & +14.46 & [11.23, 17.69] & [13.25, 15.65] \\
2 & 4 & \QCtwo\unskip$^{W}$ & \textsc{Blind}\unskip$^{W}$ & +10.07 & [7.77, 12.36] & [9.08, 11.05] \\
2 & 8 & \QMLP & \textsc{Blind}\unskip$^{W}$ & +5.95 & [0.36, 11.54] & [5.17, 6.76] \\
2 & 32 & \QMLP & \textsc{Blind}\unskip$^{W}$ & +3.93 & [-0.18, 8.04] & [3.17, 4.70] \\
2 & full & \QCtwo tail & \Stwo tail & +1.17 & [-0.20, 2.54] & [0.58, 1.79] \\
6 & 2 & \QMLP & \textsc{Blind}\unskip$^{W}$ & +16.23 & [13.79, 18.67] & [15.14, 17.41] \\
6 & 4 & \QMLP & \textsc{Blind}\unskip$^{W}$ & +9.60 & [9.04, 10.16] & [8.66, 10.56] \\
6 & full & \QCsix tail & native head & +1.67 & [0.06, 3.27] & [1.05, 2.29] \\
\bottomrule
\end{tabular*}
\caption{\textbf{FG-OVD at each width.} Test AP, three seeds; image-bootstrap intervals. $^{W}$: wide-reader variant; tails use the native head at full width; native head: the fine-tuned native head.}
\label{tab:sup:detection}
\end{table}

\section{Capacity and query families}
\label{sup:families}

A sender that knows the answer to a Boolean query can encode it in one bit. A reusable
feature must support the whole family, but queries built from the same few attributes
can share evidence. We measure how many coordinates a learned projection needs to come
within 2 AP of its own plateau on seen queries. These interpolated widths do not give
a limit in bits.

\paragraph{Derived query families.} From real PACO labels we built Boolean query families whose answers are functions
of two (white, plain; plastic, metal) or three attributes (white, plain, plastic), with 14 or 16 queries per category.
For a query-blind code, the closing width is the smallest width from which it stays within 2 AP of its own score at
$d=32$, interpolated on $\log_2 d$; seeds 0--2. An independent recomputation that re-derived every learning-rate pick
reproduced the six widths.
\Cref{tab:sup:plateaus} reports all six combinations, 2.6 to 7.4 numbers, with 14 or 16 queries per category.

\begin{table}[!t]
\centering\renewcommand{\arraystretch}{1.68}\footnotesize\setlength{\tabcolsep}{2pt}
\begin{tabular*}{\columnwidth}{@{\extracolsep{\fill}}lllcc@{}}
\toprule
family & attributes & $n_q$ & objective & closing width \\
\midrule
A & white, plain & 14 & original & 3.56 [3.40, 3.76] \\
A & white, plain & 14 & within & 2.58 [1.91, 3.08] \\
B & plastic, metal & 14 & original & 3.82 [3.44, 5.92] \\
B & plastic, metal & 14 & within & 3.67 [3.43, 3.96] \\
C & white, plain, plastic & 16 & original & 7.43 [6.47, 8.64] \\
C & white, plain, plastic & 16 & within & 2.86 [2.33, 3.31] \\
\bottomrule
\end{tabular*}
\caption{\textbf{Closing widths by query family.} \Blind's closing width with its 95\% interval. PACO derived query families,
DeiT-Tiny, seen queries on test images, seeds 0--2; $n_q$: queries per category; original: original sampler; within:
same-category objective.}
\label{tab:sup:plateaus}
\end{table}

\newpage
\paragraph{A counterexample with equal rank and entropy.} Take 8 equiprobable inputs and two families of 7 binary queries,
each with answer-matrix rank 7, joint answer entropy 3 bits and 1 bit per query, so decision rank 3 (the decision rank
$r=H(F_c\mid c)/H(f_q\mid q)$ is the joint entropy of a category's answers over the mean single-query entropy; not an
algebraic matrix rank). With a 2-bit code (4 messages) and
the optimal decoder, the seven nonzero linear functions of three input bits have a minimum average error of 3/14
(21.43\%), and a second family found by search has 5/56 (8.93\%). Exhaustive search over all 2,795 partitions of the
inputs into at most four messages gives both values. The capacity a family
needs is therefore not fixed by its matrix rank, its decision rank or its entropy.

\paragraph{Paired families on two encoders.}
Each comparison pairs two families of Boolean queries over the same object categories
with similar joint answer entropy and different decision ranks. Both encoders use the same
families and labels. The number of queries scored can differ within a pair. In table order,
the query counts under either objective are 108/119, 108/120, 85/94 and 102/102. From the labels, the mean log$_2$ ratio of the two decision ranks is 1.03 and of the two joint entropies 0.02, the same for
both encoders. \Blind was trained on each family at widths 1 to 64 under both training objectives (seeds 0--4, eight
comparisons per encoder), on DeiT-Tiny and, with the same labels, on DeiT-Small; an independent recomputation reproduced the
readings on both encoders.
\Cref{tab:sup:entropies} gives the log$_2$ ratio of the two closing widths. Its mean is 0.36 on DeiT-Tiny, a ratio of
about 1.3, and 1.00 on DeiT-Small, a ratio of 2.0. The two means are reported descriptively: no test of the
difference between the encoders was registered.

\begin{table*}[!t]
\centering\renewcommand{\arraystretch}{1.45}\small\setlength{\tabcolsep}{2pt}
\begin{tabular*}{\textwidth}{@{\extracolsep{\fill}}llcccc@{}}
\toprule
& & \multicolumn{2}{c}{closing widths} & \multicolumn{2}{c}{labels} \\
\cmidrule(lr){3-4}\cmidrule(lr){5-6}
pair & objective & DeiT-Tiny & DeiT-Small & rank & entropy \\
\midrule
P1 & original & 0.37 & 0.66 & 1.19 & 0.00 \\
 & within & 0.67 & 1.29 & 1.19 & 0.00 \\
P2 & original & 0.20 & 1.67 & 1.11 & 0.02 \\
 & within & 0.46 & 1.63 & 1.11 & 0.02 \\
P3 & original & 0.70 & 0.65 & 0.95 & 0.01 \\
 & within & 0.94 & 0.71 & 0.95 & 0.01 \\
P4 & original & $-$0.67 & 0.54 & 0.88 & 0.06 \\
 & within & 0.23 & 0.83 & 0.88 & 0.06 \\
\midrule
mean & & 0.36 & 1.00 & 1.03 & 0.02 \\
\bottomrule
\end{tabular*}
\caption{\textbf{Width ratios of paired families on two encoders.} $\log_2$ of the closing width of the
higher-rank family over its partner with similar joint answer entropy in the same categories, for \Blind,
seeds 0--4; original: original sampler; within: same-category objective. Labels: log$_2$ ratio of the two families'
decision ranks and of their joint answer entropies, from labels alone.}
\label{tab:sup:entropies}
\end{table*}

\newpage
\section{Width comparisons with three samplers}
\label{sup:widthstudy}

\paragraph{Design.} We repeated the comparisons in one implementation. Before training
we registered the models, selection procedure, comparisons and decision rules.
The 184 held-out pairs were chosen from labels alone (\cref{sup:heldout}). They were
excluded from training and selection, but earlier scores for some models were known
at registration. The conclusions on query access, architecture and width also hold on
the same 173 original test queries for both metrics.

We trained each model at its applicable widths in \cref{tab:sup:widthstudy} with three samplers.
Alongside the original and dense samplers we tested a within-category sampler that retains
the original positive and hard negatives and fills the five slots with seen queries of the crop's category.
For each arm, width and reading, the sampler and learning rate with the best validation score on seed 0
are fixed for seeds 5--9. The 2,226 runs cover all 111 model and width combinations.
Four models from earlier studies reproduce their scores within tolerance. An independent
calculation from the runs gives the same means, intervals and decisions.
Validation selects a representative per class and width. Class comparisons use simultaneous
intervals over the three widths $d\le4$.

\paragraph{Query access and architecture.}
\Cref{tab:sup:widthstudy} lists every model. At one, two and four numbers, the validation-selected query-aware model beats every query-blind
model on both metrics (\cref{tab:widthstudy,tab:sup:widthintervals}). Comparing the validation-selected compiler
with the best alternative selected on validation gives within-category differences of 0.64%
, 0.54 %
 and 0.36 %
AP against FiLM at those widths.
Both generators read standardized text. All gaps and their 95\% intervals lie inside the 3 AP
margin, meeting the equivalence rule. Across categories the corresponding differences are
$-$3.86%
, $-$4.44 %
 and $-$3.57 %
AP against the standardized query head. Every upper bound is below zero and the head leads at all three widths.

\paragraph{Width and the one-point margin.}
We compare each query-blind width with references of one, two and four numbers.
A width is inferior if both upper bounds for every model at that width fall below
$-1$ AP (query-blind minus reference). A match requires both lower bounds for the
validation-selected model to exceed $-1$ AP. Otherwise the comparison is unresolved.

Within categories every tested width through 32 is inferior. At 64 the result is unresolved
against all three references, both at 95\% and with simultaneous intervals. Each of the six
models still trails each reference at 95\% when tested against zero. For the strongest models,
the intervals allow losses on either side of one point. Here the reader uses the original text embedding.
\Cref{sup:one} changes the text input. Across categories every tested width through 64 is
inferior at 95\%. With simultaneous intervals the comparison at 64 against two numbers
is unresolved and the others remain inferior.

\onecolumn
\noindent\begin{minipage}{\linewidth}
\centering\renewcommand{\arraystretch}{1.78}\scriptsize\setlength{\tabcolsep}{2pt}
\begin{tabular*}{\textwidth}{@{\extracolsep{\fill}}lcccccccccccccccc@{}}
\toprule
& \multicolumn{8}{c}{within categories, $d=$} & \multicolumn{8}{c}{across categories, $d=$} \\
\cmidrule(lr){2-9}\cmidrule(l){10-17}
arm & 1 & 2 & 4 & 8 & 16 & 32 & 64 & 256 & 1 & 2 & 4 & 8 & 16 & 32 & 64 & 256 \\
\midrule
\QCsix & 41.39%
$^{\mathrm{d}}$ & 40.62%
$^{\mathrm{d}}$ & 40.71%
$^{\mathrm{d}}$ & 41.00%
$^{\mathrm{d}}$ & 40.01%
$^{\mathrm{d}}$ & 41.54%
$^{\mathrm{d}}$ & -- & -- & 11.30%
$^{\mathrm{o}}$ & 10.87%
$^{\mathrm{o}}$ & 11.10%
$^{\mathrm{o}}$ & 11.91%
$^{\mathrm{o}}$ & 11.72%
$^{\mathrm{o}}$ & 12.75%
$^{\mathrm{o}}$ & -- & -- \\
\QCsix, standardized $t$ & 42.58%
$^{\mathrm{d}}$ & 42.50%
$^{\mathrm{d}}$ & 41.97%
$^{\mathrm{d}}$ & -- & -- & -- & -- & -- & 13.31%
$^{\mathrm{o}}$ & 12.42%
$^{\mathrm{o}}$ & 13.37%
$^{\mathrm{o}}$ & -- & -- & -- & -- & -- \\
\QCtwo & 39.99%
$^{\mathrm{d}}$ & 39.86%
$^{\mathrm{d}}$ & 39.18%
$^{\mathrm{d}}$ & 39.17%
$^{\mathrm{d}}$ & 39.62%
$^{\mathrm{d}}$ & 40.55%
$^{\mathrm{d}}$ & -- & -- & 10.14%
$^{\mathrm{o}}$ & 9.45%
$^{\mathrm{o}}$ & 9.80%
$^{\mathrm{o}}$ & 9.70%
$^{\mathrm{o}}$ & 10.86%
$^{\mathrm{o}}$ & 12.77%
$^{\mathrm{o}}$ & -- & -- \\
\QCsix, norms only & 39.93%
$^{\mathrm{d}}$ & 40.13%
$^{\mathrm{d}}$ & 39.94%
$^{\mathrm{d}}$ & 40.09%
$^{\mathrm{d}}$ & 40.05%
$^{\mathrm{d}}$ & 41.09%
$^{\mathrm{d}}$ & -- & -- & 9.38%
$^{\mathrm{o}}$ & 8.66%
$^{\mathrm{o}}$ & 9.97%
$^{\mathrm{o}}$ & 9.97%
$^{\mathrm{o}}$ & 10.94%
$^{\mathrm{o}}$ & 12.34%
$^{\mathrm{o}}$ & -- & -- \\
\QCsix, $W_{qkv}$ only & 37.96%
$^{\mathrm{d}}$ & 37.04%
$^{\mathrm{d}}$ & 37.72%
$^{\mathrm{d}}$ & 36.66%
$^{\mathrm{d}}$ & 39.45%
$^{\mathrm{d}}$ & 39.99%
$^{\mathrm{d}}$ & -- & -- & 6.23%
$^{\mathrm{o}}$ & 4.63%
$^{\mathrm{o}}$ & 6.30%
$^{\mathrm{o}}$ & 7.32%
$^{\mathrm{o}}$ & 9.65%
$^{\mathrm{o}}$ & 11.37%
$^{\mathrm{o}}$ & -- & -- \\
\FiLMsix & 40.43%
$^{\mathrm{d}}$ & 39.56%
$^{\mathrm{d}}$ & 39.59%
$^{\mathrm{d}}$ & 40.64%
$^{\mathrm{d}}$ & 40.99%
$^{\mathrm{d}}$ & 40.76%
$^{\mathrm{d}}$ & -- & -- & 9.91%
$^{\mathrm{o}}$ & 9.62%
$^{\mathrm{o}}$ & 9.92%
$^{\mathrm{o}}$ & 9.68%
$^{\mathrm{o}}$ & 10.79%
$^{\mathrm{o}}$ & 12.47%
$^{\mathrm{o}}$ & -- & -- \\
\FiLMsix, standardized $t$ & 41.94%
$^{\mathrm{d}}$ & 41.95%
$^{\mathrm{d}}$ & 41.61%
$^{\mathrm{d}}$ & -- & -- & -- & -- & -- & 14.62%
$^{\mathrm{o}}$ & 13.81%
$^{\mathrm{o}}$ & 13.60%
$^{\mathrm{o}}$ & -- & -- & -- & -- & -- \\
\QHead & 40.51%
$^{\mathrm{d}}$ & 39.15%
$^{\mathrm{d}}$ & 40.57%
$^{\mathrm{d}}$ & 40.68%
$^{\mathrm{d}}$ & 41.03%
$^{\mathrm{d}}$ & 40.46%
$^{\mathrm{d}}$ & -- & -- & 15.05%
$^{\mathrm{o}}$ & 13.12%
$^{\mathrm{o}}$ & 15.38%
$^{\mathrm{o}}$ & 15.10%
$^{\mathrm{o}}$ & 15.28%
$^{\mathrm{o}}$ & 15.50%
$^{\mathrm{o}}$ & -- & -- \\
\QHead, standardized $t$ & 41.65%
$^{\mathrm{d}}$ & 41.49%
$^{\mathrm{d}}$ & 41.65%
$^{\mathrm{d}}$ & -- & -- & -- & -- & -- & 17.17%
$^{\mathrm{o}}$ & 16.85%
$^{\mathrm{o}}$ & 16.94%
$^{\mathrm{o}}$ & -- & -- & -- & -- & -- \\
\QLinF & 41.33%
$^{\mathrm{d}}$ & 42.11%
$^{\mathrm{d}}$ & 42.13%
$^{\mathrm{d}}$ & 41.60%
$^{\mathrm{d}}$ & 42.43%
$^{\mathrm{d}}$ & 41.80%
$^{\mathrm{d}}$ & -- & -- & 16.74%
$^{\mathrm{o}}$ & 15.76%
$^{\mathrm{o}}$ & 16.59%
$^{\mathrm{o}}$ & 16.88%
$^{\mathrm{o}}$ & 17.17%
$^{\mathrm{o}}$ & 17.35%
$^{\mathrm{o}}$ & -- & -- \\
\QLinF, unstandardized $t$ & 33.22%
$^{\mathrm{d}}$ & 29.02%
$^{\mathrm{d}}$ & 36.43%
$^{\mathrm{d}}$ & -- & -- & -- & -- & -- & 8.00%
$^{\mathrm{o}}$ & 6.61%
$^{\mathrm{o}}$ & 8.36%
$^{\mathrm{o}}$ & -- & -- & -- & -- & -- \\
\QLin & 24.67%
$^{\mathrm{d}}$ & 25.76%
$^{\mathrm{d}}$ & 29.43%
$^{\mathrm{d}}$ & 31.24%
$^{\mathrm{d}}$ & 35.80%
$^{\mathrm{d}}$ & 37.05%
$^{\mathrm{d}}$ & -- & -- & 3.86%
$^{\mathrm{o}}$ & 1.93%
$^{\mathrm{o}}$ & 4.26%
$^{\mathrm{o}}$ & 6.68%
$^{\mathrm{o}}$ & 9.39%
$^{\mathrm{o}}$ & 11.82%
$^{\mathrm{o}}$ & -- & -- \\
\QG & 27.33%
$^{\mathrm{d}}$ & 22.39%
$^{\mathrm{w}}$ & 32.34%
$^{\mathrm{d}}$ & 33.22%
$^{\mathrm{d}}$ & 35.20%
$^{\mathrm{d}}$ & 35.55%
$^{\mathrm{d}}$ & -- & -- & 4.69%
$^{\mathrm{o}}$ & 2.16%
$^{\mathrm{o}}$ & 5.53%
$^{\mathrm{o}}$ & 6.27%
$^{\mathrm{o}}$ & 7.92%
$^{\mathrm{o}}$ & 8.35%
$^{\mathrm{o}}$ & -- & -- \\
\midrule
\Blind & 22.45%
$^{\mathrm{d}}$ & 21.75%
$^{\mathrm{d}}$ & 27.17%
$^{\mathrm{d}}$ & 31.96%
$^{\mathrm{d}}$ & 36.15%
$^{\mathrm{d}}$ & 38.11%
$^{\mathrm{d}}$ & 39.72%
$^{\mathrm{d}}$ & 40.74%
$^{\mathrm{d}}$ & 2.12%
$^{\mathrm{w}}$ & 1.81%
$^{\mathrm{o}}$ & 4.79%
$^{\mathrm{o}}$ & 7.69%
$^{\mathrm{o}}$ & 10.59%
$^{\mathrm{o}}$ & 12.39%
$^{\mathrm{o}}$ & 13.52%
$^{\mathrm{o}}$ & 15.33%
$^{\mathrm{o}}$ \\
\Blind, wide reader & 20.23%
$^{\mathrm{d}}$ & 25.62%
$^{\mathrm{d}}$ & 29.15%
$^{\mathrm{d}}$ & 31.93%
$^{\mathrm{d}}$ & 33.27%
$^{\mathrm{d}}$ & 32.69%
$^{\mathrm{d}}$ & 34.37%
$^{\mathrm{d}}$ & 34.56%
$^{\mathrm{d}}$ & 2.03%
$^{\mathrm{o}}$ & 3.55%
$^{\mathrm{o}}$ & 5.54%
$^{\mathrm{o}}$ & 8.54%
$^{\mathrm{o}}$ & 8.84%
$^{\mathrm{o}}$ & 8.66%
$^{\mathrm{o}}$ & 8.69%
$^{\mathrm{o}}$ & 9.01%
$^{\mathrm{o}}$ \\
\Stwo & 22.12%
$^{\mathrm{d}}$ & 16.50%
$^{\mathrm{d}}$ & 26.74%
$^{\mathrm{d}}$ & 32.70%
$^{\mathrm{d}}$ & 35.92%
$^{\mathrm{d}}$ & 38.48%
$^{\mathrm{d}}$ & 40.14%
$^{\mathrm{d}}$ & -- & 2.00%
$^{\mathrm{d}}$ & 2.09%
$^{\mathrm{w}}$ & 4.90%
$^{\mathrm{o}}$ & 8.19%
$^{\mathrm{o}}$ & 10.73%
$^{\mathrm{o}}$ & 12.30%
$^{\mathrm{o}}$ & 13.66%
$^{\mathrm{o}}$ & -- \\
\Ssix & 21.09%
$^{\mathrm{d}}$ & 21.58%
$^{\mathrm{d}}$ & 27.13%
$^{\mathrm{d}}$ & 32.15%
$^{\mathrm{d}}$ & 36.02%
$^{\mathrm{d}}$ & 38.08%
$^{\mathrm{d}}$ & 39.74%
$^{\mathrm{d}}$ & -- & 2.12%
$^{\mathrm{w}}$ & 1.85%
$^{\mathrm{d}}$ & 4.75%
$^{\mathrm{o}}$ & 8.26%
$^{\mathrm{o}}$ & 10.46%
$^{\mathrm{o}}$ & 12.28%
$^{\mathrm{o}}$ & 14.10%
$^{\mathrm{o}}$ & -- \\
\QHead, constant input & 21.17%
$^{\mathrm{d}}$ & 21.94%
$^{\mathrm{d}}$ & 25.99%
$^{\mathrm{d}}$ & 29.84%
$^{\mathrm{d}}$ & 31.63%
$^{\mathrm{d}}$ & 32.71%
$^{\mathrm{d}}$ & 32.85%
$^{\mathrm{d}}$ & -- & 2.11%
$^{\mathrm{w}}$ & 2.20%
$^{\mathrm{o}}$ & 3.53%
$^{\mathrm{o}}$ & 4.92%
$^{\mathrm{o}}$ & 6.66%
$^{\mathrm{o}}$ & 7.21%
$^{\mathrm{o}}$ & 8.54%
$^{\mathrm{o}}$ & -- \\
\FiLMsix, constant input & 21.25%
$^{\mathrm{w}}$ & 21.40%
$^{\mathrm{d}}$ & 26.26%
$^{\mathrm{d}}$ & 32.18%
$^{\mathrm{d}}$ & 36.56%
$^{\mathrm{d}}$ & 38.24%
$^{\mathrm{d}}$ & 39.54%
$^{\mathrm{d}}$ & -- & 2.16%
$^{\mathrm{w}}$ & 2.06%
$^{\mathrm{d}}$ & 4.52%
$^{\mathrm{o}}$ & 7.43%
$^{\mathrm{o}}$ & 10.31%
$^{\mathrm{o}}$ & 12.52%
$^{\mathrm{o}}$ & 13.36%
$^{\mathrm{o}}$ & -- \\
\bottomrule
\end{tabular*}
\captionsetup{hypcap=false}
\captionof{table}{\textbf{Every arm of the three-sampler width study.} PACO held-out AP (184 pairs), DeiT-Tiny, seeds 5--9; each
model uses a validation-selected learning rate and sampler, marked o (original), w (within-category) or d
(dense). Above the rule the query enters before the interface; below it, only the reader sees the query.
Standardized $t$: the text embedding standardized with seen-query statistics; wide reader: the reader's text path
keeps width 64 at every $d$.}
\label{tab:sup:widthstudy}
\end{minipage}\par\medskip

\noindent\begin{minipage}{\linewidth}
\centering\renewcommand{\arraystretch}{1.78}\small\setlength{\tabcolsep}{4pt}
\begin{tabular*}{\textwidth}{@{\extracolsep{\fill}}rcccccc@{}}
\toprule
& \multicolumn{3}{c}{within categories} & \multicolumn{3}{c}{across categories} \\
\cmidrule(lr){2-4}\cmidrule(l){5-7}
$d$ & gap & seed CI & query CI & gap & seed CI & query CI \\
\midrule
1 & +19.49 %
 & [18.51%
, 20.47%
] & [16.58%
, 22.49%
] & +15.01 %
 & [14.58%
, 15.43%
] & [12.83%
, 17.09%
] \\
2 & +16.34 %
 & [15.24%
, 17.43%
] & [13.55%
, 19.25%
] & +13.30 %
 & [12.66%
, 13.94%
] & [11.21%
, 15.49%
] \\
4 & +12.82 %
 & [11.56%
, 14.07%
] & [10.35%
, 15.38%
] & +11.40 %
 & [10.50%
, 12.30%
] & [9.32%
, 13.56%
] \\
8 & +8.91 %
 & [8.02%
, 9.79%
] & [6.90%
, 10.84%
] & +8.34 %
 & [6.69%
, 10.00%
] & [6.51%
, 10.22%
] \\
16 & +5.88 %
 & [4.30%
, 7.45%
] & [4.35%
, 7.24%
] & +6.44 %
 & [5.94%
, 6.94%
] & [4.86%
, 7.86%
] \\
32 & +3.32 %
 & [2.88%
, 3.76%
] & [1.92%
, 4.62%
] & +4.84 %
 & [3.20%
, 6.48%
] & [3.44%
, 6.14%
] \\
\bottomrule
\end{tabular*}
\captionsetup{hypcap=false}
\captionof{table}{\textbf{Intervals of \cref{tab:widthstudy}.} The query-aware model picked on validation minus
the query-blind arm with the highest test mean at that width; the seed interval pairs the seeds with that arm, and the
query bootstrap recomputes the maximum over the query-blind arms in every draw. The registered test at $d\le4$
compares the representative with every query-blind arm separately, with intervals simultaneous over the three widths,
and every lower bound is above zero. Descriptive beyond $d=4$. Intervals are 95\%.}
\label{tab:sup:widthintervals}
\end{minipage}\par\medskip

\end{document}